\documentclass{article}

\let\articleaddcontentsline\addcontentsline
\usepackage{iclr2027_conference,times}
\let\addcontentsline\articleaddcontentsline
\iclrfinalcopy
\usepackage{custom_commands}

\newcommand{\Prob}{\mathbb{P}}
\newcommand{\1}{\mathbf{1}}
\newcommand{\op}{\mathrm{op}}

\newcommand{\cK}{\mathcal{K}}
\newcommand{\cH}{\mathcal{H}}
\newcommand{\normF}[1]{\norm{#1}_{\mathrm{F}}}
\newcommand{\minusn}{\setminus n}
\newcommand{\Frechet}{Fr\'{e}chet}
\usepackage{amsthm}
\usepackage{booktabs}
\usepackage{graphicx}
\usepackage{placeins}
\usepackage{needspace}
\usepackage{float}
\usepackage{microtype}
\usepackage{xcolor}
\usepackage{array}
\usepackage{hyperref}
\usepackage{url}
\definecolor{linkblue}{HTML}{174A82}
\hypersetup{
  colorlinks=true,allcolors=linkblue,
  pdftitle={Rigorous State Evolution for General-Core Asymmetric Multilinear AMP},
  pdfauthor={Bingyang Cheng, Zhongtao Chen, Wei Zuo, Lei Cheng, Edmund Y. Lam, Yik-Chung WU},
  pdfsubject={Accepted at ICLR 2027}
}

\makeatletter
\let\originalnatlinkstart\hyper@natlinkstart
\let\originalnatlinkend\hyper@natlinkend
\def\hyper@natlinkstart#1{\leavevmode\hbox\bgroup\originalnatlinkstart{#1}}
\def\hyper@natlinkend{\originalnatlinkend\egroup}
\def\hyper@natlinkbreak#1#2{%
  \hyper@natlinkend#1\hyper@natlinkstart{#2}}
\makeatother

\newtheorem{theorem}{Theorem}[section]
\newtheorem{proposition}[theorem]{Proposition}
\newtheorem{lemma}[theorem]{Lemma}
\newtheorem{corollary}[theorem]{Corollary}
\newtheorem{assumption}[theorem]{Assumption}
\theoremstyle{definition}

\newtheorem{remark}[theorem]{Remark}

\title{Rigorous State Evolution for\\
General-Core Asymmetric Multilinear AMP}

\author{%
  \small\bfseries
  Bingyang Cheng\textsuperscript{1}\quad
  Zhongtao Chen\textsuperscript{1}\quad
  Wei Zuo\textsuperscript{1}\quad
  Lei Cheng\textsuperscript{2}\quad
  Edmund Y. Lam\textsuperscript{1,*}\quad
  Yik-Chung WU\textsuperscript{1,*}\\[4pt]
  \small\normalfont\textsuperscript{1}\,Department of Electrical and Computer Engineering, The University of Hong Kong\\
  \small\normalfont\textsuperscript{2}\,College of Information Science and Electronic Engineering, Zhejiang University\\[2pt]
  \small\normalfont
  \href{mailto:bingyangc@connect.hku.hk}{\texttt{bingyangc@connect.hku.hk}}\qquad
  \textsuperscript{*}\,Corresponding authors:
  \href{mailto:elam@eee.hku.hk}{\texttt{elam@eee.hku.hk}},
  \href{mailto:ycwu@hku.hk}{\texttt{ycwu@hku.hk}}\\
  \noalign{\vskip 5pt}
  \makebox[\textwidth][c]{\normalfont\normalsize
    \href{https://bingyangcheng.github.io/tensor-amp/}{%
      \raisebox{-3pt}{\includegraphics[height=13pt]{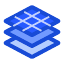}}%
      \hspace{.3em}\textcolor[HTML]{E87530}{\texttt{Project page}}}}\\[-18.3pt]%
}

\begin{document}

{\setlength{\tabcolsep}{0pt}\maketitle}
\lhead{Accepted at ICLR 2027}
\addtocontents{toc}{\protect\setcounter{tocdepth}{-1}}

\begin{abstract}
State evolution (SE) provides an asymptotically exact finite-dimensional characterization of approximate message passing (AMP) dynamics in many high-dimensional inference problems. For asymmetric multilinear AMP, however, reusing the same Gaussian tensor across mode contractions and iterations creates dependencies that complicate both the Onsager correction and rigorous SE analysis. Existing tensor-AMP results do not directly cover general-core rectangular models with empirical covariance inputs and Onsager reaction matrices. We derive matrix-valued maps from the core to describe the signal contribution and Gaussian covariance. Their derivatives factorize the Onsager reaction exactly at finite system size. We study fully observed Gaussian models of order at least three with a fixed known core and fixed channel dimensions that may differ across modes. For any fixed number of iterations, we prove SE for the joint empirical law of the planted rows and the histories of factor iterates and effective fields within each mode. The theorem allows initialization correlated with the planted factors but independent of the Gaussian disorder. The closed SE recursion tracks signal and iterate overlaps separately and does not require Bayes matching. The proof combines a symmetric multi-species embedding and scalar-query serialization with Gaussian conditioning supported by quantitative bounds on the stacked-response covariance in an auxiliary regularized model. The joint law yields limits for representation statistics and simultaneous convergence of order-two pseudo-Lipschitz losses over fixed finite families of admissible recursions and independently fitted, frozen terminal readouts. Numerical experiments assess SE predictions for non-diagonal cores and covariance-dependent updates with unequal channel dimensions, and illustrate estimation gains from SE-calibrated terminal history readouts.
\end{abstract}

\section{Introduction}
\label{sec:introduction}

Many high-dimensional inference problems seek low-dimensional latent structure
from noisy observations, and low-rank tensor models capture such structure in
multiway data \citep{chen2026learning}.  In many applications, tensor modes index different types of
entities or measurements and therefore differ in ambient dimension and
statistical role \citep{kolda2009tensor}.  This heterogeneity naturally leads
to asymmetric, rectangular models: modes have distinct factor matrices and
may use different update maps, while their ambient dimensions may differ.
This also motivates mode-specific latent dimensions.
A general core further allows
interactions among different latent channels across modes, instead of
restricting every interaction to a shared channel index.
For example, tensor-ring models used for hyperspectral image denoising
\citep{chen2020nonlocal} have a known interaction pattern once the ring
ranks are specified. The ring fixes which latent indices match, while the
mode factors are estimated from the image.

Approximate message passing (AMP) is a class of iterative algorithms for
high-dimensional inference, combining denoising updates with Onsager corrections
that compensate for correlations created by iterative reuse of the same random
operator \citep{donoho2009message,feng2022unifying}.  In many Gaussian-matrix
settings, the high-dimensional AMP trajectory admits
an asymptotically exact finite-dimensional characterization through state
evolution (SE), which describes its asymptotic empirical law and predicts
overlaps, estimation errors, and other fixed-dimensional observables across
iterations
\citep{bayati2011dynamics,javanmard2013state,feng2022unifying}.  In the tensor
models considered here, the AMP field is multilinear: the same Gaussian
disorder tensor enters multiple mode contractions and is reused across
iterations.  These dependencies make
both the correct Onsager reaction matrix and a rigorous state-evolution argument
more delicate.

Rigorous SE results for AMP in tensor models cover symmetric
scalar-coordinate recursions
\citep{elalaoui2021optimization,huang2024optimization}, whereas the closest
asymmetric analysis treats a Bayes-matched diagonal-core CANDECOMP/PARAFAC
(CP) model without a
rigorous theorem for the empirical trajectory \citep{kadmon2018statistical}.
Structured matrix-AMP theorems likewise do not directly cover the dependent
mode contractions generated by repeated use of one Gaussian tensor
\citep{berthier2020state,gerbelot2023graph}.  See Section~\ref{sec:related-work}
and Table~\ref{tab:scope-comparison} for details.

\paragraph{Key idea.}
A single core-induced map determines the signal contribution and Gaussian
covariance, while its derivatives generate the Onsager reaction.
For an order-$N$ tensor, $n,m\in\{1,\ldots,N\}$ index modes, $s,t$ are AMP
iteration indices, and $T$ denotes the fixed time horizon.  A fixed multilinear
core $\ten{C}$ induces, for each output mode $n$, a matrix-valued covariance map
$\cK_n$.
If $\m{Q}_m^{s,t}$ is the matrix-valued cross-time overlap in mode $m$,
this map contracts
the tuple $(\m{Q}_m^{s,t})_{m\ne n}$ into the covariance
$\cK_n(\m{Q}^{s,t})$ of the mode-$n$ Gaussian field in state evolution.  For
$1\leq t\leq T$, the Onsager reaction matrix is
\begin{equation}
  \m{\Omega}_n^t
  =\sum_{m\ne n}
    D_m\cK_n(\m{Q}^{t-1,t})[\overline{\m{J}}_m^t],
  \label{eq:intro-onsager}
\end{equation}
where $D_m$ differentiates with respect to the mode-$m$ overlap argument, and
$\overline{\m{J}}_m^t$ is the average denoiser Jacobian.
Its finite-system counterpart is the Onsager factorization in
\eqref{eq:empirical-reaction}.

\paragraph{Contributions.}
\begin{itemize}
 \item \textbf{Finite-system calculus for a general core.}
 From the core, we derive matrix-valued covariance maps whose derivatives yield an exact
 factorization of the Onsager reaction at finite system size.  The resulting
 factorization computes the reaction from modewise cross-time iterate overlaps
 and average denoiser Jacobians.

 \item \textbf{Rigorous SE for the joint row law.}
 For any fixed number of iterations, we prove SE in the original vector
 coordinates of each mode for
 asymmetric multilinear AMP with mode-dependent ambient and channel dimensions, a
 general core, empirical covariance inputs and Onsager reaction matrices, and
 initialization correlated with the planted rows but independent of the
 Gaussian disorder.  The theorem jointly characterizes, within each mode, the
 planted row together with the factor-iterate and effective-field histories,
 and allows non-Bayesian row maps.

 \item \textbf{Consequences and numerical validation.}
 The joint row law yields fixed-dimensional representation statistics and
 simultaneous loss convergence over fixed finite candidate families, including
 consistent selection when the SE population minimizer is unique.  Experiments
 test SE predictions and illustrate estimation gains from terminal history
 readouts.
\end{itemize}

\paragraph{Proof overview.}
We handle adaptive reuse of the Gaussian tensor by embedding mode blocks as
species (coordinate groups) and serializing vector updates into scalar queries.
The key step in the Gaussian conditioning argument is to bound the covariance
of the stacked responses. A coupling over a fixed number of iterations then
transfers the result from the recursion with population coefficients to AMP
with empirical coefficients.
Section~\ref{sec:proof-architecture} gives the proof architecture.

For any fixed iteration horizon, the theorem covers fully observed Gaussian
multilinear models
with fixed channel dimensions and a known core shared by the model and AMP
recursion. Section~\ref{sec:conclusion} discusses the remaining limitations.

\section{Related Work}
\label{sec:related-work}

\paragraph{Structured matrix AMP.}
Rigorous SE results cover recursions with Gaussian matrices and vector updates
of fixed dimension, as well as extensions with non-separable maps, graph-indexed recursions,
rotationally invariant ensembles, spectral initialization, multilayer
structure, and signal-correlated side information
\citep{bayati2011dynamics,javanmard2013state,berthier2020state,
gerbelot2023graph,fan2022approximate,zhong2024approximate,
daniels2022multi,liu2023rigorous}. The graph-indexed formulation of
\citet{gerbelot2023graph} uses independent Gaussian edge matrices, apart from
transpose pairing on reverse edges.
Here the mode unfoldings are dependent rearrangements of the same Gaussian
tensor, so they do not have this edge-wise independence structure.
\citet{rossetti2023approximate} establish SE for non-separable AMP in a matrix
tensor product model combining multiple types of pairwise observations.

\paragraph{Tensor AMP and state evolution.}
\citet{kadmon2018statistical} derive Bayesian AMP and dynamic mean-field
equations for asymmetric diagonal-core CP tensors with unequal ambient
dimensions. Their analysis does not establish a pseudo-Lipschitz limit theorem
for the empirical trajectory. Rigorous SE for symmetric mixed-spin tensor
recursions is established by \citet{elalaoui2021optimization}, with a
multi-species extension in \citet{huang2024optimization}.
\citet[Proposition~D.3]{montanari2026replica} extend the single-species symmetric
tensor-AMP result to allow different nonlinearities for different tensor
orders, as part of their analysis of multi-index empirical-risk minimization.
Table~\ref{tab:scope-comparison} compares the original asymmetric CP and
multi-species formulations with the recursion studied here.

\FloatBarrier
\begin{table}[!ht]
\caption{Comparison of the original formulations and SE guarantees of two
closely related tensor-AMP analyses.  A check mark indicates
that the property is supported directly by the stated recursion or theorem,
without an auxiliary embedding.}
\label{tab:scope-comparison}
\centering
\setlength{\tabcolsep}{2.5pt}
\renewcommand{\arraystretch}{1.06}
\begin{tabular}{
 >{\raggedright\arraybackslash}p{0.39\linewidth}
 >{\centering\arraybackslash}p{0.175\linewidth}
 >{\centering\arraybackslash}p{0.205\linewidth}
 >{\centering\arraybackslash}p{0.12\linewidth}}
\toprule
Directly supported property
& \citet{huang2024optimization}
& \citet{kadmon2018statistical}
& This work \\
\midrule
Rectangular factorization in original mode coordinates
& $\times$ & $\checkmark$ & $\checkmark$ \\
Mode-dependent latent-channel dimensions
& $\times$ & $\times$ & $\checkmark$ \\
General multilinear core
& $\times$ & $\times$ & $\checkmark$ \\
Rigorous fixed-horizon joint row law
& $\checkmark$ & $\times$ & $\checkmark$ \\
\bottomrule
\end{tabular}
\end{table}

An algebraic CP representation does not by itself specify an equivalent AMP
recursion. Preserving arbitrary original-coordinate histories losslessly
requires an injective state embedding and compatible lifted denoisers.
Appendix~\ref{app:diagonal-lift} makes these conditions precise.

\paragraph{Relation to prior rigorous state evolution.}
Our analysis builds on the Gaussian-conditioning approach of
\citet[Appendix~A]{huang2024optimization}.  We extend it to the pure-degree
multi-species state evolution required for the rectangular vector recursion,
including correlated planted--initial covariates, and then transfer the
resulting source limit to empirical covariance inputs and Onsager reaction
matrices.

\section{Asymmetric Multilinear AMP}
\label{sec:model}

\subsection{Gaussian multilinear model}

Consider a tensor of order $N\geq3$, with ambient dimension $I_n$ and
latent-channel dimension $P_n$ in mode $n$.  The order and latent-channel
dimensions remain fixed as the ambient dimensions grow.
Define the reference ambient size by $I:=\left(\prod_{n=1}^N I_n\right)^{1/N}$.
We assume proportional growth:
\begin{equation}
  \frac{I_n}{I}\longrightarrow c_n\in(0,\infty)
  \quad\Longrightarrow\quad \prod_{n=1}^N c_n=1.
  \label{eq:aspect-ratios}
\end{equation}

For each mode $n$, the planted factor is $\m{A}_n\in\R^{I_n\times P_n}$, and $\ten{C}\in\R^{P_1\times\cdots\times P_N}$ is a fixed deterministic core.
With $[k]:=\{1,\ldots,k\}$, the ambient multi-index $\v{i}=(i_1,\ldots,i_N)\in\prod_{n=1}^N[I_n]$ selects a tensor entry, while the channel multi-index $\v{p}=(p_1,\ldots,p_N)\in\prod_{n=1}^N[P_n]$ selects a core entry.
For a fixed noise level $\nu>0$, the latent tensor and its noisy observation can be expressed as
\begin{align}
  [\ten{Z}]_{\v{i}}
  &=\sum_{\v{p}}\ten{C}_{\v{p}}
    \prod_{n=1}^N[\m{A}_n]_{i_n p_n},
    \label{eq:planted-model}\\
  [\ten{Y}]_{\v{i}}
  &=[\ten{Z}]_{\v{i}}+\sqrt{\nu_I}\,[\ten{G}]_{\v{i}},
  \qquad \nu_I=\nu I^{N-1},
  \label{eq:observation-model}
\end{align}
where $\ten{G}$ has independent and identically distributed (i.i.d.) standard
Gaussian entries.
After division by $I^{(N-1)/2}$, \eqref{eq:observation-model} has the
conventional dense tensor-inference normalization \citep{montanari2014statistical,lesieur2017statistical,kadmon2018statistical}. 
Equation~\eqref{eq:planted-model} is a fixed-core Tucker signal
\citep{tucker1966some,kolda2009tensor}.

\subsection{Finite-system AMP recursion}
\label{sec:finite-amp-recursion}

Given the observation $\ten{Y}$, an initialization $\m{X}^0=(\m{X}_n^0)_{n=1}^N$, and the same core $\ten{C}$ used in the data-generating model \eqref{eq:planted-model}, AMP alternates an effective-field update with rowwise denoising.  
In mode $n$, the algorithm maintains a factor iterate $\m{X}_n^t\in\R^{I_n\times P_n}$, representing its iteration-$t$ estimate of $\m{A}_n$, and an effective field $\m{B}_n^t\in\R^{I_n\times P_n}$.
The row denoiser $f_{n,t}:\R^{P_n}\times\mathbb S_+^{P_n}\to\R^{P_n}$ maps a row of the effective field and a covariance parameter shared by all rows in that mode to the corresponding row of the next factor iterate $\m{X}_n^{t+1}$, where $\mathbb S_+^{P_n}$ is the cone of real symmetric positive-semidefinite $P_n\times P_n$ matrices.

For a mode-indexed tuple, the subscript $\minusn$ deletes its $n$th component, so $\v{i}_{\minusn}=(i_m)_{m\ne n}$ and $\v{p}_{\minusn}=(p_m)_{m\ne n}$.  
Set $\m{X}_n^{-1}=0$ and $\m{\Omega}_{n,I}^0=0$.
For $t\geq0$, the mode-$n$ update is
\begin{align}
 [\m{B}_n^t]_{i_n,\cdot}
 &=\frac{1}{\nu_I}\sum_{\v{i}_{\minusn}}
   [\ten{Y}]_{\v{i}}(\v{\phi}_{n,\v{i}_{\minusn}}^t)^\T
   -[\m{X}_n^{t-1}]_{i_n,\cdot}\m{\Omega}_{n,I}^t,
 \label{eq:amp-field}\\
 [\m{X}_n^{t+1}]_{i_n,\cdot}
 &=f_{n,t}([\m{B}_n^t]_{i_n,\cdot},\m{K}_{n,I}^{t,t}),
 \label{eq:amp-denoiser}
\end{align}
where $\v{\phi}_{n,\v{i}_{\minusn}}^t$ is the partial core contraction entering the field update, $\m{K}_{n,I}^{t,t}$ is the covariance input to the denoiser, and $\m{\Omega}_{n,I}^t$ is the Onsager reaction matrix.  
The subtracted product $[\m{X}_n^{t-1}]_{i_n,\cdot}\m{\Omega}_{n,I}^t$ is the Onsager correction.

For each complementary ambient multi-index $\v{i}_{\minusn}$, the entries of $\v{\phi}_{n,\v{i}_{\minusn}}^t\in\R^{P_n}$ are
\begin{equation}
 [\v{\phi}_{n,\v{i}_{\minusn}}^t]_{p_n}
 =\sum_{\v{p}_{\minusn}}\ten{C}_{p_n,\v{p}_{\minusn}}
   \prod_{m\ne n}[\m{X}_m^t]_{i_m p_m}.
 \label{eq:core-feature}
\end{equation}

The covariance input is computed as the noise-scaled Gram matrix of the contracted features,
\[
 \m{K}_{n,I}^{t,t}
 :=\frac{1}{\nu_I}\sum_{\v{i}_{\minusn}}
   \v{\phi}_{n,\v{i}_{\minusn}}^t
   (\v{\phi}_{n,\v{i}_{\minusn}}^t)^\T
 \in\mathbb S_+^{P_n}.
\]
This Gram matrix admits the exact finite-system overlap representation
\begin{equation}
 \m{K}_{n,I}^{t,t}
 =\cK_{n,I}(\m{Q}_I^{t,t}),
 \label{eq:empirical-covariance-input}
\end{equation}
where $\m{Q}_I^{s,t}=(\m{Q}_{m,I}^{s,t})_{m=1}^N$ collects across modes the
iterate overlaps
\begin{equation}
  \m{Q}_{n,I}^{s,t}=\frac{1}{I_n}(\m{X}_n^s)^\T\m{X}_n^t,
  \qquad 0\leq s,t.
  \label{eq:empirical-overlaps}
\end{equation}
The finite-system core-induced covariance map $\cK_{n,I}$ acts on any matrix tuple
$\m{E}=(\m{E}_m)_{m=1}^N$ with $\m{E}_m\in\R^{P_m\times P_m}$.  
To specify its entries, use $\v{r}=(r_1,\ldots,r_N)\in\prod_{m=1}^N[P_m]$ as a second channel multi-index alongside $\v{p}$. 
$p_n$ and $r_n$ index the row and column of the resulting mode-$n$ matrix:
\begin{equation}
  [\cK_{n,I}(\m{E})]_{p_n r_n}
  =\alpha_{n,I}
   \sum_{\v{p}_{\minusn},\v{r}_{\minusn}}
   \ten{C}_{p_n,\v{p}_{\minusn}}
   \ten{C}_{r_n,\v{r}_{\minusn}}
   \prod_{m\ne n}\m{E}_m[p_m,r_m],
  \label{eq:finite-core-induced-map}
\end{equation}
where $I_{\minusn}=\prod_{m\ne n}I_m$ and $\alpha_{n,I}=I_{\minusn}/\nu_I$. 

For $t\geq1$, the preceding denoising step supplies the average denoiser Jacobian.  
Under the convention $\delta f=\delta\v{b}\,\m{J}$, it is
\begin{equation}
 \overline{\m{J}}_{n,I}^{t}
 =\frac{1}{I_n}\sum_{i_n=1}^{I_n}
 D_{\v{b}}f_{n,t-1}
 \bigl([\m{B}_n^{t-1}]_{i_n,\cdot},\m{K}_{n,I}^{t-1,t-1}\bigr),
 \label{eq:average-jacobian}
\end{equation}
where $D_{\v{b}}f_{n,t-1}$ denotes the denoiser Jacobian with respect to its
field argument, with the covariance input held fixed.

Since $\cK_{n,I}$ is linear in each complementary overlap,
$D_m\cK_{n,I}(\m{Q})[\m{H}]$ is obtained by replacing the $m$th input
$\m{Q}_m$ with $\m{H}\in\R^{P_m\times P_m}$ in
\eqref{eq:finite-core-induced-map}, for $m\ne n$.
The Onsager reaction matrix is
\begin{equation}
 \m{\Omega}_{n,I}^t
 =\sum_{m\ne n}
 D_m\cK_{n,I}(\m{Q}_I^{t-1,t})
 [\overline{\m{J}}_{m,I}^t],
 \label{eq:empirical-reaction}
\end{equation}
where $D_m\cK_{n,I}$ denotes the \Frechet{} derivative with respect to the
mode-$m$ overlap argument.

With the stated initialization, equations~\eqref{eq:amp-field}--\eqref{eq:empirical-reaction} recursively determine the finite-system trajectory.

\section{State Evolution and the Onsager Principle}
\label{sec:main-results}

The same core-induced map governs the finite-system signal contribution and Gaussian covariance, while its derivatives generate the chain-rule Onsager reaction. 
Appendix~\ref{app:covariance-response} relates this derivative--response form to bilinear and linear AMP.

\subsection{Finite-system calculus and the population map}

Section~\ref{sec:finite-amp-recursion} already expresses the covariance input
and reaction matrix through iterate overlaps and average denoiser Jacobians.
Characterizing the signal contribution requires one additional quantity
unavailable to the algorithm, the signal overlap and its mode tuple:
\begin{equation}
  \m{M}_{n,I}^t=\frac{1}{I_n}\m{A}_n^\T\m{X}_n^t,
  \qquad
  \m{M}_I^t=(\m{M}_{m,I}^t)_{m=1}^N.
  \label{eq:empirical-signal-overlap}
\end{equation}
Thus $\m{M}_{n,I}^t$ measures alignment with the planted factor, whereas
$\m{Q}_{n,I}^{s,t}$ in \eqref{eq:empirical-overlaps} is computed from the AMP
trajectory alone.

\begin{proposition}[Finite-system core calculus]
\label{prop:finite-calculus}
For any deterministic collection of mode iterates, the signal
contribution to \eqref{eq:amp-field} is
$[\m{A}_n]_{i_n,\cdot}\cK_{n,I}(\m{M}_I^t)$.
For any $s,t$ and fixed output row, the time-$s$ and time-$t$ Gaussian
contractions generated by these arrays have cross-time covariance
$\cK_{n,I}(\m{Q}_I^{s,t})$.
The reaction in \eqref{eq:empirical-reaction} is exactly the chain-rule
Onsager reaction matrix induced by this covariance kernel.
\end{proposition}

Appendix~\ref{app:finite-algebra} proves these frozen-input identities.
Theorem~\ref{thm:main} handles the
dependencies created by adaptive AMP iterates.

The proportional-growth condition \eqref{eq:aspect-ratios} gives
$\alpha_{n,I}\to\alpha_n=(\nu c_n)^{-1}$.
Replacing $\alpha_{n,I}$ by this limit in
\eqref{eq:finite-core-induced-map} defines the population core-induced covariance map $\cK_n$ and its
derivatives.  The finite-system identities in
Proposition~\ref{prop:finite-calculus} then lead to the
representative-row recursion below, in which finite-system overlaps are
replaced by population moments.

\subsection{State evolution}

We impose the following regularity conditions.

\begin{assumption}
\label{ass:regularity}
The core, channel dimensions, denoisers, and horizon are deterministic and
fixed, and updates are synchronous.  Planted rows are i.i.d. within each mode,
independent across modes and of $\ten{G}$, and have a finite moment of some
order greater than four.  The initialization may depend on all planted arrays,
but the planted arrays and the initialization are jointly independent of $\ten{G}$.  The
modewise empirical row laws of the planted--initial pairs converge in
Wasserstein--$2$, in probability, to deterministic laws represented by
$(\v{a}_n,\v{x}_n^0)$. The row maps are continuously differentiable in their
field argument. Their field and covariance dependence satisfies the Lipschitz,
Jacobian, and linear-growth bounds in Appendix~\ref{app:assumptions}.
\end{assumption}

For any time-indexed object, a superscript $s:t$ denotes the ordered history
from time $s$ through $t$, with row extraction applied componentwise.
Starting from the limiting pairs $(\v{a}_n,\v{x}_n^0)$, construct the
synchronous recursion for $t=0,\ldots,T$.  Appendix~\ref{app:finite-algebra}
shows that the block matrix
$(\m{K}_n^{s,\ell})_{0\leq s,\ell\leq t}$ is positive semidefinite, so the
centered jointly Gaussian residual history $\v{u}_n^{0:t}$ below is well
defined.  For
$0\leq s,\ell\leq t$, one SE step is
\begin{align}
 \m{M}_n^t
 &=\E[\v{a}_n^\T\v{x}_n^t],&
 \m{Q}_n^{s,\ell}
 &=\E[(\v{x}_n^s)^\T\v{x}_n^\ell],
 \label{eq:se-order-parameters}\\
 \m{\Theta}_n^t
 &=\cK_n(\m{M}_1^t,\ldots,\m{M}_N^t),&
 \m{K}_n^{s,\ell}
 &=\cK_n(\m{Q}_1^{s,\ell},\ldots,\m{Q}_N^{s,\ell}),
 \label{eq:se-mean-covariance}\\
 \v{u}_n^{0:t}
 &\sim\mathcal N\!\left(0,(\m{K}_n^{s,\ell})_{0\leq s,\ell\leq t}\right),&
 \v{u}_n^{0:t}
 &\text{ is independent of }(\v{a}_n,\v{x}_n^0),
 \label{eq:se-innovation-covariance}\\
 \v{b}_n^t
 &=\v{a}_n\m{\Theta}_n^t+\v{u}_n^t,&
 \v{x}_n^{t+1}
 &=f_{n,t}(\v{b}_n^t,\m{K}_n^{t,t}),
 \label{eq:se-field-update}
\end{align}

where $\m{M}^t=(\m{M}_m^t)_m$ and
$\m{Q}^{s,\ell}=(\m{Q}_m^{s,\ell})_m$ are the mode tuples.  For each mode
$n$, the matrices $\m{M}_n^t$, $\m{Q}_n^{s,\ell}$, and $\m{K}_n^{s,\ell}$
have size $P_n\times P_n$, with
$\m{Q}_n^{\ell,s}=(\m{Q}_n^{s,\ell})^\T$ and
$\m{K}_n^{\ell,s}=(\m{K}_n^{s,\ell})^\T$.

The same SE recursion also determines the average denoiser Jacobians and
Onsager reaction matrices in the limit.
For $1\leq t\leq T$,
\begin{equation}
 \overline{\m{J}}_n^t
 =\E[D_{\v{b}}f_{n,t-1}(\v{b}_n^{t-1},\m{K}_n^{t-1,t-1})],
 \qquad
 \m{\Omega}_n^t
 =\sum_{m\ne n}
 D_m\cK_n(\m{Q}^{t-1,t})[\overline{\m{J}}_m^t].
 \label{eq:population-reaction}
\end{equation}
Pseudo-Lipschitz tests of order two are defined in Appendix B, with time histories concatenated as their arguments.

\begin{theorem}[Fixed-horizon state evolution]
\label{thm:main}
Under Assumption~\ref{ass:regularity} and the aspect-ratio regime
\eqref{eq:aspect-ratios}, consider the model
\eqref{eq:planted-model}--\eqref{eq:observation-model} and the AMP recursion
\eqref{eq:amp-field}--\eqref{eq:empirical-reaction}, using the same core
$\ten{C}$ as the data-generating model.  For every fixed
$T$, mode $n$, and pseudo-Lipschitz order-$2$ function $\psi$,
\begin{equation}
 \frac{1}{I_n}\sum_{i_n=1}^{I_n}
 \psi\!\left(
   [\m{A}_n]_{i_n,\cdot},
   [\m{X}_n^{0:T+1}]_{i_n,\cdot},
   [\m{B}_n^{0:T}]_{i_n,\cdot}
 \right)
 \xrightarrow{\Prob}
 \E\psi(\v{a}_n,\v{x}_n^{0:T+1},\v{b}_n^{0:T}).
 \label{eq:pl2-convergence}
\end{equation}
The limiting law is the recursion \eqref{eq:se-order-parameters}--\eqref{eq:se-field-update}.
Moreover, the empirical signal and iterate overlaps and the covariance
inputs used by the denoisers converge jointly over the fixed modes and times:
\begin{equation}
 \max_{\substack{n\in[N]\\0\leq t\leq T}}
 \norm{\m{M}_{n,I}^t-\m{M}_n^t}
 +\max_{\substack{n\in[N]\\0\leq s,t\leq T}}
 \norm{\m{Q}_{n,I}^{s,t}-\m{Q}_n^{s,t}}
 +\max_{\substack{n\in[N]\\0\leq t\leq T}}
 \norm{\m{K}_{n,I}^{t,t}-\m{K}_n^{t,t}}
 \xrightarrow{\Prob}0.
 \label{eq:coefficient-convergence}
\end{equation}
The empirical average denoiser Jacobians and Onsager reaction matrices converge
to their SE counterparts in \eqref{eq:population-reaction}:
\begin{equation}
 \max_{\substack{n\in[N]\\1\leq t\leq T}}
 \left\{
 \norm{\overline{\m{J}}_{n,I}^t-\overline{\m{J}}_n^t}
 +\norm{\m{\Omega}_{n,I}^t-\m{\Omega}_n^t}
 \right\}
 \xrightarrow{\Prob}0.
 \label{eq:reaction-convergence}
\end{equation}
\end{theorem}

In particular, squared-error tests give the SE limits of factor mean-squared
error (MSE), and the
exact factorization in Appendix~\ref{app:finite-algebra} then yields the
corresponding tensor-reconstruction MSE limit.  The result applies to
both non-Bayesian denoisers and Bayesian denoisers with misspecified priors or
noise parameters, provided they satisfy Assumption~\ref{ass:regularity}.

\paragraph{Connection to diagonal-core tensor AMP.}
For the equality-indicator diagonal CP core, when all channel dimensions
$P_n$ are equal, the finite-system and population maps reduce to modewise
Hadamard products:
\begin{equation}
  \cK_{n,I}(\m{E})=\alpha_{n,I}\bigodot_{m\ne n}\m{E}_m,
  \qquad
  \cK_n(\m{E})=\alpha_n\bigodot_{m\ne n}\m{E}_m,
  \label{eq:cp-map-reduction}
\end{equation}
where $\bigodot$ denotes the entrywise (Hadamard) product over the indicated modes.
Appendix~\ref{app:diagonal-cp-core} derives the corresponding Hadamard-product Onsager reaction.
The Bayes-matched corollary in
Appendix~\ref{app:bayes-matched-reduction} gives the precise conditions under
which $\m{M}_n^t=\m{Q}_n^{t,t}$ propagates.  Under the additional factorization
and diagonality conditions stated there, its single-time equations have the
same Gaussian-channel form as the dynamic mean-field equations of
\citet{kadmon2018statistical}, and the aspect-ratio normalization is specified by
\eqref{eq:cp-map-reduction}.  Theorem~\ref{thm:main} proves convergence for
this specialization.

\paragraph{Beyond signal-overlap closure.}
Outside the Bayes-matched (Nishimori) manifold, signal overlaps alone need not
close the recursion: Appendix~\ref{app:off-nishimori} gives admissible initial
laws with identical signal overlaps but different field and iterate laws.
Mixed-time overlaps also cannot generally be replaced by current-time ones.
In the scalar three-mode example of Appendix~\ref{app:mixed-time-discrepancy},
$\alpha_n=1$, $Q_n^{0,1}=\overline J_n^1=1/\sqrt{2}$, and $Q_n^{1,1}=1$,
so the exact reaction is $\Omega_n^1=1$ but the current--current substitute
is $\sqrt{2}$.

\subsection{Proof architecture}
\label{sec:proof-architecture}

Appendix~\ref{app:serialization} embeds mode blocks as symmetric-tensor species
and serializes vector channels into scalar queries. Conditioning on adaptive
queries from the same tensor is the central difficulty. For a fixed query stack
$F\in\R^{d\times u}$, $\mathcal A_F$ maps Gaussian coefficients to stacked gradient responses.
For fixed $N\geq3$, suppose the eigenvalues of the normalized query Gram
matrix $F^\top F/d$ and the species interaction amplitudes in the auxiliary
system lie between positive constants independent of $d$. Then
\[
 c\operatorname{Id}\preceq\mathcal A_F\mathcal A_F^*
 \preceq C\operatorname{Id},\qquad 0<c\leq C<\infty,
\]
where $\mathcal A_F^*$ is the Euclidean/Frobenius adjoint and
$\operatorname{Id}$ is the stacked-response identity. The bounds $c,C$ are
independent of $d$ (Lemma~\ref{lem:source-observation-coercivity}).
We follow the Gaussian-conditioning strategy of
\citet{huang2024optimization}. The pure-degree lower bound uses the index
repeated $N-1$ times to identify the query direction after symmetrization
(Lemma~\ref{lem:symmetrized-query-injectivity}). At $N=2$, skew-symmetric
directions lie in the kernel. For $N\geq3$, the bound controls the conditioning
inverse. Integration by parts then identifies the Onsager term from the
finite-rank covariance correction and gives the nondegenerate source row law
(Appendix~\ref{app:pure-degree-source-se}).

Same-degree Gaussian fill and independent query dither
regularize sparse interactions and singular histories. Continuity over any fixed
number of iterations lets us remove both perturbations. Conditioning on planted--initial arrays handles
their empirical Wasserstein--$2$ limits. Theorem~\ref{thm:pure-degree-source-se}
and Appendix~\ref{app:source-native-identification} identify the source limit
with the recursion in the original coordinates with population coefficients.
Appendix~\ref{app:transfer} restores the finite-system Gaussian normalization and
couples this recursion to AMP with empirical coefficients, proving Theorem~\ref{thm:main}.

\section{Consequences of the Joint Row Law}
\label{sec:consequences}

The results below follow from the joint row law in Theorem~\ref{thm:main}
through continuous moment functionals, conditioning, and finite-family arguments.

\subsection{Representation statistics}
\label{sec:representation-consequences}

The joint row law determines statistics used in canonical correlation analysis
(CCA) and affine probing
\citep{alain2017understanding,raghu2017svcca,kornblith2019similarity}.
Empirical means, covariances, and cross-covariances between planted rows and AMP
iterates converge. With covariance nondegeneracy, this gives consistent
estimates of canonical correlations and population risks of affine probes
for noisy linear functions of the centered latent rows.
Appendix~\ref{app:representation-consequences} gives the full statement and
formulas, and Appendix~\ref{app:representation-experiments} evaluates the predictions.

\subsection{Finite-family selection and terminal readouts}
\label{sec:frozen-selection}

For a fixed finite family of admissible AMP recursions, the joint row law gives
simultaneous convergence of row-history losses that are pseudo-Lipschitz of
order two.

\begin{corollary}[Finite-family loss convergence and selection]
\label{cor:finite-family-selection}
Fix $N_{\mathrm{cand}}<\infty$ candidate AMP recursions, each with deterministic
row maps satisfying Assumption~\ref{ass:regularity}, and evaluate them on the
same admissible model realization and initialization.  Then
\begin{equation}
 \max_{1\leq j\leq N_{\mathrm{cand}}}
 \abs{\widehat L_{I,j}-L_j}
 \xrightarrow{\Prob}0,
 \label{eq:finite-family-uniform-loss}
\end{equation}
where $\widehat L_{I,j}$ denotes the empirical pseudo-Lipschitz row-history
loss and $L_j$ its SE population counterpart.
If $j^\star=\arg\min_jL_j$ is unique, any empirical minimizer $\widehat j_I$
chosen by a measurable rule for breaking ties satisfies $\Prob(\widehat j_I=j^\star)\to1$.
\end{corollary}

Appendix~\ref{app:finite-family-selection} defines these losses and proves the
corollary.
Conditioning extends the conclusions to admissible row maps and finite panels
selected independently of the model and initialization randomness used for
evaluation and held fixed across ambient sizes. Appendix~\ref{app:representation-consequences}
gives the precise conditions for these conditional statements and the
additional score-consistency requirement for selection by Monte Carlo SE scores.

We can also hold the AMP recursion fixed and compare terminal readouts of its
initialization and effective-field history. With column-concatenated histories and fixed
$\m{W}_n^{\mathrm{out}}\in\R^{(T+2)P_n\times P_n}$, define
\begin{equation}
 \m{H}_{n,I}=[\m{X}_n^0,\m{B}_n^{0:T}],
 \qquad
 \widehat{\m{A}}_n=\m{H}_{n,I}\m{W}_n^{\mathrm{out}}.
 \label{eq:terminal-readout}
\end{equation}
For each fixed readout, squared estimation error is pseudo-Lipschitz of order two.
Corollary~\ref{cor:history-readout} extends the loss and selection conclusions
to independently fitted readouts frozen across sizes.

For the zero-mean setting of the experiments, the SE row
$\v{h}_n=(\v{x}_n^0,\v{b}_n^{0:T})$ determines the population ridge fit
\begin{equation}
 \m{W}_{n,\lambda}^{\mathrm{out}}
 =\bigl(\E[\v{h}_n^\T\v{h}_n]+\lambda\m{I}_{(T+2)P_n}\bigr)^{-1}
    \E[\v{h}_n^\T\v{a}_n],\qquad \lambda>0,
 \label{eq:terminal-ridge-readout}
\end{equation}
where $\m{I}_{(T+2)P_n}$ is the identity. Positive ridge permits singular
history Grams. In the experiments, independent SE samples estimate the
moments, separate samples score candidates, and the fitted matrices are
frozen before finite-system evaluation.

\FloatBarrier
\section{Numerical Validation}
\label{sec:experiments}

We compare fixed-horizon SE with finite-system trajectories and use Monte
Carlo SE (MC-SE) to fit and select terminal readouts.
In the synthetic experiments, observations follow \eqref{eq:observation-model}.
AMP updates all modes synchronously from an initialization correlated with
the planted factors but independent of $\ten{G}$.
Appendix~\ref{app:experiment-details} gives full settings and supplementary results.

\subsection{State-evolution validation}

\begin{figure}[!htb]
\centering
\includegraphics[width=\linewidth]{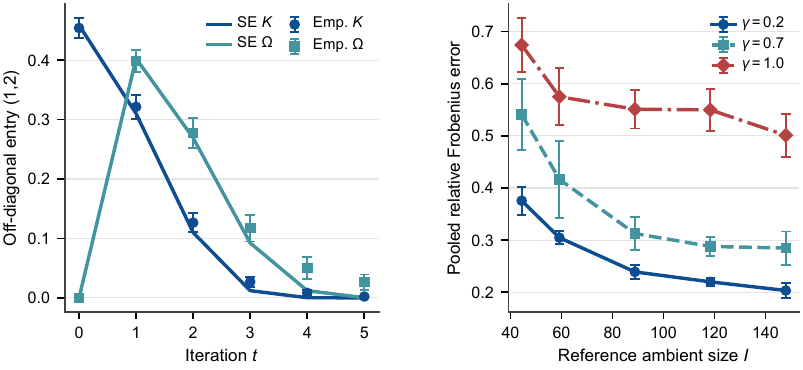}
\caption{General-core SE validation ($N=3$, $P_n=2$, $T=5$).
Left: mode-$1$ off-diagonal empirical and SE coefficients at $\gamma=0.7$.
Right: relative Frobenius error in history overlaps versus size, pooled over
modes and time pairs within each run, then averaged across runs.
MC-SE predictions use $120{,}000$ representative rows per mode.
Bars show one standard error over $30$ realizations.}
\label{fig:core-phenomena}
\end{figure}

The first study uses $N=3$, $P_1=P_2=P_3=2$, and $T=5$.
Our non-diagonal family sets
$\ten{C}_{111}=\ten{C}_{222}=1$ and
$\ten{C}_{122}=\ten{C}_{212}=\ten{C}_{221}=\gamma\in[0,1]$, with all other entries
zero.  Since $\normF{\ten{C}}^2=2+3\gamma^2$, varying $\gamma$ changes both
cross-channel interactions and core magnitude.  At $\gamma=0.7$, $\nu=0.6$,
and dimensions $(120,150,180)$,
the left panel of Figure~\ref{fig:core-phenomena} compares the mode-$1$
off-diagonal entries of the empirical covariance input and Onsager reaction
matrix with SE values over $30$ seeds.

In Figure~\ref{fig:core-phenomena} (right), the pooled
relative Frobenius errors of the $\m{M},\m{Q}$ histories decrease overall
with size. At $(120,150,180)$, the mean errors are $0.203$, $0.285$, and
$0.501$ for $\gamma=0.2,0.7,1$, respectively.
To separate coupling from signal energy, we repeated the five-size simulation
with each core rescaled to $\normF{\ten{C}}^2=3.47$. Under the standard
Gaussian planted-row law, this fixes $\E[([\ten{Z}]_{\v{i}})^2]$ across $\gamma$
at each size. At the largest size, the corresponding mean errors were
$0.271$, $0.285$, and $0.310$. The gap between $\gamma=1$ and $0.2$
thus fell from $0.298$ to $0.039$. Even at equal
energy, individual runs still deviate appreciably from SE
(Appendix~\ref{app:equal-energy}). Appendix~\ref{app:experiment-details}
defines the error and provides extended-size and order-four results.
\paragraph{Unequal channels and covariance-dependent updates.}
We also test $(P_1,P_2,P_3)=(2,3,4)$ with a fixed $2\times3\times4$ core
and the row map $f_n(\v{b},\m{S})=\v{b}(\m{I}_{P_n}+\m{S})^{-1}$,
at $T=3$ and $\nu=0.6$. Table~\ref{tab:unequal-covariance-calibration}
compares statistics of the full history with deterministic SE predictions
computed from Gaussian moments. The mean errors decrease across sizes, although covariance
discrepancies remain appreciable. Appendix~\ref{app:unequal-covariance-validation}
specifies the core and initialization.

\begin{table}[!htb]
\caption{Fixed-horizon calibration with unequal channel dimensions and
covariance-dependent Gaussian row maps.  Entries are mean pooled relative
Frobenius errors against deterministic SE, with one standard error across
30 realizations. Appendix~\ref{app:unequal-covariance-validation} gives the
pooling ranges.}
\label{tab:unequal-covariance-calibration}
\centering
\setlength{\tabcolsep}{3pt}
\begin{tabular}{cccccc}
\toprule
\shortstack{Ambient\\dimensions} & $\m{M}$ & $\m{Q}$ & $\m{K}$ & $\overline{\m{J}}$ & $\m{\Omega}$ \\
\midrule
$(36,45,54)$ & $0.483\pm0.022$ & $0.478\pm0.034$ & $0.590\pm0.076$ & $0.103\pm0.010$ & $0.360\pm0.038$ \\
$(72,90,108)$ & $0.397\pm0.022$ & $0.434\pm0.034$ & $0.585\pm0.078$ & $0.089\pm0.008$ & $0.275\pm0.029$ \\
$(120,150,180)$ & $0.287\pm0.018$ & $0.304\pm0.029$ & $0.390\pm0.061$ & $0.063\pm0.007$ & $0.190\pm0.023$ \\
\bottomrule
\end{tabular}
\end{table}

\paragraph{Factorized reaction computation.}
Appendix~\ref{app:reaction-factorization-experiment} compares the factorized
and row-explicit reactions. Their maximum relative discrepancy is
$1.65\times10^{-15}$. At $(120,150,180)$, the mean reaction-only speedup is
$14.10\times$. The timings exclude field contraction and denoising, isolating
the computational benefit of modewise overlap and Jacobian summaries.

\subsection{SE-calibrated terminal history readouts}
\label{sec:history-readout-experiment}

We fit the terminal readouts of Section~\ref{sec:frozen-selection} without
changing AMP. We use $X^0$ alone, $[X^0,B^0]$ (initialization and first
field), or $[X^0,B^{0:3}]$ (full history).
At $\gamma=0.7$ and $T=3$, the fixed, untrained $\tanh$ row map
in Appendix~\ref{app:history-readout-experiment} and the initialization are shared across
$\nu\in\{0.05,0.1,0.2,0.5\}$.
Four ridge strengths per feature set give twelve candidates.

Separate SE samples from the specified generative model are used for fitting,
selection by factor MSE, and held-out loss prediction. The fitted readout
matrices are held fixed across three ambient sizes, with $30$ paired
finite-system realizations per setting. The principal baseline is the analytic
Gaussian estimator based on $X^0$ alone (calibrated initialization).

\begin{figure}[!htb]
\centering
\includegraphics[width=\linewidth]{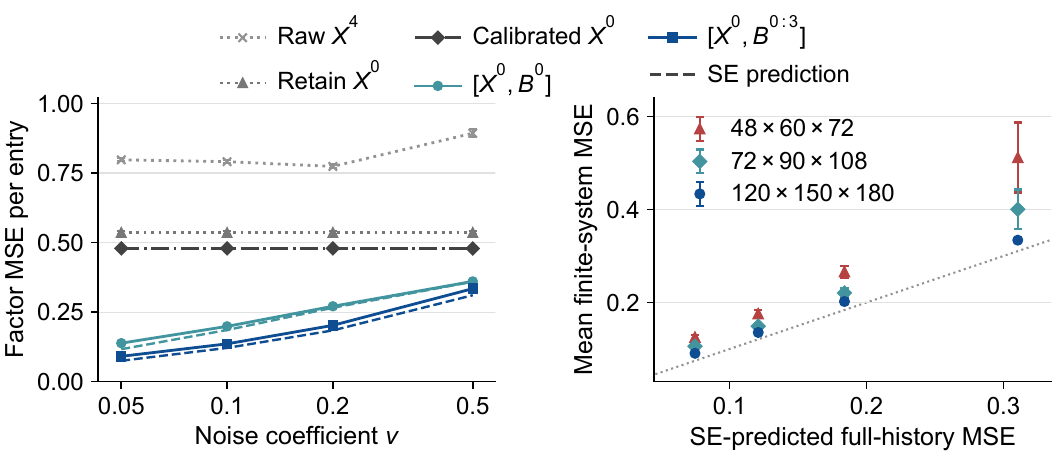}
\caption{SE-calibrated terminal readouts ($T=3$). Independent MC-SE scores
select each family's ridge and full history overall at all four noise levels.
Left: factor MSE at $(120,150,180)$, with dashed held-out SE predictions.
Raw $X^4$ denotes the final uncalibrated iterate. Right: empirical full-history
MSE versus SE predictions at three sizes. The dotted line is the identity.
Bars show one standard error over $30$ realizations.}
\label{fig:history-readout}
\end{figure}

At $(120,150,180)$, the full-history readout lowers
mean factor MSE relative to calibrated initialization at all four noise
levels (Figure~\ref{fig:history-readout}). At $\nu=0.05$, factor MSE falls
from $0.4788$ to $0.0907$, compared with $0.1380$ for $[X^0,B^0]$.
Among the twelve candidates, the SE choice also
minimizes empirical mean factor MSE at both larger sizes for
$\nu=0.05,0.1,0.2$. At the smallest size and $\nu=0.5$, however, SE predicts
$0.310$ for full history, versus observed MSEs $0.512$ (full history) and
$0.367$ ($[X^0,B^0]$). Appendix~\ref{app:history-readout-experiment} gives the full
results. Gains arise from terminal readout, while raw final iterates remain
worse than initialization.

\paragraph{Comparison with Tucker reconstruction.}
We used the normalized mean squared error (NMSE) of the reconstructed tensor
to compare the frozen readout, selected by factor MSE, with higher-order
orthogonal iteration (HOOI) at rank $(2,2,2)$. At each noise level, Table~\ref{tab:paired-tucker-main} reports
the mean tensor NMSE over the same 30 test tensors of size $(120,150,180)$.
The readout uses the known core, whereas HOOI estimates its own.
At $\nu=0.2$, the means were $0.484$ for the readout and
$0.548$ for HOOI initialized from the same informative factor subspaces.
At $\nu=0.05$, mean tensor NMSE was $0.101$ for
warm-start HOOI, $0.2310$ for the readout, and $0.8669$ for calibrated
initialization.
Appendix~\ref{app:paired-tucker} gives the HOOI initializations and stopping criterion.

\begin{table}[!htb]
\centering
\caption{Tensor NMSE for the selected terminal readout and rank-$(2,2,2)$ Tucker
reconstruction at $(120,150,180)$. Each entry averages the same 30
realizations per noise level. Warm-start HOOI uses the column spaces of $X^0$.}
\label{tab:paired-tucker-main}
\begin{tabular}{ccccc}
\toprule
$\nu$ & Calibrated $X^0$ & Full history & HOOI (spectral) & HOOI (warm)\\
\midrule
0.50 & 0.867 & 0.859 & 3.197 & 2.054\\
0.20 & 0.867 & 0.484 & 1.085 & 0.548\\
0.10 & 0.867 & 0.324 & 0.430 & 0.223\\
0.05 & 0.867 & 0.231 & 0.101 & 0.101\\
\bottomrule
\end{tabular}
\end{table}
\FloatBarrier

\section{Conclusion and Limitations}
\label{sec:conclusion}

We establish state evolution for asymmetric multilinear AMP with a general core
and empirical coefficients, characterizing the joint row law within each mode
for any fixed number of iterations. The resulting factorization
identifies the mixed-time Onsager reaction required by this limit, and the
recursion closes without a Bayes-matched overlap identity.
The joint history law determines moment-based statistics and frozen-readout
losses, supporting SE-calibrated estimation from a fixed AMP trajectory.

Theorem~\ref{thm:main} establishes convergence in probability at each fixed
horizon but gives no rate as the ambient dimensions grow. Under
Assumption~\ref{ass:regularity}, the empirical law of the planted--initial row
pairs may converge arbitrarily slowly in Wasserstein--$2$. For example, if
$X_i^0=A_i+1/\log(2+I)$ in a scalar channel, the time-zero test
$\psi(a,x^0)=x^0-a$ has empirical mean $1/\log(2+I)$ and limiting mean zero.
Additionally, we do not address long-time stability or derive finite-sample bounds for
prediction and selection.
Missing observations, unknown cores, and growing channel
dimensions lie outside the scope of Theorem~\ref{thm:main}.
Appendix~\ref{app:known-core} discusses how the analysis might extend to
Bernoulli observation masks and to cores estimated from~independent~data.

\clearpage

\phantomsection
\section*{Reproducibility Statement}
\addcontentsline{toc}{section}{Reproducibility Statement}
The assumptions and complete proofs of the new results are provided in the
appendices.
A Lean~4 proof checks a formalization of Theorem~\ref{thm:main}, including
its joint row law and empirical coefficient limits.
Appendix~\ref{app:experiment-details} records the experimental settings,
seeds, and diagnostics. Experimental code and the Lean~4 formalization:
\url{https://github.com/BingyangCheng/Tensor_AMP_SE}.

\phantomsection
\section*{AI Use Statement}
\addcontentsline{toc}{section}{AI Use Statement}
Generative AI tools assisted in proof auditing, experimental design and interpretation, code implementation and debugging, and manuscript polishing. 
Numerical results were generated using simulation scripts. 
The authors are solely responsible for all mathematical statements, interpretations, source code, experimental outcomes, and the final manuscript.

\phantomsection
\section*{Acknowledgments}
\addcontentsline{toc}{section}{Acknowledgments}
This work was supported in part by the Zhejiang Provincial Natural Science Foundation of China under Grant No. LR26F010004.

\setlength{\bibsep}{5pt plus 1pt minus 1pt}
\bibliography{references}
\bibliographystyle{arxiv_refs}

\clearpage
\appendix
\addtocontents{toc}{\protect\setcounter{tocdepth}{2}}
\begingroup
\renewcommand{\contentsname}{Appendix Contents}
\tableofcontents
\endgroup
\clearpage

\section{Detailed Comparison with Prior Work}
\label{app:related-work}

This appendix supplements Section~\ref{sec:related-work} by placing the results in the broader context of matrix AMP, tensor inference, and computation at fixed depth.

\paragraph{Matrix AMP foundations and structured extensions.}
Beyond the Gaussian-matrix results discussed in Section~\ref{sec:related-work},
algorithmic relatives include generalized AMP (GAMP), bilinear generalized
AMP (BiG-AMP), low-rank matrix AMP, and multi-layer bilinear AMP
\citep{rangan2011generalized,parker2014bilinear,matsushita2013low,
montanari2021estimation,zou2021multi}.
Further extensions include compositional factor graphs \citep{baker2023tree},
iteration-dependent linear operators \citep{rossetti2025linear}, invariant
matrix ensembles, vector nonlinearities, spectral initialization, and mixed regression
\citep{fan2022approximate,venkataramanan2022estimation,
zhong2024approximate,tan2023mixed}, and universality results
based on matrix-AMP moment expansions encoded by tensor networks
\citep{wang2024universality}. Data-dependent spectral initialization has rigorous
guarantees in specific matrix and generalized-linear models
\citep{montanari2021estimation,mondelli2021approximate}, and classical Gaussian-matrix
AMP admits nonasymptotic concentration bounds \citep{rush2018finite}.
Our initialization, by contrast, is correlated with the planted factors but
independent of the Gaussian disorder tensor.

\paragraph{Tensor inference and core structure.}
Tensor inference includes threshold analyses for spiked models
\citep{montanari2014statistical,lesieur2017statistical,barbier2017layered},
statistical and computational guarantees for higher-order orthogonal
iteration (HOOI) \citep{zhang2018tensor}, and random-matrix characterizations
of truncated multilinear singular value decomposition and HOOI convergence
\citep{lebeau2025random}. Tensor GAMP covers tensor-ring inference
with CP and Tucker specializations \citep{li2025tensor}.
For partially observed tensors, CP-GAMP uses expectation--maximization
to learn the rank and noise power \citep{cheng2025large}.
CP-RAMP \citep{cheng2026rank} updates each factor row using its observed
neighborhood and adapts the rank by pruning components. Its formal SE
analysis assumes a fixed rank and known, Bayes-matched hyperparameters.
General-core tensor models are classical in Tucker decomposition
\citep{tucker1966some} and are reviewed by \citet{kolda2009tensor}.  This
literature supplies the statistical, algorithmic, and modeling background.
What remains is to establish the row law rigorously for any fixed number of
iterations of the vector recursion studied here, under full observation
and with a general core.

\paragraph{Fixed-depth computation and representation context.}
Algorithm unrolling and learned AMP motivate viewing finite trajectories as
representation maps \citep{gregor2010learning,borgerding2017amp,metzler2017learned}.
Related learning guarantees concern sparse-recovery unrolling
\citep{chen2022provable} and AMP-based denoising networks \citep{karan2024unrolled}.
Asymptotic analyses cover random weight-tied autoencoders \citep{li2019random},
multilayer AMP with convolutional designs \citep{daniels2022multi}, and
shallow feature learning \citep{defilippis2026scaling}.
SE-generated samples can train Bayesian denoiser surrogates
\citep{furudoi2026state}, while adaptive GAMP estimates prior and channel
parameters within the recursion \citep{kamilov2014approximate}.
Nonparametric teaching selects examples to accelerate training
\citep{zhang2024nonparametric,zhang2025nonparametric,zhang2026nonparametric},
with recent work using the neural tangent kernel to guide coordinate selection
for implicit neural representations \citep{zhang2026ntk}.
Selection can also target model parameters: $\kappa$-LoRA ranks pretrained
weight matrices by condition number to determine where to introduce low-rank
adapters \citep{wang2026kappa}.
Our results instead concern losses and selection for independently frozen
maps and readouts, not learning within the evaluated AMP trajectory.

\subsection{Known cores and extensions of the observation model}
\label{app:known-core}

For a three-mode tensor ring with fixed positive integer ranks
$(R_1,R_2,R_3)$, let $\ten{U}\in\R^{R_1\times I_1\times R_2}$,
$\ten{V}\in\R^{R_2\times I_2\times R_3}$, and
$\ten{W}\in\R^{R_3\times I_3\times R_1}$ denote its factor tensors. Then
\[
 [\ten{Z}]_{ijk}
 =\sum_{a=1}^{R_1}\sum_{b=1}^{R_2}\sum_{c=1}^{R_3}
   [\ten{U}]_{aib}[\ten{V}]_{bjc}[\ten{W}]_{cka}.
\]
Index the channels by pairs of ring indices in a fixed order, so that
$P_1=R_1R_2$, $P_2=R_2R_3$, and $P_3=R_3R_1$. The factor matrices in
\eqref{eq:planted-model} are given entrywise by
\[
 [\m{A}_1]_{i,(a,b)}=[\ten{U}]_{aib},\qquad
 [\m{A}_2]_{j,(b,c)}=[\ten{V}]_{bjc},\qquad
 [\m{A}_3]_{k,(c,a)}=[\ten{W}]_{cka}.
\]
The core $\ten{C}$ has entry $1$ exactly at channel triples of the form
$((a,b),(b,c),(c,a))$, and $0$ elsewhere. Thus the ring ranks and contraction
rule determine the core, while all three sets of factor rows are unknown.
\citet{chen2020nonlocal} use tensor rings on groups of similar
hyperspectral image patches.

When multiple instances share a core in common latent coordinates, one could
estimate it from independent tensor observations, for example by
expectation--maximization, and then freeze it for inference on a new instance.
Theorem~\ref{thm:main} assumes the update uses the data-generating core $\ten{C}$.
A possible extension for a consistent core estimate
$\widehat{\ten{C}}$ is to couple the two AMP paths on the
same observation and initialization, using the polynomial dependence of the
contractions on the core in the fixed-horizon stability argument of
Appendix~\ref{app:transfer}. With persistent mismatch, the signal mean involves
one copy of each core, whereas the noise covariance involves two copies of
$\widehat{\ten{C}}$. Fitting the core on the evaluation tensor introduces an
additional dependence on the Gaussian disorder.

For an independent Bernoulli observation mask of density $\rho$, the formal
matched CP-GAMP SE of \citet{cheng2025large} scales the effective
scalar-channel precision by $\rho$ at fixed overlaps. In our model, for
fixed queries, the expected Gram matrix of the features at observed entries,
without rescaling, equals $\rho$ times its fully observed value, where the
expectation is over the mask. Extending the row law
would require controlling the row-specific masked sums along adaptive queries
that reuse the mask and identifying their Onsager reaction. Growing time or
channel dimensions would likewise require bounds uniform in the number of
serialized queries and accumulated errors. Non-Gaussian disorder would require
an alternative to the exact Gaussian-conditioning step.

\section{Notation and Quantitative Assumptions}
\label{app:assumptions}

This appendix records the normalized row norm and the quantitative row-map
bounds used by the finite-system stability estimates, source reduction, and
oracle-to-empirical coupling in Appendices~\ref{app:finite-algebra}--\ref{app:transfer}.

Unqualified vector and matrix norms are Euclidean and Frobenius norms,
respectively.  A function $\psi:\R^d\to\R$ is pseudo-Lipschitz of order two,
or PL(2), if some $L<\infty$ satisfies
\begin{equation}
 |\psi(\v{v})-\psi(\v{w})|
 \leq L(1+\norm{\v{v}}+\norm{\v{w}})\norm{\v{v}-\v{w}}
 \quad\text{for all }\v{v},\v{w}.
 \label{eq:pl2-definition}
\end{equation}
Time histories are concatenated when passed to such a test.

For a mode-$n$ row array $\m{V}_n\in\R^{I_n\times d}$, write
\begin{equation}
 \norm{\m{V}_n}_n
 :=\left(\frac{1}{I_n}\normF{\m{V}_n}^2\right)^{1/2}.
 \label{eq:normalized-row-norm}
\end{equation}
The row-map condition used in the transfer is the following quantitative
version of Assumption~\ref{ass:regularity}.  For
$ \mathcal B_{n,K}^{+}
 =\{\m{S}\in\mathbb S_+^{P_n}:\norm{\m{S}}_{\op}\leq K\}$ (the subscript $\op$ denotes the spectral (operator) norm), there is $L_{T,K}<\infty$ such that, uniformly over the fixed modes and times,
for all $\v{b},\v{b}'\in\R^{P_n}$ and
$\m{S},\m{S}'\in\mathcal B_{n,K}^{+}$,
\begin{align}
 \norm{f_{n,t}(\v{b},\m{S})-f_{n,t}(\v{b}',\m{S}')}
 &\leq L_{T,K}\norm{\v{b}-\v{b}'}
   +L_{T,K}(1+\norm{\v{b}'})\norm{\m{S}-\m{S}'},                 \label{eq:row-map-bound}\\
 \norm{D_{\v{b}}f_{n,t}(\v{b},\m{S})-D_{\v{b}}f_{n,t}(\v{b}',\m{S}')}
 &\leq L_{T,K}\{\norm{\v{b}-\v{b}'}+\norm{\m{S}-\m{S}'}\},         \label{eq:jacobian-bound}\\
 \sup_{\m{S}\in\mathcal B_{n,K}^{+}}\norm{f_{n,t}(0,\m{S})}
 &\leq L_{T,K},\qquad
 \sup_{\substack{\v{b}\in\R^{P_n}\\
                  \m{S}\in\mathcal B_{n,K}^{+}}}
 \norm{D_{\v{b}}f_{n,t}(\v{b},\m{S})}\leq L_{T,K}.               \label{eq:growth-bound}
\end{align}
The core entries and all $P_n$ are fixed, so their norms are absorbed into
constants.  No uniform positive-definiteness condition is imposed: the
single-time SE covariances and Gaussian history covariance blocks may be
singular.
\section{Finite-System Algebra for a General Core}
\label{app:finite-algebra}

Recall that the finite-system core-induced covariance map $\cK_{n,I}$ is defined in
\eqref{eq:finite-core-induced-map} with
$\alpha_{n,I}=I_{\minusn}/\nu_I$.  Although that definition excludes
$\m{E}_n$ from the product, it retains the full tuple
$\m{E}=(\m{E}_m)_{m=1}^N$ so that the same notation applies across output modes
and cross-time overlaps.  The map is evaluated on the signal overlaps
\eqref{eq:empirical-signal-overlap} for the mean calculation and on the iterate
overlaps \eqref{eq:empirical-overlaps} for the covariance calculation.
By \eqref{eq:aspect-ratios} and $\nu_I=\nu I^{N-1}$,
$\alpha_{n,I}\to\alpha_n$.

\subsection{Signal and covariance factorization}

Expanding the signal part of \eqref{eq:amp-field}, its $r_n$th coordinate is
\begin{align}
 &\frac{1}{\nu_I}\sum_{\v{i}_{\minusn}}
  [\ten{Z}]_{\v{i}}
  [\v{\phi}_{n,\v{i}_{\minusn}}^t]_{r_n}\nonumber\\
 =\ &\frac{1}{\nu_I}
 \sum_{\substack{\v{p},\v{r}_{\minusn}}}
 \ten{C}_{\v{p}}\ten{C}_{r_n,\v{r}_{\minusn}}
 [\m{A}_n]_{i_n p_n}
 \prod_{m\ne n}
 \left\{\sum_{i_m=1}^{I_m}
 [\m{A}_m]_{i_m p_m}[\m{X}_m^t]_{i_m r_m}\right\}\nonumber\\
 =\ &\sum_{p_n=1}^{P_n}
 [\m{A}_n]_{i_n p_n}
 [\cK_{n,I}(\m{M}_I^t)]_{p_n r_n}.
 \label{eq:finite-signal-proof}
\end{align}
The second line exchanges fixed channel sums with the sum over ambient multi-indices, and the last line uses \eqref{eq:empirical-signal-overlap}.

For deterministic arrays $\m{X}^s,\m{X}^t$, define
\begin{equation}
 [\cH_{n,I}(\m{X}^t)]_{i_n,r_n}
 =\frac{1}{\sqrt{\nu_I}}\sum_{\v{i}_{\minusn}}
 [\ten{G}]_{\v{i}}
 [\v{\phi}_{n,\v{i}_{\minusn}}^t]_{r_n}.
 \label{eq:gaussian-core-field}
\end{equation}
For a fixed output row, independence of the Gaussian entries and the same
modewise factorization of the sum over ambient multi-indices give
\begin{align}
 &\E\!\left[
 [\cH_{n,I}(\m{X}^s)]_{i_n,p_n}
 [\cH_{n,I}(\m{X}^t)]_{i_n,r_n}\right]\nonumber\\
 =\ &\alpha_{n,I}
 \sum_{\v{p}_{\minusn},\v{r}_{\minusn}}
 \ten{C}_{p_n,\v{p}_{\minusn}}
 \ten{C}_{r_n,\v{r}_{\minusn}}
 \prod_{m\ne n}\m{Q}_{m,I}^{s,t}[p_m,r_m]
 =[\cK_{n,I}(\m{Q}_I^{s,t})]_{p_n r_n}.
 \label{eq:finite-covariance-proof}
\end{align}
Rows with different $i_n$ use disjoint Gaussian entries for deterministic inputs.  
Equation~\eqref{eq:finite-covariance-proof} is a covariance-kernel identity for the Gaussian operator.   
Replacing the deterministic factor rows by independent copies of the limiting row histories and $\alpha_{n,I}$ by $\alpha_n$ gives the population Gram representation used in Section~\ref{sec:main-results}. 
Hence every finite time-indexed history block $(\m{K}_n^{s,t})_{s,t}$ is
positive semidefinite.

\subsection{Reaction factorization and orientation}

Although \eqref{eq:core-feature} displays the partial core contraction as a
column, all differentials use the row map
$\v{\phi}_n^{\mathrm{row}}:=\v{\phi}_n^\T$.  Write
$D_{\v{x}_m}\v{\phi}_n^{\mathrm{row}}\in\R^{P_m\times P_n}$ so that
$\delta\v{\phi}_n^{\mathrm{row}}
=\delta\v{x}_mD_{\v{x}_m}\v{\phi}_n^{\mathrm{row}}$.  For $t\geq1$, put
\[
 \m{J}_{m,i_m}^t
 =D_{\v{b}}f_{m,t-1}
  \bigl([\m{B}_m^{t-1}]_{i_m,\cdot},\m{K}_{m,I}^{t-1,t-1}\bigr).
\]
This derivative holds the covariance argument fixed, consistently with
\eqref{eq:average-jacobian}.
The notation $\m{X}_{\setminus m}^t$ denotes the tuple of mode factors at time $t$
with mode $m$ omitted.  Before factorizing the sums over ambient multi-indices,
the finite-system chain-rule reaction is
\begin{equation}
 \m{\Omega}_{n,I}^t
 =\frac{1}{\nu_I}\sum_{\v{i}_{\minusn}}\sum_{m\ne n}
 D_{\v{x}_n}\v{\phi}_m^{\mathrm{row}}(\m{X}_{\setminus m}^{t-1})\,
 \m{J}_{m,i_m}^t\,
 D_{\v{x}_m}\v{\phi}_n^{\mathrm{row}}(\m{X}_{\setminus n}^{t}).
 \label{eq:local-chain-reaction}
\end{equation}
The three factors have dimensions
$P_n\times P_m$, $P_m\times P_m$, and $P_m\times P_n$.
Thus \eqref{eq:local-chain-reaction} acts on a previous mode-$n$ row from
the right, exactly as in \eqref{eq:amp-field}.

With the row convention $\delta f=\delta\v{b}\,\m{J}$, the $(p_n,r_n)$ entry of
the mode-$m$ summand in \eqref{eq:local-chain-reaction} is
\begin{equation}
 \alpha_{n,I}
 \sum_{\v{p}_{\minusn},\v{r}_{\minusn}}
 \ten{C}_{p_n,\v{p}_{\minusn}}
 \ten{C}_{r_n,\v{r}_{\minusn}}
 \overline{\m{J}}_{m,I}^t[p_m,r_m]
 \prod_{k\ne n,m}
 \m{Q}_{k,I}^{t-1,t}[p_k,r_k].
 \label{eq:reaction-index-form}
\end{equation}
The first channel index belongs to the previous query, which multiplies the reaction on the left as $\m{X}_n^{t-1}\m{\Omega}_n^t$, and the second belongs to the current field.  
Comparing \eqref{eq:reaction-index-form} with the derivative of \eqref{eq:finite-core-induced-map} proves the reaction claim in
Proposition~\ref{prop:finite-calculus}.  
The two copies of $\ten{C}$ arise from the current contraction and the earlier contraction differentiated through the denoiser.  
Appendix~\ref{app:diagonal-cp-core} specializes this identity to the diagonal
CP core.

\subsection{Reconstruction-error consequences}

Taking a squared-error test in Theorem~\ref{thm:main} and summing over the
fixed modes gives, for every fixed $0\leq t\leq T+1$,
\begin{equation*}
 \frac{1}{\sum_{n=1}^N P_n}
 \sum_{n=1}^N\frac{1}{I_n}\normF{\m{X}_n^t-\m{A}_n}^2
 \xrightarrow{\Prob}
 \frac{1}{\sum_{n=1}^N P_n}
 \sum_{n=1}^N\E\norm{\v{x}_n^t-\v{a}_n}_2^2.
\end{equation*}
Thus SE predicts the asymptotic planted-coordinate factor MSE at every fixed
iteration.

The same Cartesian factorization gives a tensor-level consequence.  Reconstruct
the latent tensor $\ten{Z}$ from the iteration-$t$ factors by
\begin{equation*}
 [\widehat{\ten{Z}}^{\,t}]_{\v{i}}
 =\sum_{\v{p}}\ten{C}_{\v{p}}
   \prod_{n=1}^N[\m{X}_n^t]_{i_np_n},
 \qquad
 \m{S}_{aa,n,I}=\frac{1}{I_n}\m{A}_n^\T\m{A}_n,
 \quad
 \m{S}_{aa,n}=\E[\v{a}_n^\T\v{a}_n].
\end{equation*}
Expanding the squared error and summing independently over the ambient modes
gives the exact finite-system identity
\begin{equation}
\begin{aligned}
 &\frac{1}{\prod_{n=1}^N I_n}
   \normF{\widehat{\ten{Z}}^{\,t}-\ten{Z}}^2 \\
 &\quad=\sum_{\v{p},\v{r}}\ten{C}_{\v{p}}\ten{C}_{\v{r}}
 \left\{
   \prod_{n=1}^N\m{S}_{aa,n,I}[p_n,r_n]
  +\prod_{n=1}^N\m{Q}_{n,I}^{t,t}[p_n,r_n]
  -2\prod_{n=1}^N\m{M}_{n,I}^{t}[p_n,r_n]
 \right\}.
\end{aligned}
 \label{eq:reconstruction-mse-factorization}
\end{equation}
The planted-row assumptions give
$\m{S}_{aa,n,I}\xrightarrow{\Prob}\m{S}_{aa,n}$.  At $t=T+1$, extend the
population notation by the same moment definitions
$\m{M}_n^{T+1}=\E[\v{a}_n^\T\v{x}_n^{T+1}]$ and
$\m{Q}_n^{T+1,T+1}=\E[(\v{x}_n^{T+1})^\T\v{x}_n^{T+1}]$.
The corresponding empirical moments converge to these quantities by the
row-law conclusion.  Hence, for every fixed
$0\leq t\leq T+1$, the right-hand side converges in probability to
\begin{equation*}
 \sum_{\v{p},\v{r}}\ten{C}_{\v{p}}\ten{C}_{\v{r}}
 \left\{
  \prod_{n=1}^N\m{S}_{aa,n}[p_n,r_n]
  +\prod_{n=1}^N\m{Q}_n^{t,t}[p_n,r_n]
  -2\prod_{n=1}^N\m{M}_n^t[p_n,r_n]
 \right\}.
\end{equation*}
This is the SE prediction for reconstruction error relative to the latent tensor $\ten{Z}$.

\subsection{Stability tools used below}

The source state-evolution and oracle-transfer arguments use two estimates that
depend only on the finite-system core calculus and the Gaussian multilinear
operator.  We establish them here before either reduction is invoked.

\begin{lemma}[Bounded-set map stability]
\label{lem:map-stability}
Define the population Onsager reaction map
$\mathcal O_n(\m{Q},\m{J})=\sum_{m\ne n}D_m\cK_n(\m{Q})[\m{J}_m]$.
For every $K<\infty$, there is a constant $C_K$ depending only on $K$, the
fixed core and dimensions, noise level $\nu$, and the aspect ratios such that, whenever
all arguments have Frobenius norm at most $K$,
\begin{align}
 \norm{\cK_n(\m{E})-\cK_n(\widetilde{\m{E}})}
 &\leq C_K\sum_{m\ne n}\norm{\m{E}_m-\widetilde{\m{E}}_m},       \label{eq:k-stability}\\
 \norm{\mathcal O_n(\m{Q},\m{J})-\mathcal O_n(\widetilde{\m{Q}},\widetilde{\m{J}})}
 &\leq C_K\left\{
 \sum_m\norm{\m{Q}_m-\widetilde{\m{Q}}_m}
 +\sum_m\norm{\m{J}_m-\widetilde{\m{J}}_m}\right\},            \label{eq:omega-map-stability}
\end{align}
The bounds hold uniformly for the finite-system maps $\cK_{n,I}$ once
$\sup_I\alpha_{n,I}<\infty$.
\end{lemma}

\begin{proof}
Each entry is a finite sum of products of fixed core entries and one matrix
entry from every mode except $n$.  Telescope each product, bound the remaining
factors by $K$, and sum over the fixed channel sets.  For
\eqref{eq:omega-map-stability}, one factor is a Jacobian entry and the
remaining factors are overlap entries.  The same telescoping argument
applies.
\end{proof}

\begin{lemma}[Uniform Gaussian multilinear field stability]
\label{lem:field-stability}
There exists a constant $c>0$ such that, for every deterministic $K<\infty$,
there is a constant $C_K<\infty$ for which, with
probability at least $1-2e^{-cI}$,
\begin{equation}
 \max_n
 \norm{\cH_{n,I}(\m{X})-\cH_{n,I}(\widetilde{\m{X}})}_n
 \leq C_K\max_n\sum_{m\ne n}
 \norm{\m{X}_m-\widetilde{\m{X}}_m}_m
 \label{eq:field-stability}
\end{equation}
simultaneously over all pairs of row-array collections satisfying
$\max_m\{\norm{\m{X}_m}_m,\norm{\widetilde{\m{X}}_m}_m\}\leq K$.
\end{lemma}

\begin{proof}
We use $\otimes$ for the usual tensor product.  For vectors
$\v{z}_m\in\R^{I_m}$, the tensor
$\v{z}_1\otimes\cdots\otimes\v{z}_N$ is the rank-one outer product whose
entry at $\v{i}$ is $\prod_{m=1}^N[\v{z}_m]_{i_m}$.
Define the rectangular injective norm
\begin{equation}
 \norm{\ten{G}}_{\mathrm{inj}}
 =\sup_{\norm{\v{z}_m}\leq1}
 \left|\left\langle
 \ten{G},\v{z}_1\otimes\cdots\otimes\v{z}_N
 \right\rangle\right|.
 \label{eq:injective-norm}
\end{equation}
By multilinearity, the supremum may be restricted to the unit spheres.
For each mode $m$, choose a finite $1/(2N)$-net $\mathcal N_m$ of the
Euclidean unit sphere, so every unit vector lies within Euclidean distance
$1/(2N)$ of some point in $\mathcal N_m$.  Such a net may be obtained as a
maximal $1/(2N)$-separated subset.  The disjoint Euclidean balls of radius
$1/(4N)$ around its points lie in the ball of radius $1+1/(4N)$, so
\[
 |\mathcal N_m|\leq(1+4N)^{I_m},
 \qquad
 \left|\prod_{m=1}^N\mathcal N_m\right|
 \leq\exp\!\left(C_N\sum_{m=1}^N I_m\right).
\]
At each product-net point the multilinear form in
\eqref{eq:injective-norm} is standard Gaussian because the corresponding
rank-one tensor has Frobenius norm one.  For any tuple of unit vectors,
choose a net point in each mode.  Telescoping one argument at a time and using
\eqref{eq:injective-norm} gives
\[
 \norm{\ten{G}}_{\mathrm{inj}}
 \leq
 \max_{\widehat{\v{z}}_m\in\mathcal N_m}
 \left|\left\langle
 \ten{G},
 \widehat{\v{z}}_1\otimes\cdots\otimes\widehat{\v{z}}_N
 \right\rangle\right|
 +\frac{1}{2}\norm{\ten{G}}_{\mathrm{inj}}.
\]
Hence the injective norm is at most twice the product-net maximum.  For every
$u>0$, the standard Gaussian tail bound and a union bound therefore give
\[
 \Prob\{\norm{\ten{G}}_{\mathrm{inj}}>2u\}
 \leq
 2\exp\!\left(C_N\sum_{m=1}^N I_m-\frac{u^2}{2}\right).
\]
Since $\sum_m I_m=\Theta(I)$, choosing $u$ as a sufficiently large fixed
multiple of $\sqrt I$ gives constants $C,c>0$ such that
\begin{equation}
 \Prob\{\norm{\ten{G}}_{\mathrm{inj}}>C\sqrt I\}
 \leq 2e^{-cI}.
 \label{eq:injective-norm-tail}
\end{equation}

Fix an output mode and channel, expand the core sum, and telescope each
order-$(N-1)$ product between $\m{X}$ and $\widetilde{\m{X}}$.  Test the
output column against a unit vector in mode $n$ and apply
\eqref{eq:injective-norm}.  Summing over the fixed channel multi-indices and
using
$\norm{[\m{X}_m]_{\cdot,r_m}}\leq\sqrt{I_m}\norm{\m{X}_m}_m$ gives the
deterministic bound
\begin{align}
\norm{\cH_{n,I}(\m{X})-\cH_{n,I}(\widetilde{\m{X}})}_n 
\leq
 C_0K^{N-2}\norm{\ten{G}}_{\mathrm{inj}}
 \frac{\sqrt{I_{\minusn}}}{\sqrt{I_n\nu_I}}
 \sum_{m\ne n}\norm{\m{X}_m-\widetilde{\m{X}}_m}_m,
 \label{eq:deterministic-field-stability}
\end{align}
where $C_0$ depends only on the fixed core and channel dimensions.  The size
factor is
\begin{equation}
 \frac{\sqrt{I_{\minusn}}}{\sqrt{I_n\nu_I}}
 =\frac{\sqrt I}{\sqrt{\nu}I_n}
 =\frac{1}{\sqrt{\nu}(I_n/I)\sqrt I}.
 \label{eq:field-size-cancellation}
\end{equation}
The aspect-ratio assumption bounds $I_n/I$ away from zero.  Combining
\eqref{eq:injective-norm-tail}--\eqref{eq:field-size-cancellation} proves
\eqref{eq:field-stability}.  The deterministic inequality holds
simultaneously for all bounded arrays on the single injective-norm event, so
no independence between the arrays and the tensor is required.  In
particular, it applies to adaptive trajectories driven by the same tensor.
\end{proof}

\section{Gaussian Embedding, Serialization, and Source State Evolution}
\label{app:serialization}

In the proof appendices, \emph{native} refers to the original mode-specific
vector coordinates of Section~\ref{sec:model}, before the scalar
channel-index serialization introduced below.  An oracle recursion replaces
empirical coefficients by their deterministic SE counterparts.
Section~\ref{sec:oracle-recursions} states the two auxiliary recursions explicitly.
This appendix first constructs
the exact serialization of the fixed-interaction oracle, proves the required
pure-degree source row law, and removes its history and interaction
degeneracies.

\paragraph{Proof structure.}
The argument separates the algebraic reduction, the source-SE proof, and the
two limiting transfers.
\begin{enumerate}
 \item The first three subsections embed the mode blocks as species and replace
 each vector-valued update by a predetermined finite list of scalar
 channel-index queries.  Lemma~\ref{lem:tuple-serialization} then shows that
 weighting the corrected answers by the core recovers, in the original
 coordinates, the Gaussian field, the covariance, and the Onsager reaction
 given by the chain rule, all with the same Gaussian disorder.
 \item For the single active degree $N\geq3$, the exact covariance operator
 of the stacked Gaussian responses is coercive whenever the query-history Gram
 is nondegenerate.  Adaptive Gaussian conditioning and integration by parts
 then prove the source row law at strictly positive interactions and
 nondegenerate histories.
 \item Same-degree Gaussian fill makes the sparse species interaction strictly
 positive, while independent query dither makes the population query-history
 Grams positive definite.  Fixed-horizon $L^2$ continuity removes both
 regularizations.  The proof treats deterministic row covariates directly
 through their empirical Wasserstein--$2$ limits and handles random
 planted--initial arrays by conditioning.
 \item Appendix~\ref{app:source-native-identification} identifies the
 zero-regularization endpoint with the fixed-interaction oracle.
 Appendix~\ref{app:transfer} then restores the finite-system Gaussian scale and
 replaces population covariance and reaction coefficients by the empirical
 coefficients of the AMP recursion.
\end{enumerate}
The regularizations are fixed before the ambient limit and removed only after
the source row law has been established at each positive regularization.

\subsection{Exact multi-species embedding}
\label{sec:source-embedding}

Set $L_I=\sum_n I_n$ and partition $[L_I]$ into mode species
$\mathcal V_{1,I},\ldots,\mathcal V_{N,I}$.  The tensor
$\mathcal G\in(\R^{L_I})^{\otimes N}$ has i.i.d. standard Gaussian entries.
For any positive integer $k$, $S_k$ denotes the permutation group on $k$
symbols.
For an ambient multi-index $\v{i}$, viewed through the species embedding, put
\begin{equation}
 \overline G_{\v{i}}
 =\frac{1}{\sqrt{N!}}\sum_{\pi\in S_N}
 \mathcal G_{i_{\pi(1)},\ldots,i_{\pi(N)}}.
 \label{eq:orbit-gaussian}
\end{equation}
Different ambient multi-indices have disjoint permutation orbits, so the
$\overline G_{\v{i}}$ are i.i.d. $\N(0,1)$.  The finite-system interaction
scale is
\begin{equation}
 g_I=\left(\frac{L_I^{N-1}}{N!\nu_I}\right)^{1/2}
 \label{eq:embedding-interaction-scale}
\end{equation}
Assign this coefficient to species tuples that are permutations of
$(1,\ldots,N)$ and assign zero elsewhere.  With the symmetric contraction
normalized by $1/(N-1)!$, this
scale produces exactly the species-$n$ field
\begin{equation}
 \frac{1}{\sqrt{\nu_I}}\sum_{\v{i}_{\minusn}}
 \overline G_{\v{i}}\prod_{m\ne n}x_{m,i_m}.
 \label{eq:embedded-scalar-field}
\end{equation}
The $N!$ in $g_I$ normalizes the orbit, while $1/(N-1)!$ removes the
admissible orderings of the remaining species.  Since
$L_I/I\to\sum_n c_n$, the scale converges to the fixed positive coefficient
$g$ defined by
\begin{equation}
 g^2=\frac{(\sum_m c_m)^{N-1}}{N!\nu}.
 \label{eq:limiting-interaction-scale}
\end{equation}
The source analysis below is carried out at this fixed coefficient.  On the same
symmetric Gaussian tensor, define its mode-$n$ operator by
\begin{equation}
 \cH_{n,I}^{\circ}=\frac{g}{g_I}\cH_{n,I}.
 \label{eq:limiting-scale-operator}
\end{equation}
Thus $\cH_{n,I}^{\circ}$ differs from the finite-system Gaussian operator only
by a deterministic factor tending to one.  The source normalization follows
from the degree-$N$ source polynomial and its relevant derivatives:
\begin{align}
 \xi_N(\v{q})
 &=N!g^2\prod_m(\lambda_mq_m),\nonumber\\
 \lambda_n^{-1}\partial_{q_n}\xi_N(\v{q})
 &=\alpha_n\prod_{m\ne n}q_m,\qquad
 \partial_{q_m}\!\left(\lambda_n^{-1}\partial_{q_n}\xi_N(\v{q})\right)
 =\alpha_n\prod_{k\ne n,m}q_k,
 \label{eq:source-degree-derivative}
\end{align}
where $\lambda_n=c_n/(\sum_m c_m)$ and
$\v{q}=(q_1,\ldots,q_N)$ collects the species-overlap arguments.
At the finite scale $g_I$, the same calculation gives
\begin{equation}
 N!g_I^2\prod_{m\ne n}\frac{I_m}{L_I}
 =\frac{I_{\minusn}}{\nu_I}=\alpha_{n,I}.
 \label{eq:source-finite-normalization}
\end{equation}

\subsection{Predetermined channel-index queries}

Define
\begin{equation}
 \s{D}=[P_1]\times\cdots\times[P_N],
 \qquad L_{\mathrm{tuple}}=|\s{D}|=\prod_{n=1}^N P_n.
\end{equation}
At macro time $t$, the primitive query indexed by
$\v{r}=(r_1,\ldots,r_N)\in\s{D}$ restricts on species $m$ to
the scalar column $[\m{X}_m^t]_{\cdot,r_m}$.  Enumerate these $L_{\mathrm{tuple}}$
queries in any deterministic order.  The fixed-interaction primitive answer
in output species $n$ is
\begin{equation}
 h_{n,\v{r}}^{\circ,t}(i_n)
 =\frac{g}{g_I\sqrt{\nu_I}}\sum_{\v{i}_{\minusn}}
 \overline G_{\v{i}}\prod_{m\ne n}
 [\m{X}_m^t]_{i_m,r_m}.
 \label{eq:primitive-answer}
\end{equation}
Although this answer does not depend on $r_n$, retaining the full channel
multi-index gives
a common schedule for all output species.  Repeated or linearly dependent
answers are allowed.

More explicitly, fix
$\operatorname{ord}:\s{D}\to\{0,\ldots,L_{\mathrm{tuple}}-1\}$ and assign
\begin{equation}
 u(t,\v{r})=tL_{\mathrm{tuple}}+\operatorname{ord}(\v{r})
 \label{eq:global-micro-time}
\end{equation}
as the global source micro-time.  At $u(t,\v{r})$, the coordinate map on a
mode-$m$ species returns $[\m{X}_m^t]_{\cdot,r_m}$, and the prehistory before the
first block is fixed at zero.  This makes the macro-to-micro correspondence
deterministic.

The $r_n$th core field is the deterministic linear combination
\begin{equation}
 [\cH_{n,I}^{\circ}(\m{X}^t)]_{\cdot,r_n}
 =\sum_{\v{r}_{\minusn}}
 \ten{C}_{r_n,\v{r}_{\minusn}}\,
 h_{n,(r_n,\v{r}_{\minusn})}^{\circ,t}.
 \label{eq:core-linear-combination}
\end{equation}
Every primitive query in macro block $t$ is a function only of answers from
blocks $0,\ldots,t-1$ and the row side information.  In a sequential
micro-time representation, its coordinate map ignores all answers revealed
 earlier in the same block.  The source recursion therefore has a fixed list of
$L_{\mathrm{tuple}}(T+1)$ admissible scalar queries.

\subsection{Corrected answers and the block identity}
\label{sec:source-block-identity}

The primitive quantity in \eqref{eq:primitive-answer} is an uncorrected tensor
answer.  To connect the serialized source AMP to the fixed-interaction oracle,
define its corrected answer by
$w_{n,\v{r}}^{\circ,0}=h_{n,\v{r}}^{\circ,0}$ and, for
$t\geq1$,
\begin{align}
 w_{n,\v{r}}^{\circ,t}
 &=h_{n,\v{r}}^{\circ,t}
   -\sum_{\v{p}\in\s{D}}
    [\m{X}_n^{t-1}]_{\cdot,p_n}\,
    d_{n,\v{r},\v{p}}^t,                    \label{eq:primitive-corrected}\\
 d_{n,\v{r},\v{p}}^t
 &=\alpha_n\sum_{m\ne n}
   \ten{C}_{\v{p}}\,
   \overline{\m{J}}_m^t[p_m,r_m]
   \prod_{k\ne n,m}\m{Q}_k^{t-1,t}[p_k,r_k].
 \label{eq:primitive-onsager-coefficient}
\end{align}

\paragraph{Example: channel-index serialization for $N=3$.}
Take $P_1=P_2=P_3=2$.  Then $\s{D}=\{1,2\}^3$ and
$L_{\mathrm{tuple}}=8$.  Fix an enumeration
$\v{r}^{(1)},\ldots,\v{r}^{(8)}$ and use micro-times $\ell=1,\ldots,8$ inside
macro block $t$.  For output species $1$,
\[
 h_{1,(r_1,r_2,r_3)}^{\circ,t}(i_1)
 =\frac{g}{g_I\sqrt{\nu_I}}\sum_{i_2,i_3}
 \overline G_{i_1i_2i_3}
 [\m{X}_2^t]_{i_2,r_2}[\m{X}_3^t]_{i_3,r_3}.
\]
All columns $\m{X}_m^t$ are fixed before this block is exposed.  Hence a query
at micro-time $\ell$ has zero derivative with respect to every same-block answer
at a micro-time $\ell'<\ell$.  Its only relevant derivatives are through the
preceding block, and for $m\in\{2,3\}$ they are
\begin{equation}
 \frac{\partial[\m{X}_m^t]_{i_m,r_m}}
 {\partial w_{m,\v{p}}^{\circ,t-1}(i_m)}
 =\ten{C}_{\v{p}}\,\m{J}_{m,i_m}^t[p_m,r_m].
 \label{eq:three-mode-query-derivative}
\end{equation}
Although the primitive answer is repeated across $r_1$, fixing the output
channel in the core-weighted field visits each pair $(r_2,r_3)$ exactly once.
For fixed $(\v{r},\v{p})$, the coefficient
\eqref{eq:primitive-onsager-coefficient} sums the two distinct derivative
paths $m=2$ and $m=3$ once each.  Fixing the current output channel $r_1$ and
the previous output channel $p_1$ likewise visits every current--previous
channel multi-index pair once.  Thus the serialization introduces no
multiplicity beyond the two chain-rule paths.

These are precisely the nonzero source-AMP coefficients: combining
\eqref{eq:source-degree-derivative} with
\eqref{eq:three-mode-query-derivative} gives
\eqref{eq:primitive-onsager-coefficient}, and a query in block $t$ depends
explicitly only on the corrected answers in block $t-1$.
The vector field supplied to the next row denoiser is
\begin{equation}
 [\m{B}_n^t]_{\cdot,r_n}
 =[\m{A}_n\m{\Theta}_n^t]_{\cdot,r_n}
  +\sum_{\v{r}_{\minusn}}
   \ten{C}_{r_n,\v{r}_{\minusn}}
   w_{n,(r_n,\v{r}_{\minusn})}^{\circ,t}.
 \label{eq:serialized-history-map}
\end{equation}
Thus every scalar query map is a fixed Lipschitz function of the preceding
corrected block and the row side information.

\begin{lemma}[Same-disorder block serialization]
\label{lem:tuple-serialization}
The core-weighted corrected answers obey
\begin{equation}
 \sum_{\v{r}_{\minusn}}
 \ten{C}_{r_n,\v{r}_{\minusn}}w_{n,(r_n,\v{r}_{\minusn})}^{\circ,t}
 =
 [\cH_{n,I}^{\circ}(\m{X}^t)]_{\cdot,r_n}
 -[\m{X}_n^{t-1}\m{\Omega}_n^t]_{\cdot,r_n},
 \label{eq:serialized-block-identity}
\end{equation}
where
$\m{\Omega}_n^t=\sum_{m\ne n}D_m\cK_n(\m{Q}^{t-1,t})
[\overline{\m{J}}_m^t]$.
\end{lemma}

\begin{proof}
For the derivative coefficient, a current query column $r_m$ depends on the
previous vector field through $D_{\v{b}}f_{m,t-1}[\cdot,r_m]$.  More
explicitly,
\begin{equation}
 \frac{\partial x_{m,r_m}^t}
 {\partial w_{m,\v{p}}^{\circ,t-1}}
 =\ten{C}_{\v{p}}\,
  \m{J}_{m,i_m}^t[p_m,r_m].
 \label{eq:tuple-query-derivative}
\end{equation}
The corresponding source-SE coefficient uses the population
history-Jacobian expectation $\overline{\m{J}}_m^t$.  The coefficient against the previous query
$[\m{X}_n^{t-1}]_{\cdot,p_n}$ is therefore
\eqref{eq:primitive-onsager-coefficient}.  After weighting the current answers
by the core, the coefficient from previous channel $p_n$ to current channel
$r_n$ is
\begin{equation}
 \sum_{\v{r}_{\minusn},\v{p}_{\minusn}}
 \ten{C}_{r_n,\v{r}_{\minusn}}
 d_{n,(r_n,\v{r}_{\minusn}),(p_n,\v{p}_{\minusn})}^t.
 \label{eq:weighted-source-coefficient}
\end{equation}
Substituting \eqref{eq:primitive-onsager-coefficient} and collecting the
previous--current indices in their displayed order gives
\begin{align}
 &\sum_{\v{r}_{\minusn},\v{p}_{\minusn}}
 \ten{C}_{r_n,\v{r}_{\minusn}}
 d_{n,(r_n,\v{r}_{\minusn}),(p_n,\v{p}_{\minusn})}^t \nonumber\\
 &\quad=\alpha_n\sum_{m\ne n}
 \sum_{\substack{\v{r}_{\minusn},\v{p}_{\minusn}}}
 \ten{C}_{r_n,\v{r}_{\minusn}}
 \ten{C}_{p_n,\v{p}_{\minusn}}
 \overline{\m{J}}_m^t[p_m,r_m]
 \prod_{k\ne n,m}\m{Q}_k^{t-1,t}[p_k,r_k]
 \nonumber\\
 &\quad=\left[
 \sum_{m\ne n}D_m\cK_n(\m{Q}^{t-1,t})
 [\overline{\m{J}}_m^t]
 \right]_{p_n,r_n}.
 \label{eq:serialized-reaction-expansion}
\end{align}
The first channel multi-index in the derivative of $\cK_n$ is therefore
$\v{p}$ and the second is $\v{r}$, which is why a previous channel indexes the
row and a current channel the column of the reaction.  Thus
\eqref{eq:weighted-source-coefficient} is $\m{\Omega}_n^t[p_n,r_n]$, which proves
\eqref{eq:serialized-block-identity}.
\end{proof}

\subsection{Pure-degree source state evolution}
\label{app:pure-degree-source-se}
We prove the pure-degree source result needed by the serialized recursion.  The
source degree $N\geq3$, species set, and query horizon are fixed.  The proof
follows the adaptive Gaussian-conditioning
architecture of \citet[Appendix~A]{huang2024optimization}, while deriving the
exact covariance operator and its coercivity directly for this pure-degree
setting.

Write $d$ for the source ambient dimension.  A fixed finite species set
$\mathcal{S}$, whose cardinality need not equal $N$, partitions the coordinates
into blocks $V_{s,d}$ of sizes $d_s$ and proportions
\[
\lambda_{s,d}=d_s/d\longrightarrow\lambda_s>0,\qquad \sum_s\lambda_s=1.
\]
All exact finite-dimensional identities below use $\lambda_{s,d}$, not its limit. Put
\[
R_{s,d}(x,y)=d_s^{-1}x_s^\top y_s,\qquad
\norm{Z}_d=d^{-1/2}\normF{Z}
\]
for a vector or a matrix with a fixed number of columns. Let $\gamma_{s_1\ldots s_N}\ge0$ be fixed, permutation-symmetric tensor amplitudes. For an ordered i.i.d. standard Gaussian tensor $G$ define
\begin{equation}
H_d(x)=d^{-(N-1)/2}\sum_{i_1,\ldots,i_N=1}^d
 \gamma_{s(i_1)\ldots s(i_N)}G_{i_1\ldots i_N}
 x_{i_1}\cdots x_{i_N},\qquad h_d=\nabla H_d.
\label{eq:source-hamiltonian}
\end{equation}
In entrywise products, $\Gamma$ denotes the lifted ambient multiplier $\Gamma_{i_1\ldots i_N}=\gamma_{s(i_1)\ldots s(i_N)}$. 
Thus symmetrization is implicit in the gradient. 
Equivalently, the symmetric tensor in source conventions is $N!\,d^{-(N-1)/2}(\Gamma\odot\operatorname{Sym} G)$ and its contraction is divided by $(N-1)!$. 
Here $\operatorname{Sym}$ denotes the average over all tensor-coordinate permutations, so it is the orthogonal projection onto the symmetric tensor subspace for the Frobenius inner product.

Define the finite-system covariance polynomial by
\begin{equation}
\xi_d(q)=\sum_{s_1,\ldots,s_N}\gamma_{s_1\ldots s_N}^{\,2}
 \prod_{a=1}^N\lambda_{s_a,d}q_{s_a}.
\label{eq:source-covariance-polynomial}
\end{equation}
The population polynomial $\xi$ is obtained by replacing $\lambda_{s,d}$ with
$\lambda_s$. Its normalized derivatives and their finite-system counterparts are
\[
\xi_{s,d}(q)=\lambda_{s,d}^{-1}\partial_s\xi_d(q),
\qquad \xi_s(q)=\lambda_s^{-1}\partial_s\xi(q).
\]
For deterministic $x,y$, $\E H_d(x)H_d(y)=d\xi_d((R_{s,d}(x,y))_s)$.

\paragraph{Rows and maps.}
For $i\in V_{s,d}$, let $e_i\in\R^{q_s}$ be deterministic row covariates such that, within every species,
\begin{equation}
\frac1{d_s}\sum_{i\in V_{s,d}}\delta_{e_i}\longrightarrow\mu_s
\quad\text{in }\mathsf W_2.
\label{eq:source-covariate-law}
\end{equation}
The species-dependent dimensions $q_s$ are fixed. At source time $t$, a query uses a fixed map
\[
\phi_{s,t}:\R^t\times\R^{q_s}\to\R.
\]
For the fixed horizon under consideration, these maps are globally Lipschitz jointly in the history and the covariate, are $C^1$ in the history, and have bounded history gradients that are globally Lipschitz jointly in the history and the covariate. 
Constants may depend on the fixed horizon. 
An independent finite-dimensional external vector, including the query dither introduced later, can be appended to $e_i$. 
Lemma~\ref{lem:source-product-covariates} justifies this extension. The notation $w^{1:0}$ means the empty history.

\subsubsection{Deterministic coercivity}

\begin{lemma}[Symmetrized-query norm identity for $N\ge3$]
\label{lem:symmetrized-query-injectivity}
Let $v_1,\ldots,v_u$ be orthonormal in $\R^d$ and let $z_1,\ldots,z_u\in\R^d$. Extend these $v_r$ to an orthonormal basis and write $z_{jr}=\left\langle v_j,z_r\right\rangle$. For $N\ge3$,
\begin{equation}
\norm{\sum_{r=1}^u\operatorname{Sym}(z_r\otimes v_r^{\otimes(N-1)})}_F^2
=\sum_{r=1}^u z_{rr}^2+
 \frac1N\sum_{r=1}^u\sum_{\substack{1\leq j\leq d\\j\ne r}}z_{jr}^2.
\label{eq:symmetrized-query-identity}
\end{equation}
Consequently this squared norm lies between $N^{-1}\sum_r\norm{z_r}^2$ and $\sum_r\norm{z_r}^2$.
\end{lemma}
\begin{proof}
For $j=r$, the tensor is $v_r^{\otimes N}$ and has norm one. For $j\ne r$, the symmetrized tensor has $N$ orthogonal ordered tensors, each with coefficient $1/N$, and thus squared norm $1/N$. Distinct pairs $(j,r)$ correspond to distinct multisets of basis indices when $N\ge3$: the index repeated $N-1$ times determines $r$. All these tensor components are therefore orthogonal, proving \eqref{eq:symmetrized-query-identity}. At $N=2$, the pairs $(j,r)$ and $(r,j)$ yield the same multiset, producing the skew-symmetric null directions excluded by the assumption $N\ge3$.
\end{proof}

\Needspace{22\baselineskip}
\begin{lemma}[Coercivity of the stacked-response covariance operator]
\label{lem:source-observation-coercivity}
Let $F=[f^0|\cdots|f^{u-1}]\in\R^{d\times u}$, with
\[
a I_u\preceq d^{-1}F^\top F\preceq b I_u,\qquad 0<a\le b<\infty.
\]
Suppose $0<\gamma_-\le\gamma_{s_1\ldots s_N}\le\gamma_+<\infty$. Freeze $F$ and let $\mathcal{A}_F$ send the standard ordered Gaussian tensor to the stacked gradient observations $(h_d(f^r))_{r<u}$. Let
\[
\mathcal{M}_F=\mathcal{A}_F\mathcal{A}_F^*
\]
be their covariance operator, in the ordinary Euclidean/Frobenius metric. Set
\[
\rho_-=\min(1,\sqrt a),\qquad \rho_+=\max(1,\sqrt b).
\]
Then
\begin{equation}
\frac{N\gamma_-^2\rho_-^{2N}}{\rho_+^2}\,\operatorname{Id}
\preceq\mathcal{M}_F\preceq
\frac{N^2\gamma_+^2\rho_+^{2N}}{\rho_-^2}\,\operatorname{Id}.
\label{eq:source-observation-coercivity}
\end{equation}
The bounds are independent of $d$.
\end{lemma}
\begin{proof}
Write $q_r=f^r/\sqrt d$. For $Z=[z_0|\cdots|z_{u-1}]$, differentiation of \eqref{eq:source-hamiltonian} gives the exact adjoint identity
\begin{equation}
\mathcal{A}_F^*Z
=N\,\Gamma\odot\sum_{r<u}\operatorname{Sym}(z_r\otimes q_r^{\otimes(N-1)}).
\label{eq:source-observation-adjoint}
\end{equation}
In particular,
\[
\left\langle Z,\mathcal{M}_F Z\right\rangle=\norm{\mathcal{A}_F^*Z}_F^2.
\]
The normalized query matrix $\widetilde F=F/\sqrt d=[q_0|\cdots|q_{u-1}]$ has polar decomposition
$\widetilde F=V(\widetilde F^\top\widetilde F)^{1/2}$, where $V$ has orthonormal columns, and write $v_r$ for
the $r$th column of $V$.  There is a positive-definite operator $B$ on
$\R^d$ that acts as $V(\widetilde F^\top\widetilde F)^{1/2}V^\top$ on
$\operatorname{range}(V)$ and as the identity on its orthogonal complement.
Hence $q_r=Bv_r$, and
$\rho_-\operatorname{Id}\preceq B\preceq\rho_+\operatorname{Id}$.
With $y_r=B^{-1}z_r$,
\[
\sum_r\operatorname{Sym}(z_r\otimes q_r^{\otimes(N-1)})
=B^{\otimes N}\sum_r\operatorname{Sym}(y_r\otimes v_r^{\otimes(N-1)}).
\]
Lemma~\ref{lem:symmetrized-query-injectivity} and the bounds on $B$ give
\[
\frac{\rho_-^{2N}}{N\rho_+^2}\normF{Z}^2
\le\norm{\sum_r\operatorname{Sym}(z_r\otimes q_r^{\otimes(N-1)})}_F^2
\le\frac{\rho_+^{2N}}{\rho_-^2}\normF{Z}^2.
\]
Entrywise multiplication by $\Gamma$ multiplies squared norms by factors between $\gamma_-^2$ and $\gamma_+^2$. Applying the bounds on $B^{\otimes N}$ and the species-amplitude multiplier successively, then using \eqref{eq:source-observation-adjoint}, proves \eqref{eq:source-observation-coercivity}.
\end{proof}

\begin{remark}
The Gaussian fill introduced below is pure degree $N$, so the regularized
models remain within the $N\ge3$ regime of
Lemma~\ref{lem:symmetrized-query-injectivity}.
\end{remark}

\subsubsection{Exact covariance and Gaussian conditioning}
For frozen queries define $Q_d^{\ell r}=(R_{s,d}(f^\ell,f^r))_s$. Differentiating the exact Hamiltonian covariance twice gives
\begin{equation}
\Cov(h_d(f^\ell)_i,h_d(f^r)_j)
=\1_{\{i=j\}}\,\xi_{s,d}(Q_d^{\ell r})
+\frac{f_i^r f_j^\ell}{d_v}\,
 \partial_v \xi_{s,d}(Q_d^{\ell r}),
\quad s=s(i),\ v=s(j).
\label{eq:source-exact-covariance}
\end{equation}
Covariance symmetry follows from
\[
\frac{\partial_v \xi_{s,d}}{d_v}
=\frac{\partial_{sv}\xi_d}{d\lambda_{s,d}\lambda_{v,d}}
=\frac{\partial_s \xi_{v,d}}{d_s}.
\]

\begin{samepage}
For a stack of $u$ queries, define operators on $\R^{d\times u}$ by
\begin{align}
(\mathcal{D}_u Z)_s^\ell&=\sum_{r<u}D_{s,d}[\ell,r]Z_s^r,\label{eq:source-diagonal-operator}\\*
(\mathcal{B}_u Z)_s^\ell&=\sum_{r<u}\sum_v
 f_s^r\,\partial_v \xi_{s,d}(Q_d^{\ell r})
 R_{v,d}(f^\ell,Z^r),\label{eq:source-finite-rank-operator}
\end{align}
where $D_{s,d}[\ell,r]=\xi_{s,d}(Q_d^{\ell r})$.
\end{samepage}
Then the stacked response covariance is exactly
\begin{equation}
\mathcal{M}_u=\mathcal{D}_u+\mathcal{B}_u.
\label{eq:source-covariance-split}
\end{equation}
The finite-rank operator $\mathcal{B}_u$ may be indefinite, whereas
$\mathcal{M}_u$ is positive semidefinite by construction.  The range of
$\mathcal{B}_u$ lies in the space in which each history column, in each
species, belongs to $\operatorname{span}\{f_s^r:r<u\}$. Its rank is at most
$|\mathcal{S}|u^2$.

\begin{lemma}[Response-Gram and preconditioned-operator bounds]
\label{lem:source-response-gram-bounds}
Under Lemma~\ref{lem:source-observation-coercivity},
\begin{equation}
N\gamma_-^2 a^{N-1}\operatorname{Id}\preceq\mathcal{D}_u
\preceq N\gamma_+^2 b^{N-1}\operatorname{Id}.
\label{eq:source-response-gram-bounds}
\end{equation}
Thus the preconditioned normal operator
\begin{equation}
\mathcal{L}_u:=\mathcal{M}_u\mathcal{D}_u^{-1}
=\operatorname{Id}+\mathcal{B}_u\mathcal{D}_u^{-1}
\label{eq:source-preconditioned-operator}
\end{equation}
has its smallest and largest singular values bounded uniformly away from zero
and infinity.  In particular, if
$\kappa\operatorname{Id}\preceq\mathcal{M}_u\preceq K\operatorname{Id}$ and
$d_-\operatorname{Id}\preceq\mathcal{D}_u\preceq d_+\operatorname{Id}$, then
\[
\sigma_{\min}(\mathcal{L}_u)\ge\kappa/d_+,
\qquad \norm{\mathcal{L}_u}_{\op}\le K/d_-.
\]
\end{lemma}
\begin{proof}
Define
$\m{P}_{s,d}=(R_{s,d}(f^\ell,f^r))_{\ell,r<u}$ and
$\m{G}_d=\sum_s\lambda_{s,d}\m{P}_{s,d}=d^{-1}F^\top F$.
Expanding $\xi_{s,d}$ as a weighted sum of Hadamard products gives
\[
N\gamma_-^2\m{G}_d^{\odot(N-1)}\preceq D_{s,d}
\preceq N\gamma_+^2\m{G}_d^{\odot(N-1)}.
\]
Each difference is a nonnegative weighted sum of Schur products of
positive-semidefinite matrices.  From $\m{G}_d\succeq aI$, expand
$\m{G}_d=aI+\m{R}$ and use the Schur product theorem to obtain
$\m{G}_d^{\odot(N-1)}\succeq a^{N-1}I$.  The upper bound follows by
regarding the Hadamard product as a principal compression of the tensor
product, so its operator norm is at most $b^{N-1}$.  This proves
\eqref{eq:source-response-gram-bounds}.  The singular-value bounds follow from
\eqref{eq:source-preconditioned-operator}.  Although $\mathcal{L}_u$ may be
non-self-adjoint, it is similar to the positive-definite operator
$\mathcal{D}_u^{-1/2}\mathcal{M}_u\mathcal{D}_u^{-1/2}$.
\end{proof}

\paragraph{Exact adaptive Gaussian conditioning.}
Suppose the query $f^r$ is a measurable function of the covariates and the
corrected responses before its query time.  The corrections used below are
themselves functions of these earlier responses and fixed coefficients.
Consequently, conditional on the complete past sigma-field
$\mathcal{F}_u$, all past queries are fixed and all observed raw responses
impose linear constraints on the Gaussian tensor.  If
$Y_u=(h_d(f^r))_{r<u}$ and $\mathcal{M}_u$ is invertible, the conditional law
of the ordered standard Gaussian tensor is
\begin{equation}
G\mid\mathcal{F}_u\ \overset{d}=\
\mathcal{A}_F^*\mathcal{M}_u^{-1}Y_u+
 (\operatorname{Id}-\mathcal{A}_F^*\mathcal{M}_u^{-1}\mathcal{A}_F)\widetilde G,
\label{eq:source-gaussian-conditioning}
\end{equation}
where $\widetilde G$ is an independent standard tensor. 
This follows first for a fixed linear map by orthogonal Gaussian decomposition. 
For causal queries, condition successively on each next response: the next query is already fixed, and the accumulated constraints are precisely the stacked linear constraints in \eqref{eq:source-gaussian-conditioning}. 

\subsubsection{Direct source state evolution}
\paragraph{Recursion and population law.}
Define the finite recursion by
\begin{align}
f_i^t&=\phi_{s(i),t}(w_i^{1:t},e_i),\label{eq:pure-source-query}\\
w_i^{t+1}&=h_d(f^t)_i-
 \sum_{r<t}b_{tr,s(i)}f_i^r.\label{eq:pure-source-amp}
\end{align}
The coefficients below are deterministic population coefficients.

For each species let $E_s\sim\mu_s$. Construct centered Gaussian $W_s^{1:T+1}$ independent of $E_s$, together with
\begin{align}
F_s^t&=\phi_{s,t}(W_s^{1:t},E_s),
& Q_s^{tr}&=\E[F_s^tF_s^r],\label{eq:pure-source-se-query}\\
\E[W_s^{t+1}W_s^{r+1}]&=\xi_s(Q^{tr}),
& Q^{tr}&=(Q_v^{tr})_v,\label{eq:pure-source-se-field}\\
j_{tr,v}&=\E[\partial_{w^{r+1}}\phi_{v,t}(W_v^{1:t},E_v)],
& b_{tr,s}&=\sum_v\partial_v \xi_s(Q^{tr})j_{tr,v},\quad r<t.
\label{eq:pure-source-onsager}
\end{align}
For $r\ge t$, set $j_{tr,v}=0$. These equations are causal: $F^t$ uses only $W^{1:t}$, and its overlaps determine the enlarged covariance. That covariance is positive semidefinite because $\xi_s$ is a nonnegative sum of Schur products of query Gram matrices. Linear growth ensures all displayed second moments and coefficients are finite at every fixed time. This constructs a unique consistent sequence of finite-horizon laws, including singular covariances.

\begin{proposition}[Positive-amplitude source SE with nondegenerate query histories]
\label{prop:positive-pure-source-se}
Assume $\gamma_->0$ and the map and covariate conditions stated above.  For the
fixed horizon, suppose that the limiting query-history Gram matrix
$(Q_s^{tr})_{0\leq t,r\leq T}$ is positive definite for each species.  Then,
for every species,
\begin{equation}
\frac1{d_s}\sum_{i\in V_{s,d}}
\delta_{(e_i,w_i^{1:T+1})}
\ \xrightarrow{\Prob}\ \operatorname{Law}(E_s,W_s^{1:T+1})
\quad\text{in }\mathsf W_2.
\label{eq:positive-pure-source-result}
\end{equation}
The conclusion also includes any fixed collection of queries, by Lipschitz mapping. In particular it holds for all pseudo-Lipschitz order-two tests.
\end{proposition}

\begin{proof}
We give the conditioning induction directly.  Let $\mathcal{F}_t$ be the
sigma-field generated by the static covariates and $w^1,\ldots,w^t$. All
independently sampled external coordinates are included when present.  All
estimates are at a fixed $t\leq T$.  On events whose probabilities tend to one,
all finite history Grams and their inverses used below have fixed bounds.
Auxiliary inverses can be defined arbitrarily on the complement.  The compact
recursion \eqref{eq:pure-source-amp} itself uses no such inverses.

\paragraph{Step 1: Query-Gram and inverse bounds.}
Assume the joint row-law conclusion through $w^{1:t}$. It gives convergence of the empirical overlaps of $f^0,\ldots,f^t$, since each is a fixed Lipschitz function of this history and the covariate. Thus the empirical query Grams converge to their positive-definite limits. In particular, the full query matrix $d^{-1}F^\top F$ has a positive lower bound before observing $w^{t+1}$. Lemmas~\ref{lem:source-observation-coercivity} and \ref{lem:source-response-gram-bounds} therefore give the bounds on $\mathcal{M}_t^{-1}$ and $\mathcal{D}_t^{-1}$ required by \eqref{eq:source-gaussian-conditioning}. Upper bounds hold for the enlarged stack $f^0,\ldots,f^t$ as well.

\paragraph{Step 2: Integration-by-parts identification.}
Write $W_t=[w^1|\cdots|w^t]$ and
\[
O_t^\ell=\sum_{r<\ell}b_{\ell r}\diamond f^r,
\qquad Y_t=W_t+O_t,
\qquad 0\le\ell<t,
\]
where
$(b_{\ell r}\diamond f^r)_i=b_{\ell r,s(i)}f_i^r$. Thus a species scalar acts
on every row of that species. In species $v$,
\[
Z_v^r=\sum_{a<t}(D_{v,d}^{-1})_{ra}w_v^{a+1},
\]
where $Z=\mathcal{D}_t^{-1}W_t$.
Consequently,
\[
R_{v,d}(f^\ell,Z^r)
=\sum_{a<t}(D_{v,d}^{-1})_{ra}\frac1{d_v}
 \sum_{i\in V_{v,d}}
 \phi_{v,\ell}(w_i^{1:\ell},e_i)w_i^{a+1}.
\]
Each summand is a pseudo-Lipschitz function of order two of the row history
and covariate.  The induction row law therefore gives convergence of the
empirical averages, while
$D_{v,d}^{-1}\xrightarrow{\Prob}D_v^{-1}$ follows from query-Gram convergence
and its positive-definite limit.  Gaussian integration by parts
conditional on $E_v$ then gives the second equality below:
\begin{equation}
\begin{aligned}
R_{v,d}(f^\ell,Z^r)
&\xrightarrow{\Prob}\sum_{a<t}(D_v^{-1})_{ra}\E[F_v^\ell W_v^{a+1}]\\
&=\sum_{a<t}(D_v^{-1})_{ra}
 \sum_{b<t}D_v[a,b]\E[\partial_{w^{b+1}}\phi_{v,\ell}(W_v^{1:\ell},E_v)]\\
&=j_{\ell r,v},\qquad 0\le\ell\le t,\quad r<t,
\end{aligned}
\label{eq:source-stein}
\end{equation}
where $D_v[a,b]=\xi_v(Q^{ab})$. The derivative is zero for $b\ge\ell$. The bounded history gradient and finite second moments justify integration by parts, including nonzero query means.

Inserting \eqref{eq:source-stein} into \eqref{eq:source-finite-rank-operator}, for $\ell<t$, gives
\begin{equation}
\norm{\mathcal{B}_t\mathcal{D}_t^{-1}W_t-O_t}_d\xrightarrow{\Prob}0.
\label{eq:source-normal-residual}
\end{equation}
There are only finitely many terms, the scalar coefficient errors tend to zero, and all normalized query norms are tight. Since $\mathcal{M}_t=\mathcal{D}_t+\mathcal{B}_t$, its uniformly bounded inverse now implies
\begin{equation}
\norm{\mathcal{M}_t^{-1}Y_t-\mathcal{D}_t^{-1}W_t}_d\xrightarrow{\Prob}0.
\label{eq:source-normal-solution}
\end{equation}
This is the normal-equation identity required by the induction.

\paragraph{Step 3: Conditional mean and Onsager cancellation.}
For the enlarged frozen query list, decompose the cross-covariance from the past responses to the new raw response as
\[
\mathcal{M}_{t,<}=\mathcal{D}_{t,<}+\mathcal{B}_{t,<}.
\]
The diagonal part acts specieswise by the vector
\[
g_{s,d}[r]=\xi_{s,d}(Q_d^{tr}),\qquad r<t.
\]
The finite-rank part is
\begin{equation}
(\mathcal{B}_{t,<}Z)_s
=\sum_{r<t}\sum_v f_s^r\,
 \partial_v \xi_{s,d}(Q_d^{tr})R_{v,d}(f^t,Z^r).
\label{eq:source-cross-finite-rank}
\end{equation}
The enlarged covariance has bounded operator norm, so \eqref{eq:source-normal-solution} can be multiplied by $\mathcal{M}_{t,<}$. Applying \eqref{eq:source-stein} with $\ell=t$ gives
\begin{equation}
\E[h_d(f^t)_s\mid\mathcal{F}_t]
=\sum_{r<t}\beta_{sr}w_s^{r+1}
 +\sum_{r<t}b_{tr,s}f_s^r+o_{\norm{\cdot}_d}(1)
,
\label{eq:source-conditional-mean}
\end{equation}
where $\beta_s=D_s^{-1}g_s$ and $g_s[r]=\xi_s(Q^{tr})$. The notation $o_{\norm{\cdot}_d}(1)$ means a vector whose normalized norm tends to zero in probability. Equation~\eqref{eq:pure-source-amp} cancels the second sum exactly, leaving Gaussian-history regression as the conditional mean.

\paragraph{Step 4: Conditional-covariance comparison.}
The exact covariance of the new raw innovation is
\begin{equation}
\Sigma_{t,d}=\mathcal{M}_{tt}-\mathcal{M}_{t,<}\mathcal{M}_t^{-1}\mathcal{M}_{<,t}.
\label{eq:source-conditional-covariance}
\end{equation}
Define the diagonal, species-constant operator $V_{t,d}$ by the Schur complements
\[
v_{s,d}=\xi_{s,d}(Q_d^{tt})-g_{s,d}^\top D_{s,d}^{-1}g_{s,d}\ge0.
\]
The inequality holds because the corresponding enlarged response Gram is positive semidefinite. The enlarged query subspace is
\[
\mathcal{V}_{t,d}=\bigoplus_s\operatorname{span}\{f_s^0,\ldots,f_s^t\}
\subseteq\R^d,
\qquad \dim\mathcal{V}_{t,d}\le |\mathcal{S}|(t+1).
\]
Introduce the stacked old-query subspace
\[
\mathcal{U}_{t,d}
=\left\{Z\in\R^{d\times t}:
 Z_s^r\in\operatorname{span}\{f_s^0,\ldots,f_s^{t-1}\}
 \text{ for every }s\text{ and }r<t\right\}.
\]
The operator $\mathcal{D}_t$ preserves $\mathcal{U}_{t,d}$ and its orthogonal
complement, whereas $\mathcal{B}_t$ vanishes on
$\mathcal{U}_{t,d}^{\perp}$.  Hence
\[
\left.\mathcal{M}_t\right|_{\mathcal{U}_{t,d}^{\perp}}
=\left.\mathcal{D}_t\right|_{\mathcal{U}_{t,d}^{\perp}},
\qquad
\left.\mathcal{M}_t^{-1}\right|_{\mathcal{U}_{t,d}^{\perp}}
=\left.\mathcal{D}_t^{-1}\right|_{\mathcal{U}_{t,d}^{\perp}}.
\]
For $z\perp\mathcal{V}_{t,d}$, the finite-rank parts in
\eqref{eq:source-exact-covariance} vanish:
$\mathcal{B}_{tt}z=0$ and $\mathcal{B}_{<,t}z=0$.  Moreover,
$\mathcal{D}_{<,t}z\in\mathcal{U}_{t,d}^{\perp}$, so the displayed inverse
identity applies, and
$\mathcal{B}_{t,<}\mathcal{D}_t^{-1}\mathcal{D}_{<,t}z=0$ because
$z_s\perp f_s^t$.  Therefore
\[
\left.\Sigma_{t,d}\right|_{\mathcal{V}_{t,d}^{\perp}}
=\left.V_{t,d}\right|_{\mathcal{V}_{t,d}^{\perp}}.
\]
Both operators are self-adjoint and preserve this orthogonal decomposition. They are positive semidefinite and have bounded operator norm. Their principal square roots coincide on $\mathcal{V}_{t,d}^{\perp}$, so, on the localization event,
\begin{equation}
\norm{\Sigma_{t,d}^{1/2}-V_{t,d}^{1/2}}_F^2
\le C\dim\mathcal{V}_{t,d}\le C|\mathcal{S}|(t+1).
\label{eq:source-square-root-rank}
\end{equation}
Use a new standard Gaussian vector $g^t$ independent of the history in the conditional representation. Equation~\eqref{eq:source-square-root-rank}, divided by $d$, proves that the innovation is
\[
(v_{s,d}^{1/2}g_s^t)_s+o_{\norm{\cdot}_d}(1).
\]
The finite Gram convergence replaces $v_{s,d}$ by
\[
v_s=\xi_s(Q^{tt})-g_s^\top D_s^{-1}g_s.
\]
Combining with \eqref{eq:source-conditional-mean} yields
\begin{equation}
w_s^{t+1}=\sum_{r<t}\beta_{sr}w_s^{r+1}+
 \sqrt{v_s}\,g_s^t+o_{\norm{\cdot}_d}(1).
\label{eq:source-innovation}
\end{equation}

\paragraph{Step 5: Empirical convergence and induction closure.}
Conditional on the history, the new $g_i^t$ are independent. 
For bounded Lipschitz tests, the variance of their species row average is $O(d_s^{-1})$. 
Integrating over the new scalar Gaussian converts the test into a bounded Lipschitz function of the old history and covariate, to which the induction hypothesis applies. 
Second moments converge separately: expand the squared norm in \eqref{eq:source-innovation}, use the Gaussian law of large numbers, and note that the variance of the normalized cross term with the old history is $O(d_s^{-1})$ on bounded normalized histories. 
The error term changes the second moment by $o_{\mathsf P}(1)$ by Cauchy--Schwarz. 
Hence joint weak convergence and convergence of second moments hold, which is equivalent to Wasserstein--2 convergence in fixed dimension. 
This also justifies all PL(2) moments in the next step.

At $t=0$, the mean is zero, the past stack is empty, and the same finite-rank covariance argument gives $w_s^1=\sqrt{\xi_s(Q^{00})}g_s^0+o_{\norm{\cdot}_d}(1)$. Together with \eqref{eq:source-covariate-law}, this starts the induction. The regression coefficients and innovation variance in \eqref{eq:source-innovation} are precisely those of \eqref{eq:pure-source-se-field}. Since each fresh Gaussian is independent of the covariates, the limiting Gaussian history is independent of $E_s$. This proves \eqref{eq:positive-pure-source-result}.
\end{proof}

\subsection{Same-degree regularization and degeneracy removal}
\label{sec:source-degeneracy-removal}
\begin{lemma}[Wasserstein--$2$ convergence under independent covariate extension]
\label{lem:source-product-covariates}
Suppose that \eqref{eq:source-covariate-law} holds, that the $\eta_i$ are i.i.d. with a fixed law $\rho$ that has a finite second moment, and that they are independent of everything else. Then the empirical law of $(e_i,\eta_i)$ converges in probability in $\mathsf W_2$ to $\mu_s\otimes\rho$ in each species.
\end{lemma}
\begin{proof}
For a bounded Lipschitz test, the conditional variance of its average is $O(d_s^{-1})$ and its conditional mean converges by weak convergence of the deterministic covariate law. 
The empirical second moment of $(e_i,\eta_i)$ splits into those of $e_i$ and $\eta_i$.
The former converges by the assumed Wasserstein--$2$ convergence, and the latter by the law of large numbers.
In fixed dimension, weak convergence together with convergence of the second moments gives the claimed convergence in $\mathsf W_2$.
\end{proof}

\subsubsection{Same-degree fill and query dither}
Let $\Gamma_0$ be the possibly sparse target amplitude tensor. Fix $\tau>0$ and introduce a fresh independent ordered standard Gaussian tensor $\widetilde G$ of the \emph{same degree} $N$:
\begin{equation}
H_d^\epsilon(x)=H_d^0(x)+\sqrt{\epsilon\tau}\,
 d^{-(N-1)/2}\left\langle\widetilde G,x^{\otimes N}\right\rangle.
\label{eq:same-degree-fill}
\end{equation}
The covariance polynomial is
\begin{equation}
\xi_d^\epsilon(q)=\xi_d^0(q)+\epsilon\tau
 \left(\sum_s\lambda_{s,d}q_s\right)^N.
\label{eq:same-degree-fill-covariance}
\end{equation}
At every fixed $\epsilon>0$, this is equal in law to a model with amplitudes
\[
\gamma_{\boldsymbol s}^{\epsilon}
=\sqrt{(\gamma^0_{\boldsymbol s})^2+\epsilon\tau},
\qquad \gamma_-^{\epsilon}\ge\sqrt{\epsilon\tau}>0.
\]
The filled model therefore remains pure degree $N$.

Independently adjoin one standard Gaussian coordinate $\eta_i^t$ per query time and set
\begin{equation}
\phi_{s,t}^{\delta}(w^{1:t},e,\eta)
=\phi_{s,t}(w^{1:t},e)+\sqrt\delta\,\eta^t,
\qquad \delta>0.
\label{eq:source-query-dither}
\end{equation}
For each $(\epsilon,\delta)$, the source
SE moments and deterministic coefficients \eqref{eq:pure-source-onsager} are
recomputed for the corresponding regularized model.

\subsubsection{Fixed-regularization analysis}
By construction, the regularized population Gaussian field history is independent of the enlarged covariate $(E_s,\eta_s)$. The undithered summands are functions of $(W_s,E_s)$ alone. Hence their query Gram obeys the exact population identity
\begin{equation}
\m{P}_s^{\epsilon,\delta}
=\overline{\m{P}}_s^{\epsilon,\delta}+\delta I\succeq\delta I,
\label{eq:source-dither-gram}
\end{equation}
where $\overline{\m{P}}_s^{\epsilon,\delta}$ denotes the population Gram of the
original maps evaluated along the same regularized Gaussian history.
Lemma~\ref{lem:source-product-covariates} supplies the empirical law for the
enlarged covariates.  For random enlarged covariates, pass to a further
subsequence along which the empirical laws converge almost surely in
$\mathsf W_2$ and apply
Proposition~\ref{prop:positive-pure-source-se} conditionally on those arrays.
Bounded convergence of the conditional failure probabilities then returns
convergence in probability.  At every fixed $\epsilon,\delta>0$, the time-$t$
row law yields the empirical query-Gram limit before the inverse required to
analyze time $t+1$ is formed.

\subsubsection{Population continuity and uniform moment localization}
For the fixed horizon, the population second moments of the regularized queries and fields are bounded uniformly for $0\le\epsilon,\delta\le1$.
Uniform linear growth and the polynomial dependence of field variances on
preceding query moments give these moment bounds by induction. The bounded
history derivatives then yield uniform bounds on the population Onsager
coefficients.

As $(\epsilon,\delta)\to(0,0)$, the corresponding finite collection of population moments and Onsager coefficients converges to its target. To see this, couple the original and regularized covariates using the same $(E_s,\eta_s)$, and at each horizon couple the \emph{whole stacked} Gaussian field vectors by their principal covariance square roots applied to a common standard Gaussian vector. Covariance square roots are continuous on the positive-semidefinite cone, including at singular matrices. The Lipschitz map bounds give $L^2$ convergence of the next query, and the bounded Lipschitz history derivatives give convergence of the average derivatives. Polynomial covariance and Onsager formulas close the induction.

For the finite paths, a bounded-amplitude ordered Gaussian tensor has injective
norm $O_{\mathsf P}(\sqrt d)$: a product of fixed-resolution sphere nets has
size $\exp(O(d))$, and the variance of the contraction at each net point is at
most the squared maximum amplitude.  A union bound and multilinear telescoping
give the claim, just as in Lemma~\ref{lem:field-stability}.  The event can be
chosen uniformly for $0\leq\epsilon\leq1$.  Indeed, under the common coupling,
\[
 \sup_{0\leq\epsilon\leq1}
 \norm{\Gamma_0\odot G+\sqrt{\epsilon\tau}\,\widetilde G}_{\mathrm{inj}}
 \leq \norm{\Gamma_0\odot G}_{\mathrm{inj}}
      +\sqrt{\tau}\norm{\widetilde G}_{\mathrm{inj}}
 =O_{\mathsf P}(\sqrt d).
\]
Consequently, for every fixed $R$,
\begin{align}
\norm{h_d^0(x)-h_d^0(y)}_d&\le C_R\norm{x-y}_d,
&\norm{h_d^{\rm fill}(x)}_d&\le C_R,
\label{eq:pure-source-stability}
\end{align}
simultaneously on $\norm{x}_d,\norm{y}_d\le R$, with probability tending to one. These events apply to adaptive query vectors. The original covariate norms, dither norms, and the operator bound, together with the compact recursion and the already bounded deterministic SE coefficients, yield tight finite-path norms, uniformly for small regularizations, by fixed-horizon induction.

\subsubsection{Finite-path coupling and the limiting source theorem}
Couple all finite recursions with the same $G,\widetilde G,e,\eta$.
On a common localization event, \eqref{eq:same-degree-fill},
\eqref{eq:source-query-dither}, \eqref{eq:pure-source-stability}, and the
bounded deterministic coefficients give
\begin{equation}
\Delta_{t+1}\le C_{T,R}\left\{\Delta_t+
 \sqrt\epsilon+\sqrt\delta+\rho_T(\epsilon,\delta)\right\},
\label{eq:pure-source-path-coupling}
\end{equation}
where $\Delta_t$ is the maximum normalized discrepancy of the corrected
histories through time $t$ and of all queries already formed, and
$\rho_T(\epsilon,\delta)\to0$ bounds the differences of the finitely many
deterministic Onsager coefficients.
The initial query discrepancy is bounded by $\sqrt\delta$ times the normalized dither norm. Fixed-horizon induction, followed by removal of the localization event, gives for every $\zeta>0$
\begin{equation}
\lim_{\epsilon\downarrow0}\lim_{\delta\downarrow0}\limsup_{d\to\infty}
\Prob(\Delta_{T+1}>\zeta)=0.
\label{eq:pure-source-remove-path}
\end{equation}
Because the constants in this comparison depend only on the compact AMP
recursion, they remain uniform as $\epsilon$ or $\delta$ vanishes.

Write $\widehat\mu_{s,d}^{\epsilon,\delta}$ and $\mu_s^{\epsilon,\delta}$ for the empirical and population laws of the original covariate and the corrected field history, and project out the auxiliary dither coordinates. 
The triangle inequality gives
\[
\mathsf W_2(\widehat\mu_{s,d}^{0,0},\mu_s^{0,0})
\le\mathsf W_2(\widehat\mu_{s,d}^{0,0},\widehat\mu_{s,d}^{\epsilon,\delta})
+\mathsf W_2(\widehat\mu_{s,d}^{\epsilon,\delta},\mu_s^{\epsilon,\delta})+\mathsf W_2(\mu_s^{\epsilon,\delta},\mu_s^{0,0}).
\]
Pairing identical row indices bounds the first term by a constant times the
coupled normalized history discrepancy.  The second tends to zero at each
fixed regularization by the proposition, and the third tends to zero by the
population $L^2$ coupling.  Equation~\eqref{eq:pure-source-remove-path}
therefore transfers Wasserstein--$2$ convergence in the stated nested order.
For a PL(2) test, Cauchy--Schwarz bounds the difference of expectations by the
Wasserstein--$2$ coupling discrepancy times a bounded second-moment factor.
The PL(2) conclusion follows as well.

\begin{theorem}[Pure-degree source state evolution]
\label{thm:pure-degree-source-se}
For fixed $N\ge3$, a fixed finite species set with deterministic proportions
$\lambda_{s,d}\to\lambda_s>0$, nonnegative fixed amplitudes $\Gamma_0$,
and the maps and deterministic row covariates
specified above, the compact recursion
\eqref{eq:pure-source-query}--\eqref{eq:pure-source-amp} has the joint
specieswise row law
\eqref{eq:pure-source-se-query}--\eqref{eq:pure-source-onsager} at every fixed
horizon, in the sense of \eqref{eq:positive-pure-source-result}.  No
nondegeneracy condition is imposed on the target query or field covariance
histories.
The same conclusion holds for random row-covariate arrays independent of the
Gaussian disorder if their empirical Wasserstein--$2$ convergence to
deterministic laws holds in probability.
\end{theorem}
\begin{proof}
The preceding coupling argument establishes the deterministic conclusion in
the nested limit order of \eqref{eq:pure-source-remove-path}.  For random covariates,
condition on their complete arrays while leaving the original Gaussian
disorder, Gaussian fill, and query dither unconditioned.  Every subsequence has a further
subsequence on which the empirical Wasserstein--$2$ convergence holds almost
surely.  For almost every realized sequence, the deterministic theorem applies.
The conditional failure probabilities tend to zero and are bounded by one, so
bounded convergence integrates them.  The subsequence criterion gives
convergence in probability for the original sequence.
\end{proof}

\subsection{Identification of the fixed-interaction oracle}
\label{app:source-native-identification}
Apply Theorem~\ref{thm:pure-degree-source-se} to the embedding and channel
schedule in
Sections~\ref{sec:source-embedding}--\ref{sec:source-block-identity}.  The
active degree is $N$, and
the base species are the native modes.  With $d=L_I=\sum_n I_n$, the target
source amplitudes are $g$ on permutations of the mode tuple
$(1,\ldots,N)$ and zero elsewhere.  In the limit,
\[
\xi^{\rm emb}(q)=N!g^2\prod_m\lambda_mq_m,
\qquad \xi_n(q)=\alpha_n\prod_{m\ne n}q_m,
\qquad \alpha_n=(\nu c_n)^{-1}.
\]
These identities follow from
\eqref{eq:source-degree-derivative}--\eqref{eq:source-finite-normalization}.

Set the static covariate in mode $n$ to
$e_{n,i_n}=([\m{A}_n]_{i_n,\cdot},[\m{X}_n^0]_{i_n,\cdot})$ and first
condition on these arrays.  Assumption~\ref{ass:regularity} supplies the
deterministic empirical Wasserstein--$2$ hypotheses along subsequences on
which the empirical laws converge almost surely, while conditioning leaves the law of the Gaussian disorder
tensor unchanged.  The finite
list of scalar query maps returns the channel columns of $\m{X}_n^t$.  The
deterministic population controls $\m{\Theta}_n^t$ and $\m{K}_n^{t,t}$ from
the candidate SE are held fixed inside these maps.  The
row-map assumptions give the joint history/covariate Lipschitz conditions and
bounded Lipschitz history derivatives required above.

Throughout the auxiliary fill/dither construction, these original deterministic
oracle controls remain fixed, while the source SE and source Onsager
coefficients are recomputed for the perturbed scalar-query system.
The intermediate source paths serve as auxiliary regularizations, and the
zero-regularization endpoint is identified with the native vector oracle.

At the zero-regularization endpoint, applying
Theorem~\ref{thm:pure-degree-source-se} to the finite query list gives, for
the core-weighted Gaussian limits,
\begin{align}
\E[u_{n,p_n}^s u_{n,r_n}^t]
&=\alpha_n
 \sum_{\v{p}_{\minusn},\v{r}_{\minusn}}
 \ten{C}_{p_n,\v{p}_{\minusn}}
 \ten{C}_{r_n,\v{r}_{\minusn}}
 \prod_{m\ne n}\m{Q}_m^{s,t}[p_m,r_m]\nonumber\\
&=[\cK_n(\m{Q}^{s,t})]_{p_n,r_n}.
\label{eq:source-native-covariance-identification}
\end{align}

At the same endpoint, scalar derivatives and the source Onsager formula give, for
current macro channel $\v{r}$ and previous macro channel $\v{p}$,
\begin{equation}
b_{u(t,\v{r}),u(t-1,\v{p}),n}
=\alpha_n\sum_{m\ne n}\ten{C}_{\v{p}}
 \overline{\m{J}}_m^t[p_m,r_m]
 \prod_{k\ne n,m}\m{Q}_k^{t-1,t}[p_k,r_k].
\label{eq:population-primitive-onsager}
\end{equation}
Under the fixed source schedule, derivatives with respect to answers in the current block or in any block before the immediately preceding one vanish.

Weighting the current source Onsager coefficients by
$\ten{C}_{r_n,\v{r}_{\minusn}}$ recovers the native reaction matrix
\[
\m{\Omega}_n^t
=\sum_{m\ne n}D_m\cK_n(\m{Q}^{t-1,t})
 [\overline{\m{J}}_m^t].
\]
This is the same finite channel-sum calculation as
Lemma~\ref{lem:tuple-serialization}.  The resulting effective native field is
$\v{a}_n\m{\Theta}_n^t+\v{u}_n^t$.  By induction in macro time, its
deterministic source law agrees with the candidate SE: the initial pairs agree,
the covariance agrees by the core contraction, and the row denoiser with its
fixed covariance input produces the same next pair of moments.

Theorem~\ref{thm:pure-degree-source-se}, followed by the fixed linear channel reconstruction and Lipschitz denoising maps, therefore proves the joint row law for the fixed-interaction oracle of Appendix~\ref{app:transfer}. Conditioning then restores random planted--initial arrays as in the last part of Theorem~\ref{thm:pure-degree-source-se}.

\section{Oracle AMP and Empirical-Coefficient Transfer}
\label{app:transfer}

\subsection{Fixed-interaction and finite oracles}
\label{sec:oracle-recursions}

The source analysis first considers the fixed interaction in
\eqref{eq:limiting-interaction-scale}.  Replace every empirical coefficient by
its deterministic state-evolution value and use the coupled operator
\eqref{eq:limiting-scale-operator}:
\begin{align}
 \m{B}_n^{\circ,t}
 &=\m{A}_n\m{\Theta}_n^t
   +\cH_{n,I}^{\circ}(\m{X}^{\circ,t})
   -\m{X}_n^{\circ,t-1}\m{\Omega}_n^t,
   \label{eq:fixed-interaction-oracle-field}\\
 \m{X}_n^{\circ,t+1}
 &=f_{n,t}(\m{B}_n^{\circ,t},\m{K}_n^{t,t}).
 \label{eq:fixed-interaction-oracle-update}
\end{align}
Theorem~\ref{thm:pure-degree-source-se} and the identification in
Appendix~\ref{app:source-native-identification} give the empirical row law
\eqref{eq:se-order-parameters}--\eqref{eq:se-field-update} for this recursion.
The limiting side information is $(\v{a}_n,\v{x}_n^0)$.
Appendix~\ref{app:serialization} handles its empirical Wasserstein--$2$ limit
directly.

The finite oracle retains these deterministic coefficients but restores the
Gaussian operator used by the actual algorithm:
\begin{align}
 \overline{\m{B}}_n^t
 &=\m{A}_n\m{\Theta}_n^t
   +\cH_{n,I}(\overline{\m{X}}^t)
   -\overline{\m{X}}_n^{t-1}\m{\Omega}_n^t,
   \label{eq:finite-oracle-field}\\
 \overline{\m{X}}_n^{t+1}
 &=f_{n,t}(\overline{\m{B}}_n^t,\m{K}_n^{t,t}).
   \label{eq:finite-oracle-update}
\end{align}
Both oracle paths use the initialization of the actual recursion:
$\m{X}^{\circ,0}=\overline{\m{X}}^0=\m{X}^0$ and
$\m{X}^{\circ,-1}=\overline{\m{X}}^{-1}=0$.

\subsection{Moment localization}

The actual AMP coefficients are trajectory-dependent, so their boundedness
must be proved together with path localization.  Cauchy--Schwarz gives
\begin{equation}
 \norm{\m{Q}_{n,I}^{s,t}}_F
 \leq \norm{\m{X}_n^s}_n\norm{\m{X}_n^t}_n,
 \qquad
 \norm{\m{M}_{n,I}^{t}}_F
 \leq \norm{\m{A}_n}_n\norm{\m{X}_n^t}_n.
 \label{eq:localization-overlap-bounds}
\end{equation}
Because the core and channel dimensions are fixed and
$\sup_I\alpha_{n,I}<\infty$, the explicit polynomial
\eqref{eq:finite-core-induced-map} also gives
\begin{align}
 \norm{\cK_{n,I}(\m{E})}_F
 &\leq C\prod_{m\ne n}(1+\norm{\m{E}_m}_F),
 \label{eq:localization-core-bound}\\
 \norm{\m{\Omega}_{n,I}^t}_F
 &\leq C\sum_{m\ne n}\norm{\overline{\m{J}}_{m,I}^t}_F
   \prod_{k\ne n,m}(1+\norm{\m{Q}_{k,I}^{t-1,t}}_F).
 \label{eq:localization-reaction-bound}
\end{align}
On a bounded iterate history,
\eqref{eq:localization-overlap-bounds}--\eqref{eq:localization-core-bound}
bound every covariance input.  The Jacobian bound
\eqref{eq:growth-bound} then bounds
$\overline{\m{J}}_{m,I}^t$, and
\eqref{eq:localization-reaction-bound} bounds the empirical reaction matrix.

The finite-system factorization in Proposition~\ref{prop:finite-calculus}
rewrites the actual field as
\begin{equation}
 \m{B}_n^t
 =\m{A}_n\cK_{n,I}(\m{M}_I^t)
  +\cH_{n,I}(\m{X}^t)
  -\m{X}_n^{t-1}\m{\Omega}_{n,I}^t.
 \label{eq:localization-field-decomposition}
\end{equation}
Assumption~\ref{ass:regularity} gives
$\max_n\{\norm{\m{A}_n}_n+\norm{\m{X}_n^0}_n\}=O_{\Prob}(1)$.
Suppose inductively that the iterate histories through time $t$ are tight.
For any prescribed error probability, choose a deterministic $R$ that bounds
these histories and the planted arrays outside an event of that probability.
On this event, the simultaneous Gaussian bound
\eqref{eq:field-stability}, applied to $\m{X}^t$ and zero, and
\eqref{eq:localization-overlap-bounds}--\eqref{eq:localization-field-decomposition}
give $\max_n\norm{\m{B}_n^t}_n\leq C_{T,R}$ with probability tending to one.
The row-map linear-growth bound then gives
\begin{equation*}
 \norm{\m{X}_n^{t+1}}_n
 \leq L_{T,C_{T,R}}(1+\norm{\m{B}_n^t}_n).
\end{equation*}
This closes the induction for the actual AMP using the finite-system
coefficient bounds established above.  Separately, the population recursion and the
same linear-growth bounds give finite deterministic SE coefficients through
the fixed horizon.  The preceding induction therefore also applies to the
finite and fixed-interaction oracles. Moreover, $g/g_I$ is bounded for all
large $I$.  Consequently,
for each fixed $T$,
\begin{align}
 \max_{\substack{n\leq N\\t\leq T+1}}
 \{\norm{\m{X}_n^t}_n+\norm{\overline{\m{X}}_n^t}_n
   +\norm{\m{X}_n^{\circ,t}}_n\}+\max_{\substack{n\leq N\\t\leq T}}
 \{\norm{\m{B}_n^t}_n+\norm{\overline{\m{B}}_n^t}_n
   +\norm{\m{B}_n^{\circ,t}}_n\}
 =O_{\Prob}(1).
 \label{eq:moment-localization}
\end{align}
Equation~\eqref{eq:moment-localization} is therefore a pathwise estimate for
any fixed horizon, obtained without using the empirical SE result.

\subsection{Interaction-scale transfer}

Couple the two oracle recursions through the same symmetric Gaussian tensor
and initialization.  Put
\begin{equation}
 \delta_I=\left|\frac{g}{g_I}-1\right|,
\end{equation}
which tends to zero by \eqref{eq:embedding-interaction-scale} and
\eqref{eq:limiting-interaction-scale}.  On the localization event,
\eqref{eq:field-stability} bounds the operator-scale discrepancy by
$C_T\delta_I$.  With
\begin{align*}
 d_t^{\mathrm{coef}}
 =\max_n\norm{\overline{\m{X}}_n^t-\m{X}_n^{\circ,t}}_n,\qquad
 e_t^{\mathrm{coef}}
 =\max_n\norm{\overline{\m{B}}_n^t-\m{B}_n^{\circ,t}}_n,
\end{align*}
the field equations and row-map bound give
\begin{align}
 e_t^{\mathrm{coef}}
 \leq C_T\{d_t^{\mathrm{coef}}+d_{t-1}^{\mathrm{coef}}
              +\delta_I\},\qquad
 d_{t+1}^{\mathrm{coef}}
 \leq C_T e_t^{\mathrm{coef}}.
 \label{eq:finite-coefficient-transfer}
\end{align}
Fixed-horizon induction gives convergence of both discrepancies to zero in
probability.  Moment localization and the pseudo-Lipschitz difference bound
therefore transfer the source state evolution from the fixed-interaction
oracle to the finite oracle.

\subsection{Coupling recurrence}

Throughout this subsection, hatted quantities are evaluated on the finite
oracle trajectory $(\overline{\m{B}},\overline{\m{X}})$.  In particular,
define its overlaps by
\begin{equation}
 \widehat{\m{M}}_{n,I}^t
 =\frac{1}{I_n}\m{A}_n^\T\overline{\m{X}}_n^t,
 \qquad
 \widehat{\m{Q}}_{n,I}^{s,t}
 =\frac{1}{I_n}(\overline{\m{X}}_n^s)^\T\overline{\m{X}}_n^t,
\end{equation}
Evaluate the signal coefficient, covariance input, average Jacobian, and
reaction matrix on that same finite oracle trajectory:
\begin{align}
 \widehat{\m{\Theta}}_{n,I}^{t}
 &=\cK_{n,I}(\widehat{\m{M}}_I^t),\nonumber\\
 \widehat{\m{K}}_{n,I}^{t,t}
 &=\cK_{n,I}(\widehat{\m{Q}}_I^{t,t}),\nonumber\\
 \widehat{\overline{\m{J}}}_{n,I}^t
 &=\frac1{I_n}\sum_{i_n=1}^{I_n}
 D_{\v{b}}f_{n,t-1}
 \bigl([\overline{\m{B}}_n^{t-1}]_{i_n,\cdot},
       \m{K}_n^{t-1,t-1}\bigr),\qquad t\geq1,\nonumber\\
 \widehat{\m{\Omega}}_{n,I}^t
 &=\sum_{m\ne n}
 D_m\cK_{n,I}(\widehat{\m{Q}}_I^{t-1,t})
 [\widehat{\overline{\m{J}}}_{m,I}^t],
 \qquad t\geq1.
 \label{eq:oracle-intermediate-coefficients}
\end{align}
Thus $\widehat{\m{\Theta}}$ and $\widehat{\m{K}}$ are the finite-system signal
and covariance coefficients formed from finite-oracle overlaps, while
$\widehat{\overline{\m{J}}}$ uses the deterministic covariance $\m{K}$ that
actually appears in the finite-oracle update \eqref{eq:finite-oracle-update}.
Oracle state evolution, the bounded Lipschitz Jacobian test, and
$\alpha_{n,I}\to\alpha_n$ imply
\begin{align}
 r_{I,T}
 &:=
 \max_{\substack{n\leq N\\0\leq t\leq T}}
 \norm{\widehat{\m{M}}_{n,I}^t-\m{M}_n^t}
 +\max_{\substack{n\leq N\\0\leq s,t\leq T}}
 \norm{\widehat{\m{Q}}_{n,I}^{s,t}-\m{Q}_n^{s,t}}+
 \max_{\substack{n\leq N\\0\leq t\leq T}}
 \norm{\widehat{\m{\Theta}}_{n,I}^{t}-\m{\Theta}_n^t}\nonumber\\
 &\quad+
 \max_{\substack{n\leq N\\0\leq t\leq T}}
 \norm{\widehat{\m{K}}_{n,I}^{t,t}-\m{K}_n^{t,t}}+
 \max_{\substack{n\leq N\\1\leq t\leq T}}
 \left\{
 \norm{\widehat{\overline{\m{J}}}_{n,I}^t
       -\overline{\m{J}}_n^t}
 +\norm{\widehat{\m{\Omega}}_{n,I}^t-\m{\Omega}_n^t}
 \right\}
 \xrightarrow{\Prob}0.
 \label{eq:oracle-source-error}
\end{align}

Define
\begin{equation}
 d_t^{\mathrm{cpl}}=\max_n\norm{\m{X}_n^t-\overline{\m{X}}_n^t}_n,
 \qquad
 e_t^{\mathrm{cpl}}=\max_n\norm{\m{B}_n^t-\overline{\m{B}}_n^t}_n.
\end{equation}
On the localization event, overlap stability, the row-map bounds,
Lemma~\ref{lem:map-stability}, and \eqref{eq:field-stability} control the
three field differences separately.  The reaction estimate involves discrepancies
in both the current and preceding iterates.  Uniform moment localization gives
\begin{align}
 \max_m\norm{\m{Q}_{m,I}^{t-1,t}
                  -\widehat{\m{Q}}_{m,I}^{t-1,t}}
 &\leq C_T(d_{t-1}^{\mathrm{cpl}}+d_t^{\mathrm{cpl}}),
 \label{eq:mixed-overlap-path-bound}\\
 \max_m\norm{\m{K}_{m,I}^{t-1,t-1}-\m{K}_m^{t-1,t-1}}
 &\leq C_T(d_{t-1}^{\mathrm{cpl}}+r_{I,T}),
 \label{eq:covariance-input-path-bound}\\
 \max_m\norm{\overline{\m{J}}_{m,I}^t
                  -\widehat{\overline{\m{J}}}_{m,I}^t}
 &\leq C_T(e_{t-1}^{\mathrm{cpl}}+d_{t-1}^{\mathrm{cpl}}+r_{I,T}).
 \label{eq:jacobian-path-bound}
\end{align}
The last line uses the Lipschitz dependence of the row Jacobian on both its
field and covariance arguments.  Applying the polynomial derivative bound in
Lemma~\ref{lem:map-stability} to \eqref{eq:empirical-reaction} and
\eqref{eq:oracle-intermediate-coefficients} now gives
\begin{equation}
 \max_n\norm{\m{\Omega}_{n,I}^t
                 -\widehat{\m{\Omega}}_{n,I}^t}
 \leq C_T(d_t^{\mathrm{cpl}}+d_{t-1}^{\mathrm{cpl}}
 +e_{t-1}^{\mathrm{cpl}}+r_{I,T}).
 \label{eq:reaction-path-bound}
\end{equation}
The reaction difference decomposes as
\begin{align}
 &\m{X}_n^{t-1}\m{\Omega}_{n,I}^t
 -\overline{\m{X}}_n^{t-1}\m{\Omega}_n^t\nonumber\\
 &\quad=(\m{X}_n^{t-1}-\overline{\m{X}}_n^{t-1})
          \m{\Omega}_{n,I}^t
 +\overline{\m{X}}_n^{t-1}
   (\m{\Omega}_{n,I}^t-\widehat{\m{\Omega}}_{n,I}^t)
 +\overline{\m{X}}_n^{t-1}
   (\widehat{\m{\Omega}}_{n,I}^t-\m{\Omega}_n^t).
 \label{eq:reaction-multiplier-split}
\end{align}
Equations~\eqref{eq:oracle-source-error} and
\eqref{eq:reaction-path-bound} bound its normalized norm by
$C_T(d_t^{\mathrm{cpl}}+d_{t-1}^{\mathrm{cpl}}+e_{t-1}^{\mathrm{cpl}}+r_{I,T})$.
In particular, $d_t^{\mathrm{cpl}}$ enters through the current factor of the
mixed-time overlap, and $d_{t-1}^{\mathrm{cpl}}$ enters through both its
previous factor and the preceding-iterate multiplier.

The signal term is at most $C_T(d_t^{\mathrm{cpl}}+r_{I,T})$ after multiplication by the
tight normalized norm of $\m{A}_n$, and the Gaussian-operator term is at most
$C_Td_t^{\mathrm{cpl}}$.  Applying the row-map bound after these three estimates gives
\begin{align}
 e_t^{\mathrm{cpl}}&\leq C_T(d_t^{\mathrm{cpl}}+d_{t-1}^{\mathrm{cpl}}
 +e_{t-1}^{\mathrm{cpl}}+r_{I,T}),\nonumber\\
 d_{t+1}^{\mathrm{cpl}}&\leq C_T(e_t^{\mathrm{cpl}}+d_t^{\mathrm{cpl}}+r_{I,T}),
 \label{eq:appendix-transfer-recursion}
\end{align}
with $d_{-1}^{\mathrm{cpl}}=e_{-1}^{\mathrm{cpl}}=0$.  Since the coupled initializations agree,
fixed-horizon induction gives
\begin{equation}
 \max_{t\leq T+1}d_t^{\mathrm{cpl}}+\max_{t\leq T}e_t^{\mathrm{cpl}}
 \xrightarrow{\Prob}0.
 \label{eq:trajectory-coupling}
\end{equation}
For a pseudo-Lipschitz order-$2$ test, Cauchy--Schwarz bounds the difference between the two
empirical averages by the normalized history discrepancy times a tight
second-moment factor.  Equations~\eqref{eq:moment-localization} and
\eqref{eq:trajectory-coupling} prove Theorem~\ref{thm:main}, including
\eqref{eq:coefficient-convergence} and
\eqref{eq:reaction-convergence}.

\section{Representation Consequences and Frozen-Map Selection}
\label{app:representation-consequences}

This appendix gives the moment formulas and guarantees summarized in
Section~\ref{sec:representation-consequences}, followed by the frozen-map,
finite-family, and terminal-readout consequences of the joint row law.
All channel dimensions and the horizon remain fixed.

\subsection{Moment-based statistics}
\label{app:moment-based-statistics}
Fix a mode $n$ and define the centered population moments
\begin{align}
 \v{\mu}_{a,n}&=\E\v{a}_n,
 &\v{\mu}_{x,n}^t&=\E\v{x}_n^t,\nonumber\\
 \m{\Sigma}_{aa,n}
 &=\E[(\v{a}_n-\v{\mu}_{a,n})^\T(\v{a}_n-\v{\mu}_{a,n})],
 &\m{\Sigma}_{xx,n}^{t}
 &=\E[(\v{x}_n^t-\v{\mu}_{x,n}^t)^\T
              (\v{x}_n^t-\v{\mu}_{x,n}^t)],\nonumber\\
 \m{\Sigma}_{ax,n}^t
 &=\E[(\v{a}_n-\v{\mu}_{a,n})^\T
              (\v{x}_n^t-\v{\mu}_{x,n}^t)].
 \label{eq:centered-representation-moments}
\end{align}
Hats denote empirical row-average quantities formed with normalization
$I_n^{-1}$ and empirical row means.

\begin{lemma}[Centered-moment transfer]
\label{lem:centered-moment-transfer}
Under the assumptions of Theorem~\ref{thm:main}, jointly for every fixed
$t\leq T+1$,
\begin{equation}
 (\widehat{\v{\mu}}_{a,n},\widehat{\v{\mu}}_{x,n}^t,
  \widehat{\m{\Sigma}}_{aa,n},
  \widehat{\m{\Sigma}}_{xx,n}^{t},
  \widehat{\m{\Sigma}}_{ax,n}^t)
 \xrightarrow{\Prob}
 (\v{\mu}_{a,n},\v{\mu}_{x,n}^t,
  \m{\Sigma}_{aa,n},\m{\Sigma}_{xx,n}^{t},
  \m{\Sigma}_{ax,n}^t).
 \label{eq:centered-moment-transfer}
\end{equation}
\end{lemma}

\begin{proof}
Coordinate projections are Lipschitz and coordinate products are
pseudo-Lipschitz of order two.  Equation~\eqref{eq:pl2-convergence} therefore
gives convergence of every entry of the row means and uncentered second
moments.  For example,
\begin{align*}
 \widehat{\m{\Sigma}}_{ax,n}^t
 &=I_n^{-1}\m{A}_n^\T\m{X}_n^t
   -(\widehat{\v{\mu}}_{a,n})^\T\widehat{\v{\mu}}_{x,n}^t,\\
 \widehat{\m{\Sigma}}_{xx,n}^{t}
 &=I_n^{-1}(\m{X}_n^t)^\T\m{X}_n^t
   -(\widehat{\v{\mu}}_{x,n}^t)^\T
     \widehat{\v{\mu}}_{x,n}^t.
\end{align*}
Finite dimensionality and the continuous mapping theorem give
\eqref{eq:centered-moment-transfer}.
\end{proof}

\begin{corollary}[Canonical correlations and population affine-probe risk]
\label{cor:representation-statistics}
Under the assumptions of Theorem~\ref{thm:main}, the following conclusions
hold for every fixed $0\leq t\leq T+1$.
\begin{enumerate}
 \item If $\m{\Sigma}_{aa,n}\succeq\lambda\m{I}_{P_n}$ and
 $\m{\Sigma}_{xx,n}^{t}\succeq\lambda\m{I}_{P_n}$ for some $\lambda>0$, every
 empirical canonical correlation converges to the corresponding singular
 value of $\m{\Sigma}_{aa,n}^{-1/2}\m{\Sigma}_{ax,n}^t(\m{\Sigma}_{xx,n}^{t})^{-1/2}$.
 \item Fix $\v{w}_\star\in\R^{P_n}$ and the latent-linear label
 $y=(\v{a}_n-\v{\mu}_{a,n})\v{w}_\star+\varepsilon$, where
 $\E[\varepsilon\mid\v{a}_n,\v{x}_n^t]=0$ and
 $\E\varepsilon^2=\sigma_\varepsilon^2<\infty$.  
 The minimum population risk over affine predictors of $y$ from $\v{x}_n^t$ is
 \begin{equation}
  \sigma_\varepsilon^2
   +\v{w}_\star^\T\m{\Sigma}_{aa,n}\v{w}_\star
   -\v{w}_\star^\T\m{\Sigma}_{ax,n}^t
    (\m{\Sigma}_{xx,n}^{t})^\dagger
    (\m{\Sigma}_{ax,n}^t)^\T\v{w}_\star,
  \label{eq:population-probe-risk}
 \end{equation}
 where $\dagger$ denotes the Moore--Penrose pseudoinverse.
If $\m{\Sigma}_{xx,n}^{t}\succeq\lambda\m{I}_{P_n}$ for some $\lambda>0$, the
 empirical moment plug-in version converges in probability to
 \eqref{eq:population-probe-risk}.
\end{enumerate}
\end{corollary}

\begin{proof}
By Lemma~\ref{lem:centered-moment-transfer}, the empirical centered moments
converge jointly to their population counterparts. Under
the lower spectral bounds in the CCA statement, both empirical covariance
matrices are positive definite with probability tending to one.  The inverse
square-root map is continuous on the positive-definite cone bounded away from
zero.  Matrix multiplication and ordered singular values are continuous in
fixed dimensions, proving the convergence of the canonical correlations.

For the population-probe claim, put
$\v{c}= (\m{\Sigma}_{ax,n}^t)^\T\v{w}_\star$.  If
$\v{v}\in\ker(\m{\Sigma}_{xx,n}^{t})$, then
$(\v{x}_n^t-\v{\mu}_{x,n}^t)\v{v}=0$ almost surely, and hence
$\v{v}^\T\v{c}=0$.  Thus
$\v{c}\in\operatorname{range}(\m{\Sigma}_{xx,n}^{t})$.  After centering the
representation, the population normal equations admit the coefficient
\begin{equation}
 (\m{\Sigma}_{xx,n}^{t})^\dagger
 (\m{\Sigma}_{ax,n}^t)^\T\v{w}_\star.
 \label{eq:population-probe-coefficient}
\end{equation}
The orthogonal-projection identity and the conditional mean-zero assumption
on $\varepsilon$ give \eqref{eq:population-probe-risk}.  Under the stated
positive-definiteness condition, inversion is continuous.  The plug-in
conclusion follows from Lemma~\ref{lem:centered-moment-transfer}.
\end{proof}

Centering accounts for the potentially nonzero means of the AMP iterates.
A sufficient centered special case is invariance of the
planted--initial law under a global sign flip together with row maps that are
odd in the field input and have no bias.

\subsection{Independently selected frozen row maps}
\label{app:independent-frozen-maps}
\begin{corollary}[Independently selected frozen row maps]
\label{cor:frozen-deployment}
Suppose a finite-dimensional parameter $\widehat\theta$, independent of the
evaluated finite-system sequence and held fixed across ambient sizes,
determines jointly Borel measurable row maps satisfying
Assumption~\ref{ass:regularity} almost surely.  Conditional on
$\widehat\theta$, Theorem~\ref{thm:main} and
Corollary~\ref{cor:representation-statistics} hold.  Any statistic
$\widehat F_I$ covered by those results satisfies
\begin{equation}
 \widehat F_I-F(\widehat\theta)\xrightarrow{\Prob}0,
 \label{eq:frozen-conditional-limit}
\end{equation}
where $F(\theta)$ denotes the corresponding conditional SE limit at parameter
value $\theta$.
\end{corollary}

\begin{proof}[Proof of Corollary~\ref{cor:frozen-deployment}]
For almost every admissible realization $\theta$, take a regular conditional
law given $\widehat\theta=\theta$ and apply Theorem~\ref{thm:main} with the
resulting deterministic maps.  For any $\varepsilon>0$, the conditional
probability
\begin{equation}
 \rho_I(\theta)
 =\Prob\{\norm{\widehat F_I-F(\theta)}>\varepsilon
          \mid\widehat\theta=\theta\}
\end{equation}
tends to zero for almost every $\theta$ and is bounded by one.  Dominated
convergence gives
$\E[\rho_I(\widehat\theta)]\to0$, which is exactly
\eqref{eq:frozen-conditional-limit}.  The same argument applies to CCA, the
probe, or another nondegenerate functional on the almost-sure parameter event
where its corresponding condition holds. A spectral lower bound may depend
on the parameter realization.
\end{proof}

Corollary~\ref{cor:frozen-deployment} applies to any frozen row maps satisfying
Assumption~\ref{ass:regularity}.  The following construction gives a convenient
sufficient class of fixed-dimensional neural row maps.  Fix a twice
continuously differentiable activation $\sigma:\R\to\R$ with bounded first and
second derivatives, applied coordinatewise.

For a symmetric matrix $\m{S}\in\mathbb S_+^{P_n}$, a representative
covariance-aware fixed-width map is
\begin{equation}
 f_\theta(\v{b},\m{S})
 =\sigma\!\left(
    \v{b}\m{W}_b+\operatorname{vech}(\m{S})\m{W}_S+\v{c}_h
  \right)\m{W}_o+\v{c}_o,
 \label{eq:covariance-aware-neural-map}
\end{equation}
where $\operatorname{vech}(\m{S})\in\R^{P_n(P_n+1)/2}$ stacks the
lower-triangular entries of $\m{S}$, including the diagonal, in a fixed order.
For fixed hidden width $h$, the weights have dimensions
$\m{W}_b\in\R^{P_n\times h}$,
$\m{W}_S\in\R^{P_n(P_n+1)/2\times h}$, and
$\m{W}_o\in\R^{h\times P_n}$, with biases
$\v{c}_h\in\R^h$ and $\v{c}_o\in\R^{P_n}$.

\begin{lemma}[Admissibility of fixed-parameter neural row maps]
\label{lem:neural-row-map-admissibility}
Suppose $f_{m,t}(\v{b},\m{S})=g_{m,t}(\v{b})$, where $g_{m,t}$ is a fixed finite
composition of affine maps and coordinatewise $\sigma$, with an optional final
affine map, and $\sigma$ satisfies the conditions above.  If all weights and
biases are finite and fixed, the map is
globally Lipschitz in its row input,
continuously differentiable, has bounded Lipschitz input Jacobian, and has at
most linear growth.  Its covariance Lipschitz constant is zero.  It therefore
satisfies the row-map conditions in Assumption~\ref{ass:regularity}.
The covariance-aware map \eqref{eq:covariance-aware-neural-map}, with fixed
finite parameters and hidden width, satisfies the same conditions while
allowing dependence on the covariance input.
\end{lemma}

\begin{proof}
Bounded $\sigma'$ makes $\sigma$ globally Lipschitz, while bounded
$\sigma''$ makes $\sigma'$ globally Lipschitz.  A fixed finite composition
with fixed affine maps is therefore globally Lipschitz and continuously
differentiable.  The chain rule expresses its Jacobian as a finite product of
fixed weights and bounded diagonal derivative matrices.  Taking differences
of these products and using the Lipschitz continuity of $\sigma'$ shows that
the Jacobian is bounded and Lipschitz.  Global Lipschitz continuity also gives
at most linear growth.

For a vector $\v{v}$, write $\diag(\v{v})$ for the diagonal matrix with
$\v{v}$ on its diagonal.  The row-convention input Jacobian of the
covariance-aware map is
\begin{equation}
 D_{\v{b}}f_\theta(\v{b},\m{S})
 =\m{W}_b\diag\!\left(
  \sigma'\!\left(
   \v{b}\m{W}_b+\operatorname{vech}(\m{S})\m{W}_S+\v{c}_h
  \right)
 \right)\m{W}_o.
 \label{eq:covariance-aware-neural-jacobian}
\end{equation}
Linearity of $\operatorname{vech}$ and the bounds on $\sigma'$ and
$\sigma''$ give the required covariance Lipschitz bound and joint Lipschitz
continuity of the input Jacobian on bounded covariance sets.  They also give
at most linear growth and a uniform bound on $f_\theta(0,\m{S})$ over each
bounded covariance set.
\end{proof}

The activation $\sigma=\tanh$ satisfies these conditions, and the resulting class contains the neural row maps used in Section~\ref{sec:experiments}.

\subsection{Finite-family loss convergence and selection}
\label{app:finite-family-selection}

For candidate $j$, a pseudo-Lipschitz order-two loss $\ell_n$ on each mode-$n$
row history and nonnegative weights $w_n$ define
\begin{align}
 \widehat L_{I,j}
 &=\sum_{n=1}^N\frac{w_n}{I_n}\sum_{i_n=1}^{I_n}
   \ell_n\!\left(
    [\m{A}_n]_{i_n,\cdot},
    [\m{X}_{n,j}^{0:T+1}]_{i_n,\cdot},
    [\m{B}_{n,j}^{0:T}]_{i_n,\cdot}\right),
 \nonumber\\
 L_j
 &=\sum_{n=1}^N w_n
   \E\ell_n(\v{a}_n,\v{x}_{n,j}^{0:T+1},\v{b}_{n,j}^{0:T}),
 \label{eq:finite-family-losses}
\end{align}
where the second line uses the candidate-specific SE.  When its minimizer
$j^\star$ is unique, set
\begin{equation}
 \Delta=\min_{j\ne j^\star}(L_j-L_{j^\star})>0.
 \label{eq:finite-family-margin}
\end{equation}

\begin{proof}[Proof of Corollary~\ref{cor:finite-family-selection}]
For each fixed pair $(j,n)$, apply Theorem~\ref{thm:main} to the candidate-$j$
trajectory with the test function $\ell_n$.  Summing over the finitely many
modes gives $\widehat L_{I,j}\xrightarrow{\Prob}L_j$.  Since
$N_{\mathrm{cand}}$ is fixed, a finite union bound gives
\eqref{eq:finite-family-uniform-loss}. The candidate trajectories may share the
same tensor and need not be independent.

Put $E_I=\max_j\abs{\widehat L_{I,j}-L_j}$.  On
$\{E_I<\Delta/2\}$, for every $j\ne j^\star$,
\begin{equation}
 \widehat L_{I,j}-\widehat L_{I,j^\star}
 \geq L_j-L_{j^\star}-2E_I
 \geq\Delta-2E_I>0.
\end{equation}
This proves the unique-minimizer statement.
\end{proof}

\paragraph{Finite-family extensions.}
Write $\mathcal J_\star=\arg\min_jL_j$.  If
\[
 \min_{j\notin\mathcal J_\star}
 \left(L_j-\min_kL_k\right)>0
\]
with the minimum over the empty set interpreted as $+\infty$, every empirical
minimizer lies in $\mathcal J_\star$ with probability tending to one.  A gap
$L_{(k)}<L_{(k+1)}$, where $L_{(k)}$ is the $k$th smallest population loss,
gives consistent top-$k$ recovery.  Pairwise distinct population losses give
recovery of the full ranking.

These conclusions also hold for a panel parameterized by a
finite-dimensional random element $\widehat\theta_{\mathrm{panel}}$ that is independent of
all model and initialization randomness used for evaluation and frozen across
the ambient-size sequence.  Assume the parameterized maps are jointly Borel
measurable and admissible almost surely.
The corresponding conditional population losses are denoted by
$L_j(\widehat\theta_{\mathrm{panel}})$.

Finally, suppose independent Monte Carlo SE scores with sample size $S$
satisfy
\begin{equation}
 \max_{1\leq j\leq N_{\mathrm{cand}}}
 \abs{\widetilde L_{S,j}-L_j}
 \xrightarrow{\Prob}0
 \qquad\text{as }S\to\infty.
 \label{eq:finite-family-monte-carlo}
\end{equation}
If the fixed finite family has a unique minimizer, then it has a positive gap.
With measurable tie-breaking,
$\widetilde j_S\in\arg\min_j\widetilde L_{S,j}$ is consistent and, along every
sequence $I_q,S_q\to\infty$,
\begin{equation}
 \Prob\!\left(
   \widetilde j_{S_q}=\widehat j_{I_q}=j^\star
 \right)\to1.
 \label{eq:finite-family-selector-agreement}
\end{equation}
Condition \eqref{eq:finite-family-monte-carlo} is additional to
Theorem~\ref{thm:main}.

\begin{proof}
The set-valued, top-$k$, and full-ranking statements use the preceding
margin argument with their finite collections
of positive gaps.

For a random panel, condition on its finite-dimensional parameter
$\widehat\theta_{\mathrm{panel}}$.  Independence leaves the model and initialization
assumptions unchanged.  For almost every admissible realization, the
deterministic argument applies, and joint Borel measurability makes the conditional
failure probability measurable.  It converges to zero almost surely and is
bounded by one, so dominated convergence gives the unconditional result.

The Monte Carlo minimizer statement follows from the same finite-family and
margin argument with $\widetilde L_{S,j}$ in place of $\widehat L_{I,j}$.
Finally, along any $I_q,S_q\to\infty$, the union bound
\begin{equation}
 \Prob\!\left\{
   (\widetilde j_{S_q},\widehat j_{I_q})\ne(j^\star,j^\star)
 \right\}
 \leq
 \Prob(\widetilde j_{S_q}\ne j^\star)
 +\Prob(\widehat j_{I_q}\ne j^\star)
\end{equation}
proves \eqref{eq:finite-family-selector-agreement}.
\end{proof}

\subsection{Terminal history readouts}
\label{app:terminal-history-readouts}
Shorter feature sets, such as $(\v{x}_n^0,\v{b}_n^0)$, are represented by
setting unused rows of the full readout matrix to zero.

\begin{corollary}[Terminal history readouts]
\label{cor:history-readout}
Under the assumptions of Theorem~\ref{thm:main}, fix a finite collection of
matrices $\m{W}_{n,j}^{\mathrm{out}}\in\R^{(T+2)P_n\times P_n}$,
$n\in[N]$, $j\in[N_{\mathrm{cand}}]$, and define
\begin{align}
 \widehat L_{I,j}^{\mathrm{out}}
 &=\frac{\sum_{n=1}^N I_n^{-1}
    \normF{\m{H}_{n,I}\m{W}_{n,j}^{\mathrm{out}}-\m{A}_n}^2}
    {\sum_{n=1}^N P_n},\nonumber\\
 L_j^{\mathrm{out}}
 &=\frac{\sum_{n=1}^N
    \E\norm{\v{h}_n\m{W}_{n,j}^{\mathrm{out}}-\v{a}_n}_2^2}
    {\sum_{n=1}^N P_n}.
 \label{eq:terminal-readout-losses}
\end{align}
Then $\max_j|\widehat L_{I,j}^{\mathrm{out}}-L_j^{\mathrm{out}}|
\xrightarrow{\Prob}0$.  The same conclusion holds conditionally on a jointly
Borel measurable collection of almost surely finite readout matrices selected
independently of the evaluated model and initialization sequence and held fixed
across ambient sizes.  A unique population minimizer gives consistent empirical
selection.  Independent MC-SE selection additionally requires the score
consistency condition \eqref{eq:finite-family-monte-carlo} for these losses.
\end{corollary}

\begin{proof}
For each fixed matrix, the loss in \eqref{eq:terminal-readout-losses} is a
quadratic function of the finite-dimensional planted row and history, hence
PL(2).  Theorem~\ref{thm:main}, summation over finitely many modes, and a finite
union bound give the stated convergence.  Conditioning on independently fitted
matrices leaves the evaluation law unchanged.  The conditional failure
probabilities converge almost surely, so bounded convergence yields the
unconditional result as in Corollary~\ref{cor:frozen-deployment}.  The selection
claims use the same finite-family margin argument proved above.
The same row-law argument gives limits of the readout Gram matrices and their
overlaps with the planted factors.  The tensor-error factorization in
Appendix~\ref{app:finite-algebra} then gives normalized reconstruction-error
limits whenever the limiting signal energy is positive.
\end{proof}

The ridge formula \eqref{eq:terminal-ridge-readout} also applies to a shorter
history before zero-padding.
For nonzero means, center the features and response and add the corresponding
intercept.

\section{Specializations and Separating Examples}
\label{app:specializations}

This appendix first specializes the covariance and Onsager reaction maps to a diagonal
CP core, then explains the additional constraints required to represent a
general core through a diagonal lift.  The remaining subsections treat the
Bayes-matched reduction, off-Nishimori non-closure, a one-step overlap bound, and a
mixed-time separating example.  The final subsection relates the reaction formula
to bilinear and linear AMP through a common covariance potential.

\subsection{Diagonal CP core}
\label{app:diagonal-cp-core}

Assume $P_1=\cdots=P_N$ throughout this subsection.  For the diagonal CP core
\begin{equation}
 \ten{C}_{p_1,\ldots,p_N}=\1\{p_1=\cdots=p_N\},
 \label{eq:diagonal-core}
\end{equation}
the two core indicators in $\cK_n$ force
$p_m=p_n$ and $r_m=r_n$ for every $m\ne n$.  This proves
\eqref{eq:cp-map-reduction}.  Differentiating this reduced map leaves the
previous and current channel indices distinct, giving
\begin{equation}
 D_m\cK_n(\m{Q})[\m{H}]
 =\alpha_n\m{H}\odot\bigodot_{k\ne n,m}\m{Q}_k.
\end{equation}
Setting $\m{H}=\overline{\m{J}}_m^t$ gives the population diagonal-core
Onsager reaction without requiring a diagonal Jacobian.  Replacing these objects by
their finite-system counterparts gives
\begin{equation}
 \m{\Omega}_{n,I}^t
 =\alpha_{n,I}\sum_{m\ne n}\overline{\m{J}}_{m,I}^t
   \odot\bigodot_{k\ne n,m}\m{Q}_{k,I}^{t-1,t}.
 \label{eq:cp-onsager}
\end{equation}

Table~\ref{tab:diagonal-core-specialization} summarizes the diagonal-core
specialization, including the additional Bayes-matched reduction under
Corollary~\ref{cor:nishimori}.

\begin{table}[ht]
\caption{Diagonal-core specialization of the general-core objects.}
\label{tab:diagonal-core-specialization}
\centering
\begin{tabular}{ll}
\toprule
General-core object & Diagonal-core specialization \\
\midrule
mode-specific channel dimension $P_n$ & equal dimensions $P_1=\cdots=P_N$ \\
core $\ten{C}$ & equality indicator \eqref{eq:diagonal-core} \\
mean coefficient $\cK_n(\m{M})$ & $\alpha_n\bigodot_{m\ne n}\m{M}_m$ \\
covariance $\cK_n(\m{Q})$ & $\alpha_n\bigodot_{m\ne n}\m{Q}_m$ \\
SE order parameters & $(\m{M},\m{Q}^{s,t})$ \\
derived reaction input & $\overline{\m{J}}$ \\
Bayes-matched state under Corollary~\ref{cor:nishimori}
& $\m{M}_n^t=\m{Q}_n^{t,t}$ \\
\bottomrule
\end{tabular}
\end{table}

\subsection{Original coordinates versus a diagonal-core lift}
\label{app:diagonal-lift}

Fix the finite CP representation
\begin{equation}
 \ten{C}_{p_1,\ldots,p_N}
 =\sum_{\ell=1}^L\prod_{n=1}^N\m{U}_n[p_n,\ell],
 \qquad \m{U}_n\in\R^{P_n\times L}.
 \label{eq:core-cp-lift}
\end{equation}
Write
$\widetilde{\cK}_n(\widetilde{\m{Q}})
=\alpha_n\bigodot_{m\ne n}\widetilde{\m{Q}}_m$
for the rank-$L$ diagonal-core covariance map and set
$\widetilde{\m{Q}}_m=\m{U}_m^\T\m{Q}_m\m{U}_m$.
A lifted row has the constrained form
$\widetilde{\v{x}}_n=\v{x}_n\m{U}_n$.  Preserving the original-coordinate row update on
every attainable lifted field requires
\begin{equation}
 \widetilde f_n(\widetilde{\v{b}},\widetilde{\m{S}})
 =f_n(\widetilde{\v{b}}\m{U}_n^\T,
      \m{U}_n\widetilde{\m{S}}\m{U}_n^\T)\m{U}_n.
 \label{eq:lifted-denoiser-consistency}
\end{equation}

\begin{proposition}[Recursion preservation under a diagonal-core lift]
\label{prop:diagonal-lift}
Suppose a finite CP representation of $\ten{C}$ uses factor maps
$\m{U}_n\in\R^{P_n\times L}$.  Projecting the rank-$L$ diagonal-core covariance
map and its derivatives through the $\m{U}_n$ gives $\cK_n$ and
$D_m\cK_n$.  Preserving arbitrary original-coordinate row histories additionally requires
$\operatorname{rank}(\m{U}_n)=P_n$ for a lossless state representation, together
with the denoiser consistency in \eqref{eq:lifted-denoiser-consistency} on
attainable lifted fields.  A trajectory confined to a proper subspace may
admit a lower-rank representation.
\end{proposition}

\begin{proof}
The projected covariance and derivative identities are
\begin{align}
 \cK_n(\m{Q})
 &=\m{U}_n\,
   \widetilde{\cK}_n\bigl((\m{U}_m^\T\m{Q}_m\m{U}_m)_{m\ne n}\bigr)
   \m{U}_n^\T,                                                     \label{eq:lifted-covariance}\\
 D_m\cK_n(\m{Q})[\m{H}]
 &=\m{U}_n D_m\widetilde{\cK}_n(\widetilde{\m{Q}})
   [\m{U}_m^\T\m{H}\m{U}_m]\m{U}_n^\T.                            \label{eq:lifted-reaction}
\end{align}
Consequently, with
$\widetilde{\m{J}}_m=\m{U}_m^\T\overline{\m{J}}_m\m{U}_m$, projecting the
lifted reaction by $\m{U}_n(\cdot)\m{U}_n^\T$ gives exactly
$\sum_{m\ne n}D_m\cK_n(\m{Q})[\overline{\m{J}}_m]$.

Expanding $\m{U}_m^\T\m{Q}_m\m{U}_m$ in
\eqref{eq:lifted-covariance}, the two sums over CP terms reconstruct the two
copies of $\ten{C}$ in the definition of $\cK_n$.  Differentiating this identity
gives \eqref{eq:lifted-reaction} and the reaction statement.

The row-input Jacobian of \eqref{eq:lifted-denoiser-consistency} is
\[
 D_{\widetilde{\v{b}}}\widetilde f_n(\widetilde{\v{b}},\widetilde{\m{S}})
 =\m{U}_n^\T
 D_{\v{b}}f_n(\widetilde{\v{b}}\m{U}_n^\T,
              \m{U}_n\widetilde{\m{S}}\m{U}_n^\T)\m{U}_n,
\]
as used in Proposition~\ref{prop:diagonal-lift}. These covariance, derivative,
and Jacobian identities also hold at the finite-system scale
$\alpha_{n,I}$. At $\widetilde{\m{X}}_m^t=\m{X}_m^t\m{U}_m$, expanding
\eqref{eq:core-cp-lift} in the Gaussian contraction gives
\[
 \widetilde{\cH}_{n,I}\bigl((\m{X}_m^t\m{U}_m)_m\bigr)\m{U}_n^\T
 =\cH_{n,I}(\m{X}^t),
\]
where the tilde denotes the diagonal-core contraction of the same Gaussian
tensor. The same identity holds for the signal contraction. Together with
$\m{U}_n\widetilde{\m{\Omega}}_{n,I}^t\m{U}_n^\T=\m{\Omega}_{n,I}^t$
and \eqref{eq:lifted-denoiser-consistency}, this yields
\[
 \widetilde{\m{B}}_n^t\m{U}_n^\T=\m{B}_n^t,
 \qquad
 \widetilde{\m{X}}_n^{t+1}
 =f_{n,t}(\m{B}_n^t,\m{K}_{n,I}^{t,t})\m{U}_n
 =\m{X}_n^{t+1}\m{U}_n,
\]
with $f_{n,t}$ applied rowwise. Starting from
$\widetilde{\m{X}}_n^0=\m{X}_n^0\m{U}_n$, induction proves these
finite-trajectory identities.

If the lift must retain arbitrary
original-coordinate row histories injectively, then $\operatorname{rank}(\m{U}_n)=P_n$ and hence
$L\geq P_n$. Under this rank condition, $L>P_n$ introduces $L-P_n$ independent
linear consistency constraints.  For $L<P_n$ no injective lift exists.  Even
for a square full-rank lift, the denoiser must be conjugated as in
\eqref{eq:lifted-denoiser-consistency}.  An unconstrained diagonal-core AMP
with coordinatewise lifted denoisers does not, in general, preserve the
original-coordinate recursion.
\end{proof}

\subsection{Bayes-matched reduction and Gaussian calculation}
\label{app:bayes-matched-reduction}

\begin{corollary}[Bayes-matched diagonal-core reduction]
\label{cor:nishimori}
Under the assumptions of Theorem~\ref{thm:main} and for the diagonal CP core
\eqref{eq:diagonal-core}, suppose the planted rows are drawn from the priors
used by matched posterior-mean denoisers and
$\m{M}_n^0=\m{Q}_n^{0,0}$ for every mode.  Then
\begin{equation}
 \m{M}_n^t=\m{Q}_n^{t,t},
 \qquad
 \m{\Theta}_n^t=\m{K}_n^{t,t}
 =\alpha_n\bigodot_{m\ne n}\m{Q}_m^{t,t}.
 \label{eq:nishimori-collapse}
\end{equation}
If, in addition, the priors factorize across channels and the single-time order
parameters are diagonal in that channel basis, the resulting single-time
recursion has the same coordinatewise Gaussian-channel form as the dynamic
mean-field equations of \citet{kadmon2018statistical}, with the aspect-ratio
normalization given by \eqref{eq:cp-map-reduction}.
The mode-$n$ Onsager reaction matrix in the rigorous trajectory still uses the mixed overlaps
$(\m{Q}_m^{t-1,t})_{m\ne n}$.
\end{corollary}

\begin{proof}
Suppose $\m{M}_m^t=\m{Q}_m^{t,t}$ for every mode.  Because the same
core-induced covariance map $\cK_n$ governs the signal and covariance, it gives
$\m{\Theta}_n^t=\m{K}_n^{t,t}=:\m{K}$.  Thus
\[
 \v{b}_n^t=\v{a}_n\m{K}+\v{u}_n^t,\qquad
 \v{u}_n^t\sim \N(0,\m{K}),
\]
is the matched Gaussian channel for the planted row.  If
$\v{x}_n^{t+1}=\E[\v{a}_n\mid\v{b}_n^t]$, the tower property gives
\begin{equation}
 \E[\v{a}_n^\T\v{x}_n^{t+1}]
 =\E[(\v{x}_n^{t+1})^\T\v{x}_n^{t+1}].
 \label{eq:posterior-overlap-identity}
\end{equation}
The initialization condition
$\m{M}_n^0=\m{Q}_n^{0,0}$ therefore propagates by induction.  Under the
additional factorization and diagonal assumptions,
\eqref{eq:cp-map-reduction} and the posterior-mean map act coordinatewise,
which gives the stated Gaussian-channel reduction.
\end{proof}

For a Gaussian calculation with any fixed core, suppose
$\v{a}_n\sim \N(0,\m{\Lambda}_n^{-1})$ and, inductively, that
$\m{M}_m^t=\m{Q}_m^{t,t}$ for every mode.  The shared core-induced covariance map then gives
$\m{\Theta}_n^t=\m{K}_n^{t,t}=:\m{K}$.  In the effective channel
\begin{equation}
 \v{b}=\v{a}_n\m{K}+\v{u},\qquad \v{u}\sim \N(0,\m{K}),
\end{equation}
the Gaussian posterior mean is
$\v{x}=\v{b}(\m{K}+\m{\Lambda}_n)^{-1}$.  Hence
\begin{equation}
 f_n(\v{b},\m{K})=\v{b}(\m{K}+\m{\Lambda}_n)^{-1},
 \qquad
 \m{M}_n^{t+1}=\m{Q}_n^{t+1,t+1}
 =\m{\Lambda}_n^{-1}-(\m{\Lambda}_n+\m{K}_n^{t,t})^{-1}.
 \label{eq:gaussian-bayes-update}
\end{equation}
Direct calculation gives
\begin{align}
 \E[\v{a}_n^\T\v{x}]
 &=\m{\Lambda}_n^{-1}\m{K}(\m{K}+\m{\Lambda}_n)^{-1}
 =\m{\Lambda}_n^{-1}-(\m{K}+\m{\Lambda}_n)^{-1},                 \label{eq:gaussian-m}\\
 \E[\v{x}^\T\v{x}]
 &=(\m{K}+\m{\Lambda}_n)^{-1}
   (\m{K}\m{\Lambda}_n^{-1}\m{K}+\m{K})
   (\m{K}+\m{\Lambda}_n)^{-1}\nonumber\\
 &=\m{\Lambda}_n^{-1}-(\m{K}+\m{\Lambda}_n)^{-1}.                 \label{eq:gaussian-q}
\end{align}
This proves the induction and \eqref{eq:gaussian-bayes-update}.  Under the
diagonal core, diagonal initial order parameters, and priors whose
$\m{\Lambda}_n$ are diagonal in the same channel basis, each component evolves
independently, recovering the dynamic mean-field update for the order
parameters at a single time.

The matrix inversion in the Gaussian denoiser has fixed dimension $P_n$,
independent of the ambient dimension $I_n$, in contrast to the large-scale
matrix inversions that motivate structured approximations in massive MIMO
detection \citep{wang2021efficient,wang2023efficient}.

\subsection{Off-Nishimori non-closure}
\label{app:off-nishimori}

An explicit admissible construction shows that signal overlaps alone do not
close the recursion. Take $P_n=1$ for every mode and the scalar core
$\ten{C}=1$. Take all $A_k,V_k$ to be independent $\N(0,1)$. For the first initialization set
$X_k^0=A_k$ in every mode.  Fix one mode $m$ and, for the second, set
$\widetilde X_m^0=A_m+V_m$ and $\widetilde X_k^0=A_k$ for $k\ne m$.
Both laws have $M_k^0=1$ for every $k$.  The first has $Q_k^{0,0}=1$ in every
mode, whereas the second has $\widetilde Q_m^{0,0}=2$ and
$\widetilde Q_k^{0,0}=1$ for $k\ne m$.  Thus all signal means agree while,
for every $n\ne m$, $\widetilde K_n^{0,0}=2K_n^{0,0}$, so the effective
Gaussian field laws differ.

The identity denoiser $f(b,S)=b$ makes the first-iterate laws differ in every
mode $n\ne m$.  It is globally Lipschitz, has constant bounded Jacobian, and
is independent of the covariance argument.  The construction therefore lies
within the assumptions of Theorem~\ref{thm:main} and establishes the claimed
non-closure.

\subsection{One-step behavior near zero signal overlap}
\label{app:zero-overlap-proof}

\begin{corollary}[One-step superlinear overlap bound]
\label{cor:zero-overlap-stability}
Under Assumption~\ref{ass:regularity}, suppose $\E[\v{a}_n]=0$ for every mode
and write $\epsilon_t=\max_n\normF{\m{M}_n^t}$.  Along any covariance path
admitted by the state-evolution recursion, there is $C_t<\infty$ such that
\begin{equation}
  \epsilon_{t+1}\leq C_t\epsilon_t^{N-1}.
  \label{eq:zero-overlap-stability}
\end{equation}
Thus zero signal overlap is invariant.  For $\epsilon_t>0$,
$\epsilon_{t+1}/\epsilon_t\leq C_t\epsilon_t^{N-2}$, so for $N\geq3$ the
signal-overlap amplitude strictly decreases in the next step whenever
$\epsilon_t<C_t^{-1/(N-2)}$ (immediately if $C_t=0$), even when the covariance
state does not vanish.
\end{corollary}

\begin{proof}
Multilinearity of $\cK_n$ gives
$\normF{\m{\Theta}_n^t}\leq
C\prod_{m\ne n}\normF{\m{M}_m^t}$.  Since $\v{u}_n^t$ is independent of
$\v{a}_n$, centering and the row-map Lipschitz bound imply
\begin{align*}
 \normF{\m{M}_n^{t+1}}
 &=\normF{\E\!\left[
   (\v{a}_n)^\T\{f_{n,t}(\v{a}_n\m{\Theta}_n^t+\v{u}_n^t,\m{K}_n^{t,t})
   -f_{n,t}(\v{u}_n^t,\m{K}_n^{t,t})\}\right]}\\
 &\leq C_t\normF{\m{\Theta}_n^t}
 \leq C_t\epsilon_t^{N-1}.
\end{align*}
Taking the maximum over modes proves
Corollary~\ref{cor:zero-overlap-stability}.
\end{proof}

\subsection{An admissible mixed-time discrepancy}
\label{app:mixed-time-discrepancy}

Consider a scalar three-mode CP channel with $c_n=\nu=1$, so $\alpha_n=1$ for
every mode.  Take the $A_n\sim\N(0,1)$ to be independent across modes, initialize
$X_n^0=A_n$, and use the admissible first denoiser
\begin{equation}
 f_{n,0}(b,S)=\frac{b}{\sqrt{2}}.
 \label{eq:mixed-time-example-denoiser}
\end{equation}
Choose any admissible denoisers at later times.  The Gaussian
planted-initial pair has moments of every order, while
\eqref{eq:mixed-time-example-denoiser} is globally Lipschitz, has a constant
bounded Jacobian, and is independent of its covariance argument.  The
construction therefore satisfies Assumption~\ref{ass:regularity}.
The state-evolution recursion has $M_n^0=Q_n^{0,0}=1$, and hence
$\Theta_n^0=K_n^{0,0}=1$.  Therefore
\begin{equation}
 B_n^0=A_n+U_n^0,\qquad
 X_n^1=\frac{A_n+U_n^0}{\sqrt{2}},\qquad
 U_n^0\sim\N(0,1),\quad U_n^0\text{ is independent of }A_n.
 \label{eq:mixed-time-example-first-step}
\end{equation}
It follows directly that
\begin{equation}
 Q_n^{1,1}=1,\qquad
 Q_n^{0,1}=\frac{1}{\sqrt{2}},\qquad
 \overline J_n^1=\frac{1}{\sqrt{2}}.
 \label{eq:mixed-time-example-orders}
\end{equation}
For any target mode $n$, the exact mixed-time coefficient and its
current--current substitute at $t=1$ are consequently
\begin{align}
 \Omega_n^1
 &=\sum_{m\ne n}\overline J_m^1
   \prod_{k\ne n,m}Q_k^{0,1}=1,\\
 \Omega_{n,\mathrm{cc}}^1
 &=\sum_{m\ne n}\overline J_m^1
   \prod_{k\ne n,m}Q_k^{1,1}=\sqrt{2}.
 \label{eq:current-current-counterexample}
\end{align}
Thus the substitution changes the reaction by $\sqrt{2}-1$ along a population
SE trajectory covered by Theorem~\ref{thm:main}, while the corresponding finite-system AMP
converges to this trajectory.  The numerical experiment additionally measures the
induced field-mean and covariance errors along a longer AMP trajectory.

\subsection{Covariance--response form across interaction orders}
\label{app:covariance-response}

The derivative in \eqref{eq:empirical-reaction} can be expressed through a
scalar covariance potential, paralleling the covariance-derivative form of
scalar-overlap multi-species AMP \citep{huang2024optimization}.
This gives a common algebraic description of
the reaction coefficients for multilinear factorization, its two-mode
specialization, and the two message streams of linear AMP.

\paragraph{Covariance potential and reaction.}
Recall $L_I=\sum_{k=1}^N I_k$ and set
$\lambda_{n,I}=I_n/L_I$.  For an arbitrary matrix tuple
$\m{E}=(\m{E}_k)_{k=1}^N$, define
\begin{equation}
 \Psi_I(\m{E})
 =\frac{\prod_{k=1}^N I_k}{L_I\nu_I}
   \sum_{\v{p},\v{r}}\ten{C}_{\v{p}}\ten{C}_{\v{r}}
   \prod_{k=1}^N\m{E}_k[p_k,r_k].
 \label{eq:core-covariance-potential}
\end{equation}
All matrix entries are treated as independent coordinates when differentiating:
$[\nabla_n\Psi_I(\m{E})]_{pr}
=\partial\Psi_I(\m{E})/\partial\m{E}_n[p,r]$.
In particular, mixed-time overlaps need not be symmetric.

\begin{proposition}[Covariance potential representation]
\label{prop:covariance-potential}
For every $N\geq2$, the finite-system covariance map and reaction satisfy
\begin{align}
 \cK_{n,I}(\m{E})
 &=\lambda_{n,I}^{-1}\nabla_n\Psi_I(\m{E}),
 \label{eq:potential-covariance}\\
 \m{\Omega}_{n,I}^t
 &=\lambda_{n,I}^{-1}\sum_{m\ne n}
   D_m\nabla_n\Psi_I(\m{Q}_I^{t-1,t})
   [\overline{\m{J}}_{m,I}^t],\qquad t\geq1.
 \label{eq:potential-onsager}
\end{align}
Thus the reaction is a contraction of the mixed Hessian blocks of $\Psi_I$
with the average denoiser Jacobians.
\end{proposition}

\begin{proof}
Differentiating \eqref{eq:core-covariance-potential} with respect to
$\m{E}_n[p,r]$ removes its mode-$n$ factor.  Multiplication by
$\lambda_{n,I}^{-1}$ changes the prefactor to
$\prod_{k\ne n}I_k/\nu_I=\alpha_{n,I}$, giving
\eqref{eq:finite-core-induced-map}.  Substitution into
\eqref{eq:empirical-reaction} proves \eqref{eq:potential-onsager}.
\end{proof}

The potential has a direct Gaussian interpretation.  For deterministic query
arrays $\m{X}$, set
\begin{equation}
 H_I(\m{X})
 =\frac{1}{\sqrt{\nu_I}}\sum_{\v{i}}[\ten{G}]_{\v{i}}
   \sum_{\v{p}}\ten{C}_{\v{p}}
   \prod_{k=1}^N\m{X}_k[i_k,p_k].
 \label{eq:core-gaussian-hamiltonian}
\end{equation}
Its gradient with respect to $\m{X}_n$ is the Gaussian field
$\cH_{n,I}(\m{X})$ in \eqref{eq:gaussian-core-field}.  Independence of the
entries of $\ten{G}$ and factorization over ambient indices give
\begin{equation}
 \E[H_I(\m{X})H_I(\widetilde{\m{X}})]
 =L_I\Psi_I\!\left(
   \left(I_k^{-1}\m{X}_k^\T\widetilde{\m{X}}_k\right)_{k=1}^N
   \right).
 \label{eq:potential-hamiltonian-covariance}
\end{equation}
Hence $\Psi_I$ records the covariance of the Gaussian interaction.  Its mixed
Hessian blocks describe how a perturbation of one mode's overlap changes
another mode's field covariance, and the Jacobian in
\eqref{eq:potential-onsager} supplies the denoiser response.

\paragraph{Bilinear factorization.}
For $N=2$, write the core as a matrix
$\m{C}\in\R^{P_1\times P_2}$.  Equations~\eqref{eq:potential-covariance}
and \eqref{eq:potential-onsager} become
\begin{align}
 \cK_{1,I}(\m{E})&=\alpha_{1,I}\m{C}\m{E}_2\m{C}^\T,
 &\cK_{2,I}(\m{E})&=\alpha_{2,I}\m{C}^\T\m{E}_1\m{C},
 \label{eq:bilinear-core-covariance}\\
 \m{\Omega}_{1,I}^t&=\alpha_{1,I}\m{C}\overline{\m{J}}_{2,I}^t\m{C}^\T,
 &\m{\Omega}_{2,I}^t&=\alpha_{2,I}\m{C}^\T\overline{\m{J}}_{1,I}^t\m{C}.
 \label{eq:bilinear-core-onsager}
\end{align}
There is no explicit overlap factor left in these derivatives, although the
Jacobians can still depend on the trajectory.  For a diagonal CP core of
order $N$, each summand in \eqref{eq:cp-onsager} instead contains $N-2$
mixed-time overlap factors.  For example, at $N=3$, with
$\{n,m,k\}=\{1,2,3\}$,
\begin{equation}
 \m{\Omega}_{n,I}^t
 =\alpha_{n,I}\bigl(
   \overline{\m{J}}_{m,I}^t\odot\m{Q}_{k,I}^{t-1,t}
   +\m{Q}_{m,I}^{t-1,t}\odot\overline{\m{J}}_{k,I}^t\bigr).
 \label{eq:three-mode-covariance-response}
\end{equation}
The interaction order therefore determines which additional overlaps enter
the reaction, rather than changing the derivative--response rule.

\paragraph{Linear inverse problems as two message streams.}
The linear model $\v{y}=\m{W}_{\mathrm{lin}}\v{x}_\star+\v{\varepsilon}$
has a known sensing matrix $\m{W}_{\mathrm{lin}}\in\R^{d_y\times d_x}$
with independent $\N(0,1/d_y)$ entries and aspect ratio
$\delta_{\mathrm{lin}}=d_y/d_x$.
For column-vector queries $\v{x}\in\R^{d_x}$ and $\v{z}\in\R^{d_y}$,
the two Gaussian operators $\m{W}_{\mathrm{lin}}\v{x}$ and
$\m{W}_{\mathrm{lin}}^\T\v{z}$ are the gradients of the bilinear interaction
$H(\v{x},\v{z})=\v{z}^\T\m{W}_{\mathrm{lin}}\v{x}$.
Fixed query pairs have overlaps
$q_x=d_x^{-1}\v{x}^\T\widetilde{\v{x}}$ and
$q_z=d_y^{-1}\v{z}^\T\widetilde{\v{z}}$.
With $L_{\mathrm{lin}}=d_x+d_y$ and $\lambda_x=d_x/L_{\mathrm{lin}}$, its normalized covariance is
$\Psi(q_x,q_z)=\lambda_x q_xq_z$, since
$\E[H(\v{x},\v{z})H(\widetilde{\v{x}},\widetilde{\v{z}})]
=L_{\mathrm{lin}}\Psi(q_x,q_z)$.
The coordinatewise query covariances and their derivatives are consequently
\begin{equation}
 K_z=\delta_{\mathrm{lin}}^{-1}q_x,\qquad K_x=q_z,
 \qquad \partial_{q_x}K_z=\delta_{\mathrm{lin}}^{-1},\qquad
 \partial_{q_z}K_x=1.
 \label{eq:linear-query-covariances}
\end{equation}

To recover the classical AMP iteration, use a differentiable coordinatewise
input denoiser $\eta_{\mathrm{lin},t}$ and the output map $g_{\mathrm{out}}(p,y)=y-p$.
Starting from $\v{z}^{-1}=0$ and $\beta_{\mathrm{lin},0}=0$, the output-side
Onsager coefficient at $t\geq1$ is
$\beta_{\mathrm{lin},t}=\delta_{\mathrm{lin}}^{-1}
\langle\eta_{\mathrm{lin},t-1}'(\v{r}_{\mathrm{lin}}^{t-1})\rangle$,
where brackets denote the empirical average over the relevant coordinates.
The two derivative--response corrections give
\begin{align}
 \v{p}_{\mathrm{lin}}^t
 &=\m{W}_{\mathrm{lin}}\v{x}^t-\beta_{\mathrm{lin},t}\v{z}^{t-1},
 \qquad\v{z}^t=g_{\mathrm{out}}(\v{p}_{\mathrm{lin}}^t,\v{y})
   =\v{y}-\v{p}_{\mathrm{lin}}^t,
 \label{eq:linear-output-onsager}\\
 \v{r}_{\mathrm{lin}}^t
 &=\m{W}_{\mathrm{lin}}^\T\v{z}^t
   -\v{x}^t\langle\partial_p g_{\mathrm{out}}(\v{p}_{\mathrm{lin}}^t,\v{y})\rangle
   \nonumber\\
 &=\v{x}^t+\m{W}_{\mathrm{lin}}^\T\v{z}^t,
 \qquad\v{x}^{t+1}=\eta_{\mathrm{lin},t}(\v{r}_{\mathrm{lin}}^t).
 \label{eq:linear-input-onsager}
\end{align}
Eliminating $\v{p}_{\mathrm{lin}}^t$ yields
$\v{z}^t=\v{y}-\m{W}_{\mathrm{lin}}\v{x}^t
  +\beta_{\mathrm{lin},t}\v{z}^{t-1}$, the usual residual
update \citep{donoho2009message,bayati2011dynamics}.
The $+\v{x}^t$ term in the input field arises from the output response
$\partial_p g_{\mathrm{out}}=-1$.  Thus linear AMP fits the same covariance--response
calculus through the two alternating message streams of asymmetric AMP
\citep{gerbelot2023graph}.

\paragraph{Additivity and SE scope.}
For a sum of independent centered Gaussian interactions on the same
collection of query arrays, the covariance potentials add under a common
normalization.  Their covariance derivatives, and hence the corresponding
reaction contributions for fixed denoiser responses, add as well.
These are algebraic identities.  Matrix and graph-based SE results
\citep{bayati2011dynamics,gerbelot2023graph} address the corresponding
Gaussian-matrix recursions. Theorem~\ref{thm:main} here retains the assumption
$N\geq3$.  Its coercivity argument uses
Lemma~\ref{lem:symmetrized-query-injectivity}, whose full-space lower bound
fails at degree two because of skew-symmetric null directions.

\raggedbottom
\section{Experimental Settings and Supplementary Results}
\label{app:experiment-details}

We first describe the SE and reaction comparisons at a fixed horizon in
Section~\ref{sec:experiments}. We then cover a recursion with unequal channel
dimensions and updates that depend on the covariance, followed by the
implementation of the factorized reaction. Next we describe how we calibrate
representations, evaluate terminal readouts, and rank a frozen panel of
candidates. We conclude with the one-step calculation near zero overlap,
an order-four tensor experiment, and an out-of-model comparison of AMP
and alternating least squares (ALS) on the measured amino-acid fluorescence
tensor using all observed entries.

All numerical experiments were run on a MacBook Pro with a 12-core
Apple M2 Pro processor and 16~GB of unified memory under macOS 15.2.
Except for the frozen-denoiser surrogate-ranking pipeline, AMP and SE evaluations
used MATLAB R2024b Update~3.  For that pipeline, candidate generation, Monte
Carlo SE scoring, and aggregation used Python~3.10.12, whereas finite-system
evaluation used MATLAB R2024b Update~3.

In every synthetic experiment generated from
\eqref{eq:observation-model}, the planted-factor entries are i.i.d.
$\N(0,1)$ across modes, rows, and channels, independently of the observation
noise.  Thus the planted-row covariance is $\m{I}_{P_n}$ in each mode.
All tensor entries are observed in these synthetic experiments.

Coefficient and overlap calibration uses pooled relative Frobenius errors, factor recovery uses
per-entry MSE, and tensor recovery uses NMSE normalized by reference-tensor
energy. Selection is evaluated using the same recovery loss and its regret.
For relative calibration errors, we pool squared discrepancies and reference
energies before dividing. If the pooled reference root mean square (RMS) per
entry is at most $10^{-6}$, we report the square root of the mean squared
blockwise Frobenius error instead and mark the relative error unavailable.
Zero-target moments use the nonzero covariance scales specified below.

In Table~\ref{tab:experiment-config}, $\m{E}_{\mathrm{init}}$ denotes an i.i.d. standard Gaussian
initialization-noise matrix of the corresponding ambient dimension,
independent of the planted factors and observation noise.  The
five-size grid is
\begin{equation*}
 \mathcal I_5
 =\{(36,45,54),(48,60,72),(72,90,108),(96,120,144),
      (120,150,180)\}.
\end{equation*}
The fixed initialization and denoiser matrices are
\begin{align*}
 \m{P}_{c}&=\begin{bmatrix}0.08&0.62\\-0.48&0.12\end{bmatrix},&
 \m{W}_{c}&=\begin{bmatrix}0.82&0.48\\-0.38&0.74\end{bmatrix},\\
 \m{P}_{r}&=\begin{bmatrix}0.60&0.20\\-0.15&0.40\end{bmatrix},&
 \m{W}_{r}&=\begin{bmatrix}0.68&0.28\\-0.22&0.60\end{bmatrix},\\
 \m{P}_{g}&=\begin{bmatrix}0.55&0.18\\-0.12&0.35\end{bmatrix},&
 \m{W}_{g}&=\begin{bmatrix}0.62&0.24\\-0.18&0.56\end{bmatrix}.
\end{align*}
All displayed $\tanh$ maps act elementwise.

\begin{table}[ht]
\caption{Configurations for the trajectory and unequal-channel validation studies.
Monte Carlo (MC) row counts are per mode.
In the reaction ablation, all four variants are compared
at the largest size, while the four smaller sizes use only the exact mixed-time reaction.}
\label{tab:experiment-config}
\centering
\setlength{\tabcolsep}{2.3pt}
\renewcommand{\arraystretch}{1.08}
\begin{tabular}{
 >{\raggedright\arraybackslash}p{0.14\linewidth}
 >{\raggedright\arraybackslash}p{0.17\linewidth}
 >{\raggedright\arraybackslash}p{0.16\linewidth}
 >{\raggedright\arraybackslash}p{0.25\linewidth}
 >{\raggedright\arraybackslash}p{0.22\linewidth}}
\toprule
Study & Core, noise, horizon & Ambient dimensions & Initialization; denoiser
& Repetitions \\
\midrule
Off-Nishimori separation
& non-diagonal $P_n=2$ core; $\gamma=1$; $\nu=0.55$; $T=5$
& $(72,90,108)$
& $\m{A}\m{P}_{c}+0.95\m{E}_{\mathrm{init}}$; $1.15\tanh(\m{B}\m{W}_{c})$
& AMP seeds: 11--40\newline MC rows: 100,000\newline SE seed: 201 \\
Reaction ablation
& non-diagonal $P_n=2$ core; $\gamma=0.7$; $\nu=0.5$; $T=5$
& $\mathcal I_5$
& $\m{A}\m{P}_{r}+0.5\m{E}_{\mathrm{init}}$; $1.35\tanh(\m{B}\m{W}_{r})$
& AMP seeds: 131--160\newline MC rows: 100,000\newline
SE seeds: 301--305 \\
Non-diagonal-core scaling
& $P_n=2$; $\gamma\in\{0.2,0.7,1\}$; $\nu=0.6$; $T=5$
& $\mathcal I_5$
& $\m{A}\m{P}_{g}+0.55\m{E}_{\mathrm{init}}$; $\tanh(\m{B}\m{W}_{g})$
& AMP seeds: 371--400\newline MC rows: 120,000\newline
SE seeds: 501--515 \\
Unequal-channel calibration
& $2\times3\times4$ core (Appendix~\ref{app:unequal-covariance-validation}); $\nu=0.6$; $T=3$
& $(36,45,54)$, $(72,90,108)$, $(120,150,180)$
& \eqref{eq:coverage-initialization} with $q_{\mathrm{init}}=0.6$; $\v{b}(\m{I}_{P_n}+\m{S})^{-1}$
& AMP seeds: 22201--22230\newline Deterministic moment SE\newline MC rows: 120,000\newline MC seeds: 22101, 22102 \\
\bottomrule
\end{tabular}
\end{table}

The off-Nishimori and reaction amplitudes were selected on search seeds disjoint from the reported seeds. 
The strong-core study includes two additional sizes, each evaluated with eight seeds.

\subsection{Trajectory-level settings and diagnostics}

For each trajectory, define the residual
$\m{R}_n^t=\m{B}_n^t-\m{A}_n\cK_{n,I}(\m{M}_I^t)$.
For each configuration, we evaluate the following empirical moments:
\begin{equation}
 \m{M}_{n,I}^t,\quad
 \m{Q}_{n,I}^{s,t},\quad
 \frac{1}{I_n}(\m{R}_n^s)^\T\m{R}_n^t,
 \quad 0\leq s\leq t\leq T,
\end{equation}
for every mode. Error bars, where shown, give one
standard error across seeds.

For Figure~\ref{fig:core-phenomena}, the pooled relative Frobenius error for one seed is
\begin{equation*}
 e_{\mathrm{hist}}
 =\left\{\frac{
  \displaystyle\sum_{n=1}^N\sum_{t=0}^T
   \normF{\m{M}_{n,I}^t-\m{M}_{n,\mathrm{MC}}^t}^2
  +\displaystyle\sum_{n=1}^N\sum_{t=0}^T\sum_{s=0}^t
   \normF{\m{Q}_{n,I}^{s,t}-\m{Q}_{n,\mathrm{MC}}^{s,t}}^2
 }{
  \displaystyle\sum_{n=1}^N\sum_{t=0}^T\normF{\m{M}_{n,\mathrm{MC}}^t}^2
  +\displaystyle\sum_{n=1}^N\sum_{t=0}^T\sum_{s=0}^t
    \normF{\m{Q}_{n,\mathrm{MC}}^{s,t}}^2
 }\right\}^{1/2},
\end{equation*}
where $\m{M}_{n,\mathrm{MC}}^t$ and $\m{Q}_{n,\mathrm{MC}}^{s,t}$ are the
Monte Carlo SE references.
The right panel of Figure~\ref{fig:core-phenomena} reports its mean and one
standard error over $30$ seeds. The smallest pooled reference RMS per entry
across these settings is $0.110$, so nearly zero individual overlaps do not
cause division by a nearly zero scale.

For the off-Nishimori separation comparison in Figure~\ref{fig:core-phenomena-full}, write $\widehat{\m{D}}$ for an empirical
coefficient, $\m{D}$ for its SE target, and
$\widetilde{\m{D}}$ for the forced-$\m{M}=\m{Q}$ target.
Both comparisons use the same full-SE trajectory scale. At iteration $t$,
the pooled error is
\begin{equation*}
 \left\{
 \frac{\displaystyle\sum_{n=1}^N\sum_{D\in\{M,Q,\Theta,K\}}
        \normF{\widehat{\m{D}}_n^t-\m{D}_n^t}^2}
      {\displaystyle(T+1)^{-1}\sum_{u=0}^T\sum_{n=1}^N
        \sum_{D\in\{M,Q,\Theta,K\}}\normF{\m{D}_n^u}^2}
 \right\}^{1/2},
\end{equation*}
where $Q$ and $K$ denote the single-time blocks. For the forced-$\m{M}=\m{Q}$
comparison, only the numerator target is replaced by $\widetilde{\m{D}}_n^t$.
The denominator is fixed across iterations and both comparisons, avoiding
normalization by a vanishing late-iteration target. Curves show means and one
standard error over seeds. The forced target is a deliberately misspecified baseline.

For the reaction ablation, the current--current substitute replaces
$\m{Q}^{t-1,t}$ in \eqref{eq:empirical-reaction} by $\m{Q}^{t,t}$ while retaining
the same Jacobian and sum over $m\ne n$.  The diagonal substitute keeps only
the diagonal entries of the exact mixed-time reaction, and the no-reaction
variant sets it to zero.

For the reaction diagnostics, write
$\widehat{\m{K}}_n^{s,t}=I_n^{-1}(\m{R}_n^s)^\T\m{R}_n^t$.
The operator $\tr(\cdot)$ denotes the matrix trace.  For $t\geq1$ define
\begin{align}
 e_\mu&=\frac{\norm{I_n^{-1}\sum_{i_n=1}^{I_n}
                   [\m{R}_n^t]_{i_n,\cdot}}_2}
                   {\sqrt{\tr(\m{K}_n^{t,t})}},&
 e_A&=\frac{\normF{I_n^{-1}\m{A}_n^\T\m{R}_n^t}}
 {\sqrt{\normF{I_n^{-1}\m{A}_n^\T\m{A}_n}
               \normF{\m{K}_n^{t,t}}}},\nonumber\\
 e_0&=\frac{\normF{\widehat{\m{K}}_n^{t,t}-\m{K}_n^{t,t}}}
                 {\normF{\m{K}_n^{t,t}}},&
 e_1&=\frac{\normF{\widehat{\m{K}}_n^{t-1,t}-\m{K}_n^{t-1,t}}}
 {\sqrt{\normF{\m{K}_n^{t-1,t-1}}\normF{\m{K}_n^{t,t}}}}.
 \label{eq:reaction-normalized-components}
\end{align}
All four denominators exceed $2.2$ over the reported reaction settings and
$t\geq1$. The zero mean and planted cross-moment targets are scaled by
covariance magnitudes, and the lag error uses single-time covariance scales
rather than the possibly zero lag target. The dimensionless
RMS of the residual-moment errors is $\{(e_\mu^2+e_A^2+e_0^2+e_1^2)/4\}^{1/2}$. 
At $t=0$ the unavailable lag component is set to zero.  

\begin{figure}[ht]
\centering
\includegraphics[width=0.60\linewidth]{
  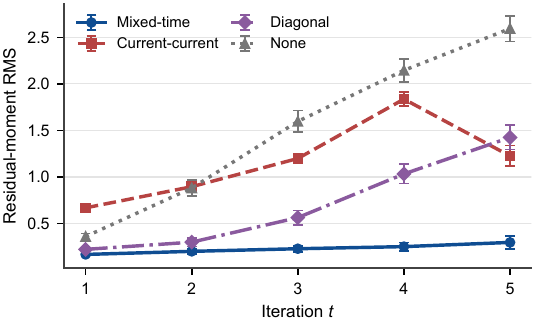}
\caption{Reaction-substitute ablation at $\gamma=0.7$, $\nu=0.5$, and
$(I_1,I_2,I_3)=(120,150,180)$.  At each iteration, curves average the modewise
residual-moment RMS. Bars show one standard error across $30$ seedwise mode averages.}
\label{fig:reaction-substitutes}
\end{figure}

\begin{figure}[ht]
\centering
\includegraphics[width=0.90\linewidth]{
  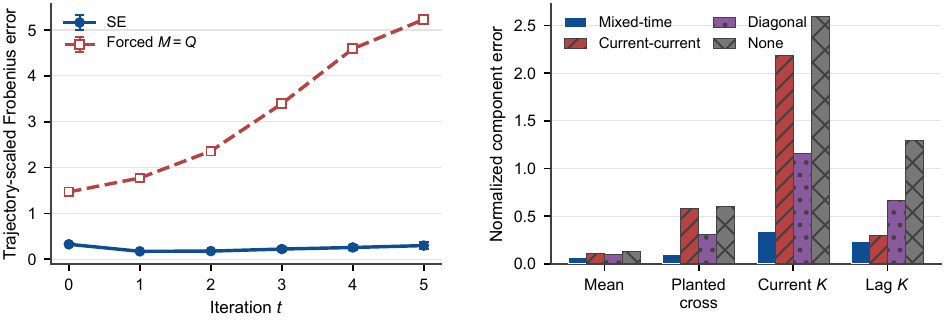}
\caption{Supplementary off-Nishimori separation and reaction diagnostics. Left: SE
versus the deliberately misspecified forced-$\m{M}=\m{Q}$ baseline
(means with one standard error across seeds).
Right: mean values of the four normalized residual
components for each reaction variant in Figure~\ref{fig:reaction-substitutes},
averaged over modes, iterations $t=1,\ldots,5$, and seeds.}
\label{fig:core-phenomena-full}
\end{figure}

Figure~\ref{fig:reaction-substitutes} compares the exact mixed-time reaction
with the current--current, diagonal, and no-reaction substitutes.  At
$(120,150,180)$, the arithmetic mean of the modewise residual-moment RMS over
the three modes, iterations $t=1,\ldots,5$, and $30$ realizations is $0.230$
for the exact reaction and $1.165$ for current--current.

\begin{figure}[ht]
\centering
\includegraphics[width=0.82\linewidth]{
  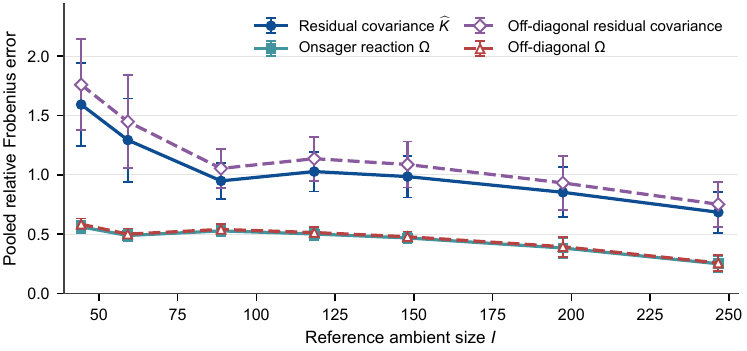}
\caption{Residual covariance $\widehat{\m{K}}$ and
Onsager reaction matrices at $\gamma=1$, the largest mixing value tested.
Curves show relative errors against SE across seven sizes at $T=5$,
using either all entries or only off-diagonal entries.
Bars indicate one standard error over $30$ seeds for the five
smaller sizes and eight seeds for the two larger sizes.}
\label{fig:strong-core-stress}
\end{figure}

Figure~\ref{fig:strong-core-stress} compares the
empirical residual covariance and Onsager reaction with SE. For each seed
and each quantity, the relative Frobenius error is
\begin{equation*}
 \left\{
 \frac{\sum_{C\in\mathcal C}\normF{\widehat C-C}^2}
      {\sum_{C\in\mathcal C}\normF{C}^2}
 \right\}^{1/2},
\end{equation*}
where $\mathcal C$ contains the SE blocks for all
modes. For the residual covariance, $\widehat C=\widehat{\m{K}}_n^{s,t}
=I_n^{-1}(\m{R}_n^s)^\T\m{R}_n^t$ and $C=\m{K}_n^{s,t}$ for
$0\leq s\leq t\leq T$. For the Onsager reaction, $\widehat C=\m{\Omega}_{n,I}^t$
and $C=\m{\Omega}_n^t$ for $1\leq t\leq T$.
The off-diagonal curves apply the same formula after zeroing every diagonal.
Pooling before division prevents a single nearly zero target entry from
dominating the scale.

\FloatBarrier

At the largest reaction size, averaging within each mode over iterations
$t=1,\ldots,5$ and $30$ realizations gives residual-moment RMS values
$0.242,0.229,0.219$ for the mixed-time reaction and
$0.780,0.713,0.634$ for the best altered reaction, which is the diagonal
variant for this diagnostic. At $(120,150,180)$,
the largest size on the original grid, the
pooled relative history-overlap errors for $\gamma=0.2,0.7,1$ are
$0.203$, $0.285$, and $0.501$, respectively.
At $\gamma=1$ and this size, the errors
for the residual covariance $\widehat{\m{K}}$ and the Onsager reaction are
$0.985$ and $0.468$. Restricting to off-diagonal entries gives $1.087$ and
$0.478$, respectively. The same four errors are $0.853/0.384/0.932/0.395$ at
$(160,200,240)$ and $0.685/0.251/0.752/0.258$ at $(200,250,300)$.
From the largest size on the original grid to the largest extended size,
the pooled $\m{Q}$-history error decreases from $0.535$ to $0.333$, and the
normalized residual-moment RMS from $0.578$ to $0.385$. Together, these trends
provide finite-size evidence that both the trajectory overlaps and the exact
reaction coefficients approach their SE values, while the strongest core
has the largest history-overlap errors on the common size grid.

\subsubsection{Equal-energy core comparison}
\label{app:equal-energy}
We used $\widetilde{\ten{C}}(\gamma)=\ten{C}(\gamma)
\sqrt{3.47/(2+3\gamma^2)}$ in the observation, AMP update, and MC-SE.
At each of the five sizes, the three shapes share 30 draws of the planted
factors, initialization noise, and observation noise. All other settings are
those of the non-diagonal-core scaling experiment in
Table~\ref{tab:experiment-config}. The $\gamma=0.7$ core already has
squared Frobenius norm $3.47$ and is unchanged by the normalization.

\begin{figure}[htb]
\centering
\includegraphics[width=0.92\linewidth]{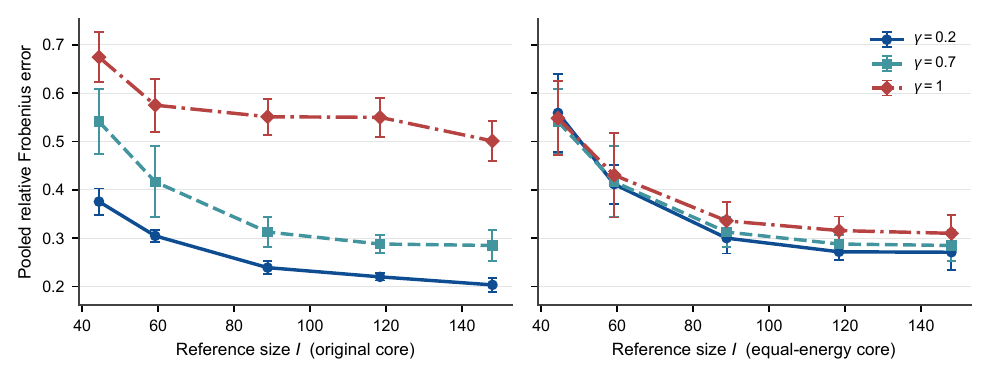}
\caption{History-overlap prediction errors for the original cores (left)
and for equal-energy cores (right). Each point averages the pooled relative
$M,Q$ error over 30 realizations. Bars show one standard error.}
\label{fig:equal-energy}
\end{figure}

From the smallest to largest size, mean errors fall from $0.559$ to $0.271$,
$0.541$ to $0.285$, and $0.548$ to $0.310$ for $\gamma=0.2,0.7,1$,
respectively (Figure~\ref{fig:equal-energy}). At the largest size, the gap in
mean error between $\gamma=1$ and $\gamma=0.2$ was $0.298$ for the original
cores and $0.039$ after normalization. For the equal-energy cores, regressing
log mean error on log reference size over the five tested sizes gives slopes of
$-0.61$, $-0.54$, and $-0.48$ for $\gamma=0.2,0.7,1$, respectively.
We decomposed the mean \emph{squared} discrepancy of the stacked $M,Q$ blocks
into the squared distance of the 30-run mean from its SE target and the mean
squared distance of individual runs from that mean.
At the largest size, run-to-run variation accounts for $97.2\%$, $95.1\%$,
and $93.1\%$ of the total for $\gamma=0.2,0.7,1$, respectively.
An independent MC-SE reference (120,000 rows per mode) changed each mean
relative error by at most $0.0042$.

\subsection{Covariance-dependent updates with unequal channel dimensions}
\label{app:unequal-covariance-validation}

For the unequal-channel study in Table~\ref{tab:experiment-config}, the core is obtained by reshaping
$(\sin k+0.35\cos(2k))_{k=1}^{24}$ into a $2\times3\times4$ array in
column-major order, then rescaling it to squared Frobenius norm $2.5$.

The matched Gaussian side-channel initialization is
\begin{equation}
 \m{X}_n^0
 =q_{\mathrm{init}}\m{A}_n
  +\sqrt{q_{\mathrm{init}}(1-q_{\mathrm{init}})}\,\m{E}_{n,\mathrm{init}},
 \label{eq:coverage-initialization}
\end{equation}
where the initialization-noise entries are independent standard Gaussians,
independent of the planted arrays and observation noise.  The parameter
$q_{\mathrm{init}}$ is the initial signal overlap:
$\m{M}_n^0=\m{Q}_n^{0,0}=q_{\mathrm{init}}\m{I}_{P_n}$ in SE.
The row map in Table~\ref{tab:experiment-config} is the Gaussian posterior mean
for the matched effective channel, as derived
in Appendix~\ref{app:bayes-matched-reduction}.  It depends on the covariance
input and satisfies the required regularity conditions on every bounded
subset of the cone of positive semidefinite matrices.  The finite recursion uses its empirical covariance inputs
and exact mixed-time Onsager reaction, with synchronous updates and no damping
or parameter learning.

The seed list is shared across sizes, and comparisons between sizes are therefore
paired.  Since the row maps are linear at fixed SE coefficients, Gaussian
second-moment identities evaluate the full SE history without Monte Carlo
sampling.  For comparison, we also compute two independent MC-SE estimates,
each using $120{,}000$ rows per mode.
Table~\ref{tab:unequal-covariance-calibration} uses the deterministic moment
recursion as its reference.

The pooled relative Frobenius errors use the following time ranges.
Signal and iterate overlaps include the final iterate:
$0\leq t\leq T+1$ for $\m{M}$ and $0\leq s\leq t\leq T+1$ for $\m{Q}$.
Covariance blocks use $0\leq s\leq t\leq T$, average Jacobians use
$1\leq t\leq T+1$, and reactions use $1\leq t\leq T$.
Here $\m{K}_{n,I}^{s,t}$ is computed from the iterate overlaps, not from sample residual covariances.

At $(120,150,180)$, the nominal entrywise signal-to-noise
ratio is $10\log_{10}(\normF{\ten{C}}^2/(\nu I^2))\approx-37.2$~dB.
The relative Frobenius errors of the stacked covariance blocks average
$39.0\%$ over the 30 runs. Averaging the blocks before comparing them with
the same deterministic SE target gives a relative error of $6.46\%$.
The mean squared distance of the runs from their sample mean accounts for
$98.4\%$ of their mean squared distance from the SE target.

\begin{figure}[t]
\centering
\includegraphics[width=0.94\linewidth]{
 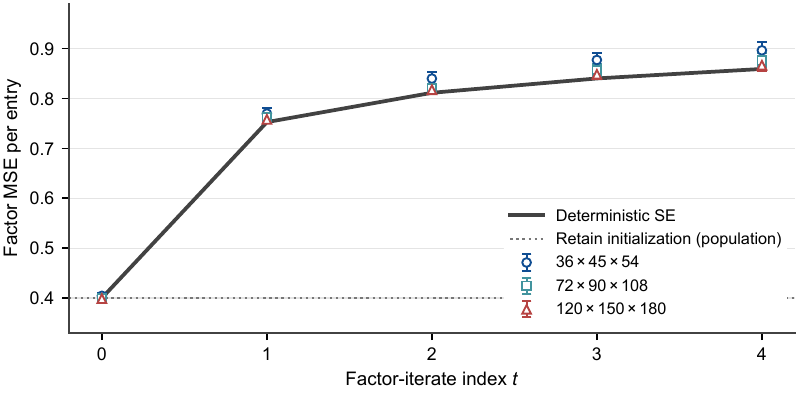}
\caption{SE predictions of factor MSE for Gaussian updates with unequal
channel dimensions in Table~\ref{tab:experiment-config}. With $T=3$, the displayed iterates
are $t=0,\ldots,4$.  Markers show empirical means and one standard error over
30 realizations per size. The solid curve is the deterministic SE prediction.
The dotted line is the population risk of retaining the initialization.}
\label{fig:unequal-gaussian-mse}
\end{figure}

Figure~\ref{fig:unequal-gaussian-mse} complements the coefficient and overlap
errors in Table~\ref{tab:unequal-covariance-calibration} with the complete
factor-MSE trajectory and its deterministic SE prediction.
At the largest size, the mean factor MSE at the final iteration is $0.867\pm0.012$, compared with
the SE prediction $0.859$ and initial population MSE $0.4$.
Bayes matching here refers to the current effective Gaussian channel.
The agreement shows that SE also predicts deterioration from an informative
initialization for this particular update rule.

\subsection{Exact factorized implementation of the Onsager reaction}
\label{app:reaction-factorization-experiment}

Proposition~\ref{prop:finite-calculus} gives an exact factorization of the
Onsager reaction at finite system size in terms of cross-time iterate overlaps
and denoiser Jacobians averaged over rows within each mode. We verify this
identity numerically and compare
its two implementations using
the exact Rademacher posterior-mean denoiser
\begin{equation*}
 \v{f}(\v{b};\m{K})=\E_q[\v{a}\mid\v{b}],\qquad
 q(\v{a}\mid\v{b})\propto
 \exp\!\left\{\v{b}\v{a}^{\T}-\frac12\v{a}\m{K}\v{a}^{\T}\right\},
 \quad \v{a}\in\{-1,1\}^2.
\end{equation*}
Its row Jacobian is the posterior covariance
$\operatorname{Cov}_q(\v{a}\mid\v{b})$, which generally varies with
$\v{b}$.

The comparison uses $N=3$, $P_n=2$, the non-diagonal core with $\gamma=0.7$,
$\nu=0.6$, and the asymmetric dimension tuples
\begin{equation*}
 \{(24,30,36),(48,60,72),(72,90,108),(96,120,144),(120,150,180)\}.
\end{equation*}
Because the identity holds for arbitrary finite-system iterates and rowwise
Jacobians, the benchmark isolates the reaction calculation from field
contraction and denoising.  Paired correlated Gaussian iterate arrays generate
common inputs, and both implementations receive the same fields and rowwise
Jacobians.  The row-explicit reference materializes the Cartesian
ambient-index contributions in \eqref{eq:local-chain-reaction}.  The factorized
path forms the cross-time iterate overlaps and average denoiser Jacobians before
evaluating \eqref{eq:empirical-reaction}.

For fixed $N$ and channel dimensions, the row-explicit contraction costs
$O(\sum_n I_{\minusn})=O(I^{N-1})$ under proportional growth.  Forming the
overlaps and average Jacobians for the factorized path costs
$O(\sum_m I_mP_m^2)=O(I)$.

To quantify equality and nontrivial row dependence, define
$\overline{\m{J}}_m=I_m^{-1}\sum_{i_m=1}^{I_m}\m{J}_{m,i_m}$ and report
\begin{equation*}
 e_{\Omega}
 =\left(
   \frac{\sum_n\|\m{\Omega}_n^{\mathrm{row}}
                   -\m{\Omega}_n^{\mathrm{fact}}\|_{\mathrm F}^2}
        {\sum_n\|\m{\Omega}_n^{\mathrm{fact}}\|_{\mathrm F}^2}
  \right)^{1/2},\qquad
 d_J
 =\left(
   \frac{\sum_m\sum_{i_m}
          \|\m{J}_{m,i_m}-\overline{\m{J}}_m\|_{\mathrm F}^2}
        {\sum_m\sum_{i_m}\|\m{J}_{m,i_m}\|_{\mathrm F}^2}
  \right)^{1/2}.
\end{equation*}

\begin{figure}[t]
\centering
\includegraphics[width=0.96\linewidth]{
  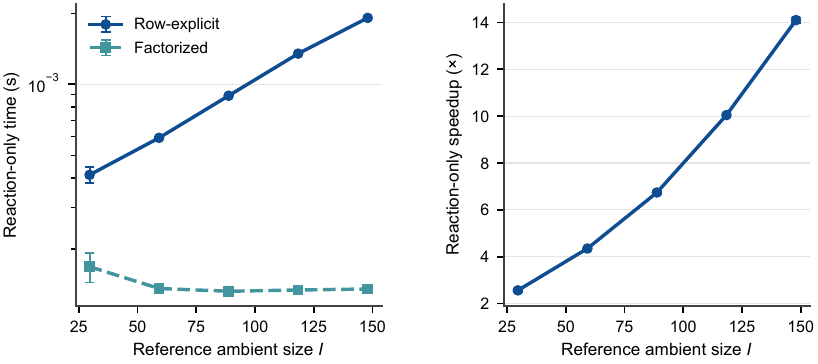}
\caption{Exact factorization of the fully observed chain-rule Onsager reaction.
Left: time spent computing the reaction alone.  Right: speedup of the
factorized implementation over the row-explicit implementation.
The row-explicit reference materializes the Cartesian ambient-index
contraction, whereas the factorized path uses cross-time overlaps and
denoiser Jacobians averaged over rows within each mode.  Points show means and bars show one standard error over twelve
independent realizations per dimension tuple.  Reaction-only timings exclude
field contraction, denoising, and data generation.}
\label{fig:reaction-factorization}
\end{figure}

Figure~\ref{fig:reaction-factorization} shows twelve independent
realizations per dimension tuple, with execution order alternated after
warmup.  Across all runs, the maximum reaction discrepancy is
$e_{\Omega}=1.65\times10^{-15}$, while the minimum pooled relative within-mode
Jacobian dispersion is $d_J=0.451$.  At the largest dimension tuple, the
mean and median reaction-only speedups are $14.10\times$ and $14.08\times$,
respectively. At the largest size, storing the mode-averaged Jacobians uses
$12$ entries, compared with $1800$ for all rowwise Jacobians.

\FloatBarrier
\begin{table}[ht]
\noindent\textbf{Shared settings for Table~\ref{tab:downstream-config}.}
The representation, terminal-readout, and frozen-denoiser studies in
Table~\ref{tab:downstream-config} share $N=3$, $P_n=2$, the non-diagonal
core with $\gamma=0.7$, and the exact mixed-time reaction. Their initialization is
$\m{X}_n^0=\m{A}_n\m{P}_r+0.5\m{E}_{n,\mathrm{init}}$, with
$\m{P}_r$ as specified above and standard Gaussian initialization noise
independent of the planted factors and observation noise.

\caption{Configurations for representation calibration, terminal history readouts,
and frozen-denoiser ranking. S, M, and L denote ambient dimensions
$(48,60,72)$, $(72,90,108)$, and $(120,150,180)$, respectively.
Finite-system repetitions are per noise--size
setting. MC-SE sample sizes are rows per mode, and multipliers count independent samples.}
\label{tab:downstream-config}
\centering
\setlength{\tabcolsep}{2.5pt}
\renewcommand{\arraystretch}{1.12}
\begin{tabular}{
 >{\raggedright\arraybackslash}p{0.19\linewidth}
 >{\raggedright\arraybackslash}p{0.15\linewidth}
 >{\raggedright\arraybackslash}p{0.23\linewidth}
 >{\raggedright\arraybackslash}p{0.10\linewidth}
 >{\raggedright\arraybackslash}p{0.23\linewidth}}
\toprule
Study & Noise, sizes, horizon & Base row map & Finite runs & MC-SE samples \\
\midrule
Representation calibration
& $\nu=0.5$; $\mathcal I_5$; $T=5$
& $1.35\tanh(\v{b}\m{W}_r)$
& $12$
& Reference: $120{,}000$ \\
Fixed-base-map readouts
& $\nu=0.5,0.2,$\newline $0.1,0.05$;\newline S/M/L; $T=3$
& Fixed map \eqref{eq:readout-base-map}
& $30$
& Fit: $100{,}000$\newline Select: $2\times65{,}536$\newline Validate: $2\times120{,}000$ \\
Noise-specific readouts
& $\nu\in\{0.5,0.6\}$; S/M/L; $T=3$
& Selected maps,\newline one per noise level
& $30$
& Same sample sizes as fixed-base-map readouts, with disjoint samples \\
Frozen-denoiser ranking
& $\nu\in\{0.5,0.6\}$; S/M/L; $T=3$
& $64$ frozen\newline $\kappa\tanh(\v{b}\m{W})$ maps
& $8$
& Score: $3\times65{,}536$ \\
\bottomrule
\end{tabular}
\end{table}

\FloatBarrier
\subsection{Representation calibration}
\label{app:representation-experiments}

For the representation study in Table~\ref{tab:downstream-config}, the probe task uses
$\v{w}_\star=(0.8,-0.6)^\T$ and $\sigma_\varepsilon^2=0.25$ in every mode,
and no averaging over label directions is performed. The top-CCA error is
absolute because its target can be zero and correlations already lie on a
fixed scale. Probe-risk error is relative to the SE magnitude, which is at
least the label-noise variance $0.25$. For the CCA
and probe-risk rank checks, we count only eigenvalues of each covariance matrix
$\m{S}$ above the relative cutoff
$10^{-6}\max\{\lambda_{\max}(\m{S}),\varepsilon_{\rm mach}\}$, where
$\varepsilon_{\rm mach}$ is machine precision.

\begin{figure}[ht]
\centering
\includegraphics[width=0.96\linewidth]{
  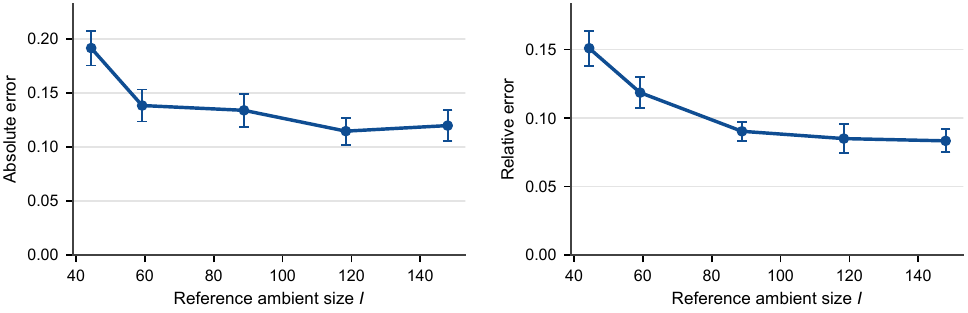}
\caption{Empirical--SE calibration of representation observables under the
exact covariance-derivative reaction.  Left: absolute error in the top canonical
correlation.  Right: relative error in the population probe risk.
For this experiment, $N=3$, $P_n=2$, $\gamma=0.7$,
$\nu=0.5$, and $T=5$.  Each point first averages the valid error over modes
and iterations within a finite-system realization and then over $12$ seeds; bars
show one standard error across seeds.  The SE reference uses $120{,}000$ rows per mode.
Both endpoint errors decrease over the displayed size range.}
\label{fig:representation-calibration}
\end{figure}

Figure~\ref{fig:representation-calibration} tests the two main representation
consequences of Corollary~\ref{cor:representation-statistics}.  From the
smallest to largest size, the empirical--SE errors in top canonical
correlation and population probe risk decrease from $0.192$ and $0.151$ to
$0.120$ and $0.0833$.

\subsection{SE-calibrated terminal history readouts}
\label{app:history-readout-experiment}

We detail the fixed-base-map experiment of Section~\ref{sec:history-readout-experiment},
then compare readouts under additional noise-specific base maps.

\subsubsection{Base recursion and calibration}

The readout configurations in Table~\ref{tab:downstream-config} use the
history $X^0,\ldots,X^4$ and $B^0,\ldots,B^3$.
The fixed-base-map experiment uses
\begin{equation}
 f(\v{b},\m{S})
 =0.86127937\,\tanh\!\left(
 \v{b}\begin{bmatrix}
 -0.28597478&-0.33447121\\
 0.73263150&0.81488320
\end{bmatrix}\right),
 \label{eq:readout-base-map}
\end{equation}
with parameters displayed to eight decimal places. This untrained map is
shared across modes and iterations.
Only the noise coefficient varies in the fixed-base-map AMP recursion.
Each $\nu$ remains fixed across ambient sizes, preserving the
proportional-growth scaling. For the standard Gaussian prior, the ratio
of expected signal and noise energies is $3.47/(\nu I^2)$, approximately
$-35.0,-31.0,-28.0,-25.0$ dB at the largest size for
$\nu=0.5,0.2,0.1,0.05$, respectively.

For each feature set $X^0$, $[X^0,B^0]$, and $[X^0,B^{0:3}]$, we fit
\eqref{eq:terminal-ridge-readout} at $\lambda\in\{0.001,0.01,0.1,1\}$.
At each known noise level, independent SE samples of the sizes in
Table~\ref{tab:downstream-config} are used for fitting, selection, and validation.
The fitting sample estimates the readout moments. The two selection samples
score the twelve readouts by factor MSE. Their average selects
a ridge value within each feature set and an overall readout, with ties
resolved by feature order and ascending ridge. The two validation samples
give held-out loss predictions. The fitted matrices are frozen across all
three sizes before finite-system evaluation, paired across
readouts, noises, and sizes.
Finite-system planted factors are used only for evaluation.

Besides the raw initialization and final iterate, the principal baseline
is the analytic Gaussian estimator based on $X^0$ alone:
\begin{equation}
 \widehat{\m{A}}_{n,\mathrm{init}}
 =\m{X}_n^0(\m{P}_r^\T\m{P}_r+0.25\m{I}_2)^{-1}\m{P}_r^\T.
 \label{eq:calibrated-initialization-readout}
\end{equation}
Its population factor MSE per entry is
$\tfrac12\tr[(\m{I}_2+4\m{P}_r\m{P}_r^\T)^{-1}]=0.48150$, compared
with $0.54125$ for retaining $X^0$. The tables instead use same-realization
empirical baselines.

Factor MSE is the fitting and selection objective. Tensor NMSE is evaluated separately:
\begin{equation}
 \frac{\normF{\widehat{\ten{Z}}-\ten{Z}}^2}{\normF{\ten{Z}}^2},
 \qquad
 [\widehat{\ten{Z}}]_{\v{i}}
 =\sum_{\v{p}}\ten{C}_{\v{p}}
   \prod_{n=1}^N[\widehat{\m{A}}_n]_{i_np_n}.
 \label{eq:readout-tensor-nmse}
\end{equation}
We compute this ratio per realization before averaging, using the finite
factorization in Appendix~\ref{app:finite-algebra} for the readout factors.

\subsubsection{Fixed-base-map noise sweep}

The finite-system evaluation samples are independent of those used for
fitting and selection. Each of the $360$ trajectories is computed once and
evaluated under all frozen readouts.
Table~\ref{tab:readout-factor-sweep} reports the factor losses.
At every noise level, SE selects $\lambda=0.001$ for both $[X^0,B^0]$ and
full history, and selects full history overall.

\begin{table}[ht]
\centering
\setlength{\tabcolsep}{3pt}
\caption{Factor MSE for the fixed-base-map noise sweep. Empirical entries are
means with one standard error over all $30$ realizations. The last column is
the independent held-out SE prediction for full history.}
\label{tab:readout-factor-sweep}
\begin{tabular}{ccccccc}
\toprule
$\nu$ & Size & Calibrated $X^0$ & Raw $X^4$ & $[X^0,B^0]$ & Full history & \shortstack{History\\SE MSE} \\
\midrule
$0.5$ & S & $0.485\pm0.007$ & $0.869\pm0.022$ & $0.367\pm0.006$ & $0.512\pm0.075$ & $0.310$ \\
$0.5$ & M & $0.481\pm0.005$ & $0.896\pm0.018$ & $0.362\pm0.004$ & $0.400\pm0.043$ & $0.310$ \\
$0.5$ & L & $0.479\pm0.003$ & $0.893\pm0.015$ & $0.360\pm0.003$ & $0.334\pm0.005$ & $0.310$ \\
$0.2$ & S & $0.485\pm0.007$ & $0.808\pm0.018$ & $0.287\pm0.006$ & $0.266\pm0.014$ & $0.184$ \\
$0.2$ & M & $0.481\pm0.005$ & $0.794\pm0.010$ & $0.278\pm0.004$ & $0.221\pm0.010$ & $0.184$ \\
$0.2$ & L & $0.479\pm0.003$ & $0.774\pm0.007$ & $0.271\pm0.003$ & $0.202\pm0.005$ & $0.184$ \\
$0.1$ & S & $0.485\pm0.007$ & $0.786\pm0.012$ & $0.230\pm0.005$ & $0.176\pm0.007$ & $0.121$ \\
$0.1$ & M & $0.481\pm0.005$ & $0.798\pm0.008$ & $0.213\pm0.006$ & $0.149\pm0.006$ & $0.121$ \\
$0.1$ & L & $0.479\pm0.003$ & $0.791\pm0.006$ & $0.198\pm0.003$ & $0.136\pm0.003$ & $0.121$ \\
$0.05$ & S & $0.485\pm0.007$ & $0.792\pm0.012$ & $0.186\pm0.007$ & $0.125\pm0.006$ & $0.075$ \\
$0.05$ & M & $0.481\pm0.005$ & $0.804\pm0.008$ & $0.161\pm0.008$ & $0.106\pm0.006$ & $0.075$ \\
$0.05$ & L & $0.479\pm0.003$ & $0.797\pm0.006$ & $0.138\pm0.002$ & $0.091\pm0.002$ & $0.075$ \\
\bottomrule
\end{tabular}
\end{table}

\begin{table}[ht]
\centering
\setlength{\tabcolsep}{4pt}
\caption{Tensor NMSE from \eqref{eq:readout-tensor-nmse}. Empirical entries give
means and one standard error over $30$ realizations. The last column averages
the full-history tensor NMSE predictions from two held-out SE samples per noise level.}
\label{tab:readout-tensor-sweep}
\begin{tabular}{cccccc}
\toprule
$\nu$ & Size & Calibrated $X^0$ & $[X^0,B^0]$ & Full history & \shortstack{History\\SE NMSE} \\
\midrule
$0.5$ & S & $0.875\pm0.006$ & $0.744\pm0.015$ & $16.116\pm8.424$ & $0.647$ \\
$0.5$ & M & $0.867\pm0.004$ & $0.739\pm0.008$ & $5.300\pm3.455$ & $0.647$ \\
$0.5$ & L & $0.867\pm0.002$ & $0.739\pm0.007$ & $0.859\pm0.069$ & $0.647$ \\
$0.2$ & S & $0.875\pm0.006$ & $0.674\pm0.020$ & $1.222\pm0.323$ & $0.385$ \\
$0.2$ & M & $0.867\pm0.004$ & $0.648\pm0.035$ & $0.706\pm0.160$ & $0.385$ \\
$0.2$ & L & $0.867\pm0.002$ & $0.608\pm0.009$ & $0.484\pm0.017$ & $0.385$ \\
$0.1$ & S & $0.875\pm0.006$ & $0.724\pm0.079$ & $0.722\pm0.149$ & $0.254$ \\
$0.1$ & M & $0.867\pm0.004$ & $0.616\pm0.108$ & $0.440\pm0.077$ & $0.254$ \\
$0.1$ & L & $0.867\pm0.002$ & $0.485\pm0.010$ & $0.324\pm0.013$ & $0.254$ \\
$0.05$ & S & $0.875\pm0.006$ & $0.909\pm0.201$ & $0.561\pm0.117$ & $0.159$ \\
$0.05$ & M & $0.867\pm0.004$ & $0.643\pm0.219$ & $0.339\pm0.063$ & $0.159$ \\
$0.05$ & L & $0.867\pm0.002$ & $0.377\pm0.013$ & $0.231\pm0.011$ & $0.159$ \\
\bottomrule
\end{tabular}
\end{table}

At the largest size, full-history factor MSE is $0.334,0.202,0.136,0.091$
for $\nu=0.5,0.2,0.1,0.05$, respectively, below the calibrated-initialization
MSE of $0.479$ throughout. The improvements are $57.8\%$, $71.7\%$, and
$81.1\%$ at the three lower noise levels.
At these noise levels, the mean paired differences in factor MSE
(full history minus the $[X^0,B^0]$ readout) are
$-0.0685,-0.0628,-0.0473$, with one-sided $95\%$ Student-$t$ upper limits
$-0.0627,-0.0594,-0.0445$. At the same settings, full-history readouts also
reduce tensor NMSE relative to both baselines (Table~\ref{tab:readout-tensor-sweep}).

\subsubsection{Additional base-map comparisons}

The noise-specific readout experiments in Table~\ref{tab:downstream-config}
use base maps selected in Appendix~\ref{app:surrogate-protocol}.
They use the same calibration procedure with disjoint samples.
The $[X^0,B^0]$ readout improves factor MSE over calibrated initialization at
all six settings. Full history adds factor information at the largest size,
but does not consistently improve tensor reconstruction.

\begin{table}[ht]
\centering
\setlength{\tabcolsep}{3pt}
\caption{Additional noise-specific base-map comparisons. Entries are means with one standard
error over $30$ realizations. The four central columns provide factor MSE, and
the last provides tensor NMSE for the full-history readout.}
\label{tab:readout-initial-check}
\begin{tabular}{ccccccc}
\toprule
$\nu$ & Size & Calibrated $X^0$ & Raw $X^4$ & $[X^0,B^0]$ & Full history & \shortstack{History\\tensor NMSE} \\
\midrule
$0.5$ & S & $0.481\pm0.008$ & $0.832\pm0.023$ & $0.361\pm0.006$ & $0.604\pm0.137$ & $49.003\pm33.818$ \\
$0.5$ & M & $0.483\pm0.005$ & $0.860\pm0.024$ & $0.361\pm0.005$ & $0.397\pm0.032$ & $4.351\pm2.238$ \\
$0.5$ & L & $0.489\pm0.005$ & $0.906\pm0.016$ & $0.372\pm0.004$ & $0.347\pm0.008$ & $0.997\pm0.219$ \\
$0.6$ & S & $0.481\pm0.008$ & $0.899\pm0.017$ & $0.374\pm0.006$ & $0.680\pm0.190$ & $94.396\pm76.537$ \\
$0.6$ & M & $0.483\pm0.005$ & $0.931\pm0.015$ & $0.376\pm0.005$ & $0.392\pm0.025$ & $3.123\pm1.481$ \\
$0.6$ & L & $0.489\pm0.005$ & $0.970\pm0.009$ & $0.387\pm0.004$ & $0.355\pm0.006$ & $0.906\pm0.126$ \\
\bottomrule
\end{tabular}
\end{table}

\subsubsection{Finite-size prediction and selection errors}

In the sweep with a fixed base map, we compare predicted and observed factor
MSE for the full-history readout. At the smallest size, the gaps are
$0.2014,0.0820,0.0547,0.0504$ across $\nu=0.5,0.2,0.1,0.05$.
At $\nu=0.5$, the gap at the middle size is $0.0899$.
The $[X^0,B^0]$ readout also has a $0.0693$ gap at the smallest size and
$\nu=0.05$. Estimation gains therefore need not imply small SE prediction
errors at these sizes.

The selected readout has zero observed regret among the twelve fitted
candidates at the two larger sizes for each of the three lower noise levels.
At the smallest size, the regrets are $39.43\%,1.54\%,0.188\%,0\%$ across
the four noise levels. At $\nu=0.5$, the regrets at the middle and largest
sizes are $10.62\%$ and $0\%$, respectively.
These sample-mean comparisons do not establish a population uniqueness gap.

Tensor NMSE can be substantially larger despite moderate factor MSE.
At $\nu=0.5$, the fixed-base full-history readout has tensor NMSE
$16.116$ and $5.300$ at the smallest and middle sizes.
At $\nu=0.2$ and the smallest size, full-history tensor NMSE also exceeds
the calibrated baseline. At $\nu=0.05$ and the smallest size, the
$[X^0,B^0]$ readout also exceeds that baseline. The additional noise-specific base-map
comparisons show still larger full-history tensor errors
(Table~\ref{tab:readout-initial-check}).
For a frozen linear readout, factor loss is a linear combination of empirical
second moments of the planted rows and history features. Moment discrepancies
therefore affect the loss prediction, with sensitivity set by the readout
weights. Tensor reconstruction multiplies readout factors across modes and can
further amplify their fluctuations. Quantifying these effects requires
per-realization, modewise analysis.
Calibration uses the known core, noise coefficient, planted-row law, and
informative initialization law, so these results concern model-informed
estimation from a fixed-horizon trajectory.

Independent held-out SE samples differ by at most $0.0043$ in factor MSE in
the fixed-base-map sweep.

\subsubsection{Paired comparison with HOOI}
\label{app:paired-tucker}
At each noise level, we evaluated the frozen full-history readout and
rank-$(2,2,2)$ HOOI on the same 30 test tensors of size $(120,150,180)$.
HOOI used either a spectral initialization from the observed tensor or a
warm start from the column spaces of the AMP initialization $X_n^0$.
HOOI estimated the core, whereas the readout used the known core and
weights fitted on independent SE samples. With a fit-change tolerance of
$10^{-6}$, all 240 HOOI fits stopped within 32 sweeps, below the limit of 100.

In Table~\ref{tab:paired-tucker-main}, the full-history readout had lower
mean tensor NMSE than warm-start HOOI at $\nu=0.50$ and $0.20$, and higher
mean tensor NMSE at $\nu=0.10$ and $0.05$.

\subsection{Ranking frozen denoisers using surrogate scores}
\label{app:surrogate-protocol}

For candidate $j$ in the frozen-denoiser study of
Table~\ref{tab:downstream-config}, the ranked finite-system
and SE population losses are
\begin{equation}
 \operatorname{MSE}_{I,j}
 =\frac{\sum_{n=1}^N I_n^{-1}
    \normF{\m{X}_{n,j}^{T+1}-\m{A}_n}^2}{\sum_{n=1}^N P_n},
 \qquad
 \operatorname{MSE}_{\mathrm{SE},j}
 =\frac{\sum_{n=1}^N
    \E\norm{\v{x}_{n,j}^{T+1}-\v{a}_n}_2^2}{\sum_{n=1}^N P_n}.
 \label{eq:surrogate-mse-definitions}
\end{equation}

The panel consists of $64$ randomly sampled, untrained row maps of the form
$\kappa\tanh(\v{b}\m{W})$, with i.i.d. uniform entries of $\m{W}$ on $[-1,1]$ and
$\kappa$ drawn uniformly from $[0.55,1.75]$.  The complete panel and its ordering are
frozen before any loss is evaluated. Independent MC-SE samples of the sizes
in Table~\ref{tab:downstream-config} score each candidate. The three MC scores are averaged before
selection. The smallest average selects one candidate per noise level, shared
across the three sizes.  
The $\nu=0.6$ setting uses the same panel and protocol with only the noise
coefficient changed from $\nu=0.5$.  

\begin{figure}[H]
\centering
\includegraphics[width=\linewidth]{
 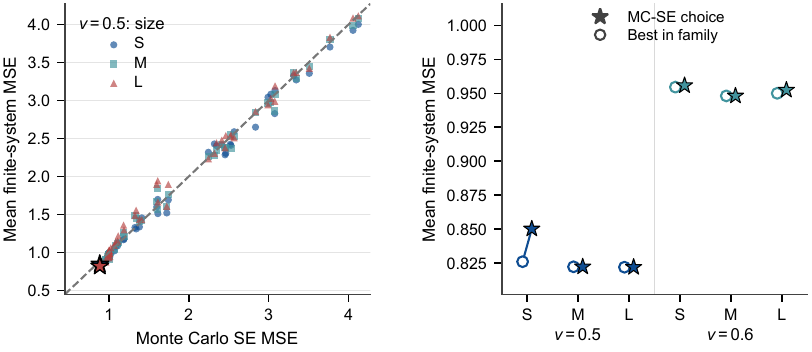}
\caption{Calibration and within-family selection. Left: $\nu=0.5$
calibration with MC-SE choices starred.  Right: selected and best-in-family
mean losses at both noise levels. S/M/L denote the three increasing sizes.
}
\label{fig:surrogate-selection-baselines}
\end{figure}

Figure~\ref{fig:surrogate-selection-baselines} and Table~\ref{tab:surrogate-ranking}
show calibration and selection for this fixed panel across all six
size--noise settings. These losses concern the raw final iterates, distinct
from the terminal readouts above.

The population per-entry MSEs of retaining the initialization and using the
zero estimator are, respectively,
\[
 L_{\mathrm{init}}
 =\tfrac12\normF{\m{P}_r-\m{I}_2}^2+0.25=0.54125,
 \qquad L_{\mathrm{zero}}=1.
\]
At $\nu=0.5$, MC-SE selects a map whose mean finite-system losses at the
three increasing sizes are $0.8503$, $0.8224$, and $0.8221$.  At
$\nu=0.6$, the selected map has losses
$0.9558$, $0.9481$, and $0.9525$.

\begin{table}[H]
\caption{Evaluating surrogate scores for frozen row maps. We select the
candidate with the lowest MSE averaged over the MC-SE selection samples. Rank gives its position
when candidates are ordered by mean loss in the finite system. Regret is its
relative mean finite-system loss above the best candidate under the same
size--noise setting.  Zero means no excess loss is observed under this
sample-mean benchmark.}
\label{tab:surrogate-ranking}
\centering
\setlength{\tabcolsep}{4pt}
\begin{tabular}{ccccccc}
\toprule
$\nu$ & Ambient dimensions & Pearson & Spearman & \shortstack{Top-$8$\\overlap}
& \shortstack{Rank of\\MC-SE choice} & \shortstack{Observed\\regret (\%)} \\
\midrule
$0.5$ & $(48,60,72)$    & $0.9975$ & $0.9764$ & $6/8$ & $3$ & $2.92$ \\
$0.5$ & $(72,90,108)$   & $0.9977$ & $0.9871$ & $7/8$ & $1$ & $0$ \\
$0.5$ & $(120,150,180)$ & $0.9960$ & $0.9743$ & $6/8$ & $1$ & $0$ \\
$0.6$ & $(48,60,72)$    & $0.9774$ & $0.9755$ & $6/8$ & $2$ & $0.124$ \\
$0.6$ & $(72,90,108)$   & $0.9984$ & $0.9787$ & $6/8$ & $1$ & $0$ \\
$0.6$ & $(120,150,180)$ & $0.9975$ & $0.9769$ & $6/8$ & $2$ & $0.257$ \\
\bottomrule
\end{tabular}
\end{table}

\FloatBarrier
\subsection{One-step state evolution near zero overlap}
\label{app:local-stability-experiment}

We evaluate one population update from
Corollary~\ref{cor:zero-overlap-stability}.  Take $N=3$, $P_n=2$, mode ratios $4{:}5{:}6$, $\nu=0.6$, the
non-diagonal core with $\gamma=0.7$, and the row map
$f(\v{b},\m{K})=\tanh(\v{b}\m{W}_g)$ from the non-diagonal-core scaling study.
Set $\m{H}=\m{I}_2/\sqrt{2}$ and, for each $\epsilon_0\in(0,0.3]$, set
\begin{equation}
 \m{M}_n^0=\epsilon_0\m{H},
 \qquad
 \m{Q}_n^{0,0}=\m{I}_2,
 \qquad n=1,2,3.
 \label{eq:local-stability-path}
\end{equation}
This is an admissible family: for independent
$\v{a}_n,\v{z}_n\sim\N(\v{0},\m{I}_2)$, the row initialization
\begin{equation}
 \v{x}_n^0
 =\epsilon_0\v{a}_n\m{H}
  +\v{z}_n\bigl(\m{I}_2-\epsilon_0^2\m{H}^{\T}\m{H}\bigr)^{1/2}
\end{equation}
has exactly the moments in \eqref{eq:local-stability-path}.  Along this family,
$\m{K}_n^{0,0}=\cK_n(\m{I}_2,\m{I}_2,\m{I}_2)$ is independent of $\epsilon_0$,
with $\min_n\lambda_{\min}(\m{K}_n^{0,0})=1.361$.

For $N=3$, $\cK_n$ is bilinear in the two complementary overlap arguments, so
$\m{\Theta}_n^0(\epsilon_0)
=\epsilon_0^2\cK_n(\m{H},\m{H},\m{H})$.
Gaussian integration by parts then evaluates the next overlap without a
small-signal Monte Carlo subtraction:
\begin{equation}
 \m{M}_n^1(\epsilon_0)
 =\m{\Theta}_n^0(\epsilon_0)\,
   \E[D_{\v{b}}f(\v{B}_n,\m{K}_n^{0,0})],
 \quad
 \v{B}_n\sim\N\!\left(
   \v{0},
   \m{K}_n^{0,0}
   +\m{\Theta}_n^0(\epsilon_0)^{\T}\m{\Theta}_n^0(\epsilon_0)
 \right).
 \label{eq:local-stability-stein}
\end{equation}
The scalar $\operatorname{sech}^2(x)=1-\tanh^2(x)$ terms in the Jacobian are
computed by deterministic adaptive quadrature.

\begin{figure}[H]
\centering
\includegraphics[width=0.92\linewidth]{
  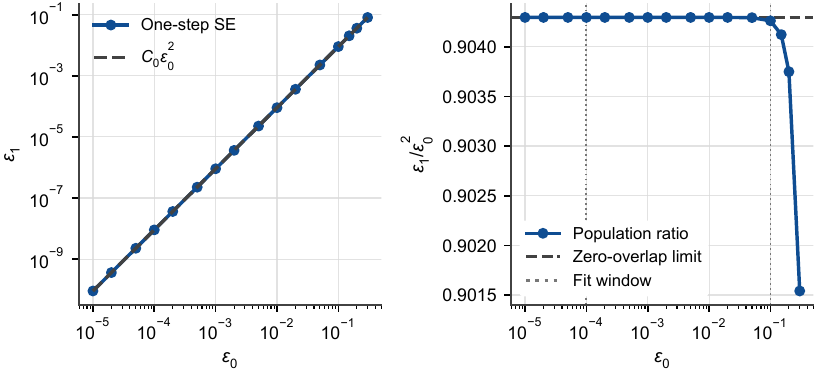}
\caption{One-step SE illustration near zero overlap.
Writing $\epsilon_1=\max_n\normF{\m{M}_n^1}$, the left panel compares the
population map with its quadratic asymptotic guide.  Right:
$\epsilon_1/\epsilon_0^2$ and its zero-overlap limit $C_0=0.904$.
Dotted lines mark the prespecified window
$10^{-4}\leq\epsilon_0\leq10^{-1}$.}
\label{fig:local-stability}
\end{figure}

The log--log fit in the left panel of Figure~\ref{fig:local-stability} has slope $2.000$, and
$\lim_{\epsilon_0\downarrow0}\epsilon_1/\epsilon_0^2=0.904$.
The ratio varies by $3.8\times10^{-5}$ relative over the fit window.  These
values are consistent with the exponent $N-1=2$ in
\eqref{eq:zero-overlap-stability} while the covariance remains nonzero.
The corollary itself supplies an upper bound. The nonzero leading coefficient
here uses the selected smooth denoiser and core.  

\subsection{Order-four tensor validation}
\label{app:order-four-experiment}

To illustrate the theorem beyond order three, we run one compact $N=4$
experiment with $P_n=2$.  The core has
$\ten{C}_{1111}=\ten{C}_{2222}=1$ and
$\ten{C}_{1222}=\ten{C}_{2122}=\ten{C}_{2212}=\ten{C}_{2221}=0.7$, with all other
entries zero.  We use the same coupled denoiser and initialization as the
non-diagonal-core scaling experiment, $\nu=0.6$, $T=3$, eight seeds, and asymmetric
ambient-dimension tuples
$(24,28,32,36)$, $(32,38,44,50)$, and $(40,48,56,64)$.
Each tuple uses its own SE reference with aspect ratios $I_n/I$ and
coefficients $I/(\nu I_n)$. Each reference uses $120{,}000$ rows per mode.

The separate one-step calculation fixes mode ratios $5{:}6{:}7{:}8$,
$\nu=0.6$, and
$\m{Q}_n^{0,0}=\m{I}_2$, $\m{M}_n^0=\epsilon_0\m{I}_2/\sqrt{2}$ for
$n\in[4]$, using the same core and row map.
Here $\epsilon_1=\max_n\normF{\m{M}_n^1}$ is the resulting signal-overlap amplitude.

\begin{figure}[!htb]
\centering
\includegraphics[width=0.94\linewidth]{
  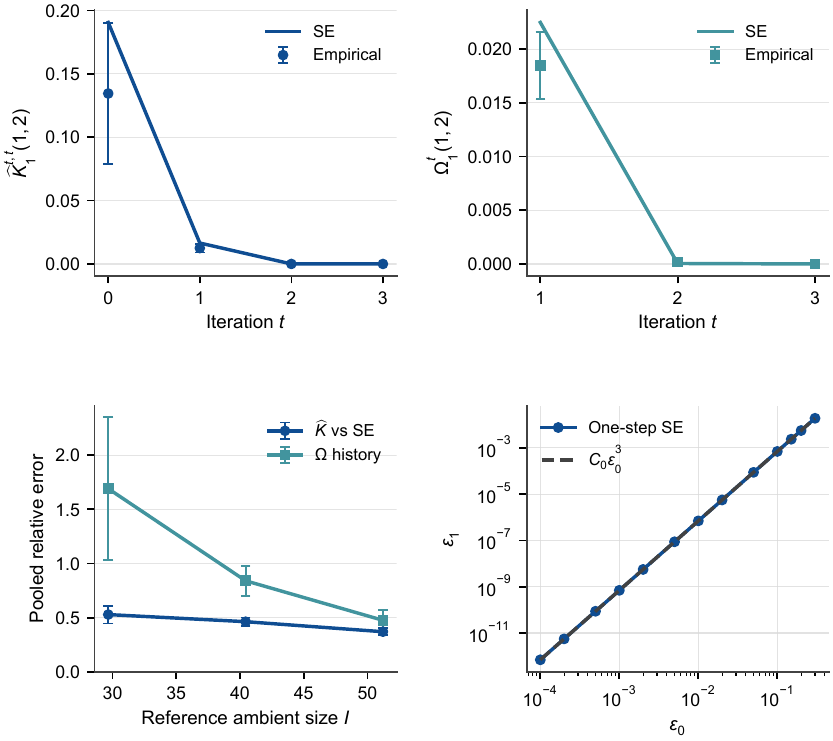}
\caption{Order-four tensor validation.  Top left: empirical
residual covariance $\widehat{\m{K}}_1^{t,t}(1,2)$ and its SE value.
Top right: Onsager reaction $\m{\Omega}_1^t(1,2)$ and its SE value.
Both panels use the largest tensor dimensions. Error bars show one standard error across eight seeds.
Bottom left: pooled full-history errors across three increasing rectangular
geometries, each with its own SE reference computed at the corresponding aspect ratios.  Bottom right:
one-step SE calculation at fixed ratios $5{:}6{:}7{:}8$ with its cubic guide.}
\label{fig:order-four}
\end{figure}

In the bottom-left panel of Figure~\ref{fig:order-four}, the pooled residual-covariance history error decreases from $0.529\pm0.083$ to
$0.371\pm0.034$, while the $\m{\Omega}$ error decreases from
$1.691\pm0.660$ to $0.476\pm0.098$. The one-step population map in
the bottom-right panel of Figure~\ref{fig:order-four} has fitted
log--log slope $3.000$, limiting ratio
$\epsilon_1/\epsilon_0^3=0.697$, and
$\min_n\lambda_{\min}(\m{K}_n^{0,0})=1.501$.  For this core and row map,
the nonzero limiting ratio identifies a cubic leading term, consistent with
the $N-1=3$ exponent in \eqref{eq:zero-overlap-stability}.

\subsection{AMP and ALS on amino acid fluorescence data outside the model assumptions}
\label{app:amino-fluorescence}

We also compare rank-three AMP and classical ALS~\citep{kolda2009tensor} on the
amino-acid fluorescence data described by \citet{bro1997parafac}.  We use
the \texttt{amino.mat} file from the official data archive.\footnote{Data source:
\href{https://ucphchemometrics.com/2023/05/04/amino-acids-fluorescence-data/}{Amino acid fluorescence data archive}.}
The dataset
comprises a $5\times201\times61$ tensor with sample, emission, and excitation
modes, together with a $5\times3$ concentration matrix for tryptophan,
tyrosine, and phenylalanine.  We use every tensor entry and normalize the
measured reference tensor $\ten{Z}_{\mathrm{ref}}$ by its
entrywise RMS.  At each signal-to-noise ratio
$\mathrm{SNR}\in\{10,20,30\}$ dB, the input is
\begin{equation}
 \ten{Y}=\ten{Z}_{\mathrm{ref}}+10^{-\mathrm{SNR}/20}\ten{G},
 \qquad [\ten{G}]_{\v{i}}\stackrel{\mathrm{i.i.d.}}{\sim}\N(0,1).
 \label{eq:amino-noise-model}
\end{equation}
This experiment compares decomposition performance on a real measured signal
under synthetic additive noise.

At each noise level, we evaluate AMP and ALS on $20$ paired noisy tensors
(Table~\ref{tab:amino-algorithm-config}). Each iteration is one sweep over the three modes.
CP-AMP updates the modes sequentially, using the latest factors within each sweep.
It first applies the Onsager correction in sweep~6. The ALS updates
and normalization follow Tensor Toolbox~\citep{bader2006algorithm},
version~2.5\footnote{\url{https://www.tensortoolbox.org/}},
with its fit-change stopping test replaced by the same reconstruction-change
test used for AMP.

\begin{table}[ht]
\caption{AMP--ALS settings for the fluorescence comparison. Both methods receive
the same noise realization and paired initial factor directions, and use the
same early stopping criterion.}
\label{tab:amino-algorithm-config}
\centering
\setlength{\tabcolsep}{4pt}
\renewcommand{\arraystretch}{1.15}
\begin{tabular}{
 >{\raggedright\arraybackslash}p{0.21\linewidth}
 >{\raggedright\arraybackslash}p{0.35\linewidth}
 >{\raggedright\arraybackslash}p{0.35\linewidth}}
\toprule
Setting & AMP & ALS \\
\midrule
Rank & Fixed rank-three diagonal CP core & Fixed rank three \\
Update & Sequential Gaussian updates with known noise variance and diagonal precision update \eqref{eq:amino-precision-update}. Onsager correction from sweep~6.
& Tensor Toolbox 2.5 ALS updates~\citep{bader2006algorithm} with the common stopping test \\
Initialization & Two Gaussian starts; $\m{\Lambda}^{(1)}=\m{I}_3$ & Two paired Gaussian starts \\
Start selection & Smaller observed-tensor relative residual & Same criterion \\
Iteration limit & $1000$ & $1000$ \\
Early stopping & Relative squared reconstruction change \eqref{eq:amino-shared-stopping}, from iteration $10$
& Same criterion and starting iteration \\
\bottomrule
\end{tabular}
\end{table}

\Needspace{12\baselineskip}
The AMP row update is
$\v{f}(\v{b};\m{K})=\v{b}(\m{K}+\m{\Lambda})^{-1}$. Write
$\widehat{\m{A}}_n^{(k)}$ for the mode-$n$ factor mean after iteration $k$ and
$\m{V}_n^{(k)}$ for its mode-shared approximate posterior row covariance. The implementation
updates the diagonal precision entries as
\begin{equation}
 [\m{\Lambda}^{(k+1)}]_{pp}
 =\frac{\sum_{n=1}^3 I_n}
 {\max\!\left\{\displaystyle\sum_{n=1}^3
 \left(\bigl\lVert[\widehat{\m{A}}_n^{(k)}]_{\cdot,p}\bigr\rVert_2^2
 +I_n[\m{V}_n^{(k)}]_{pp}\right),\varepsilon_{\rm mach}\right\}},
 \qquad p\in[3],
 \label{eq:amino-precision-update}
\end{equation}
where $\varepsilon_{\rm mach}$ is machine precision. Both methods stop at the
first iteration $k\geq10$ satisfying
\begin{equation}
 \frac{\lVert\widehat{\ten{Z}}^{(k)}-\widehat{\ten{Z}}^{(k-1)}\rVert_F^2}
 {\lVert\widehat{\ten{Z}}^{(k-1)}\rVert_F^2+10^{-10}}
 \le 10^{-6},
 \label{eq:amino-shared-stopping}
\end{equation}
where $\widehat{\ten{Z}}^{(k)}$ is the reconstruction in the RMS-normalized data
coordinates. Both implementations evaluate this statistic using the same
CP inner-product calculation, accounting for AMP's internal scaling.
Runtime includes internal setup and stopping calculations for both starts,
but excludes common data preparation and final evaluation metrics.
The tensor NMSE is measured with respect to the unperturbed measured tensor
$\ten{Z}_{\mathrm{ref}}$:
\[
 \operatorname{NMSE}(\widehat{\ten{Z}},\ten{Z}_{\mathrm{ref}})
 =\frac{\lVert\widehat{\ten{Z}}-\ten{Z}_{\mathrm{ref}}\rVert_F^2}
 {\lVert\ten{Z}_{\mathrm{ref}}\rVert_F^2}.
\]

\begin{table}[t]
\caption{Amino-acid fluorescence results with a common early stopping criterion.
Entries are mean $\pm$ one sample standard deviation over $20$ paired noisy
tensors. Runtime and iteration counts sum over both starts. NMSE and
correlation describe the selected fit.}
\label{tab:amino-confirmatory}
\centering
\setlength{\tabcolsep}{3pt}
\renewcommand{\arraystretch}{1.08}
\begin{tabular}{cccccc}
\toprule
SNR (dB) & Method & NMSE
& Matched correlation
& \shortstack{Runtime (s)}
& \shortstack{Iterations} \\
\midrule
$10$ & AMP & $0.002007\pm0.000079$ & $0.99866\pm0.00033$ & $0.0315\pm0.0072$ & $69\pm16$ \\
$10$ & ALS & $0.002045\pm0.000080$ & $0.99853\pm0.00034$ & $0.034\pm0.010$ & $67\pm19$ \\
$20$ & AMP & $0.000854\pm0.000032$ & $0.99856\pm0.00030$ & $0.0298\pm0.0095$ & $68\pm24$ \\
$20$ & ALS & $0.000866\pm0.000026$ & $0.99852\pm0.00032$ & $0.0340\pm0.0098$ & $70\pm22$ \\
$30$ & AMP & $0.000757\pm0.000021$ & $0.99851\pm0.00034$ & $0.0299\pm0.0074$ & $69\pm19$ \\
$30$ & ALS & $0.000756\pm0.000021$ & $0.99855\pm0.00040$ & $0.0350\pm0.0096$ & $73\pm22$ \\
\bottomrule
\end{tabular}
\end{table}

Write $\widehat{\m{A}}_1\in\R^{5\times3}$ for the recovered sample-mode factor
matrix and $\v{c}_1,\v{c}_2,\v{c}_3\in\R^5$ for the measured concentration
columns.  For each fit, the matched correlation is
\[
 \max_{\pi\in S_3}\frac{1}{3}\sum_{r=1}^3
 \left|\operatorname{corr}\!\left(
 [\widehat{\m{A}}_1]_{\cdot,\pi(r)},\v{c}_r\right)\right|,
\]
where Pearson correlation is centered over the five samples and a constant
recovered factor is assigned correlation zero.  The maximization removes the
component-permutation ambiguity, the absolute value removes the sign
ambiguity, and correlation is invariant to nonzero componentwise rescaling.
Table~\ref{tab:amino-confirmatory} summarizes the results.


All $240$ candidate runs meet the shared stopping criterion. The paired mean
differences in NMSE (AMP minus ALS) are $-3.81\times10^{-5}$,
$-1.23\times10^{-5}$, and $6.58\times10^{-7}$ at $10$, $20$, and $30$ dB.
At $30$ dB, both methods have mean NMSE about $0.00076$, compared with
$0.00062743$ for the rank-three ALS reference fitted directly to the
unperturbed measured tensor $\ten{Z}_{\mathrm{ref}}$.
At $10$, $20$, and $30$ dB, the ratios of mean ALS runtime to mean AMP runtime are
$1.09$, $1.14$, and $1.17$, respectively. The two implementations thus have
similar iteration counts and a modest measured runtime difference under the
common stopping rule. This rule controls successive reconstruction changes,
while accuracy is assessed separately by the reported NMSE and correlations.

Beyond point reconstruction, this Bayesian AMP implementation maintains
approximate posterior row covariances and uses posterior second moments to
update the prior precisions in \eqref{eq:amino-precision-update}, functionality
absent from the ALS baseline used here. These covariance estimates provide a
basis for uncertainty quantification, whose calibration remains to be assessed.

\end{document}